\documentclass{article}

\PassOptionsToPackage{numbers, sort&compress}{natbib}
\usepackage[main, final]{neurips_2026}

\usepackage[utf8]{inputenc} % allow utf-8 input
\usepackage[T1]{fontenc}    % use 8-bit T1 fonts
\usepackage{hyperref}       % hyperlinks
\usepackage{url}            % simple URL typesetting
\usepackage{booktabs}       % professional-quality tables
\usepackage{amsfonts}       % blackboard math symbols
\usepackage{nicefrac}       % compact symbols for 1/2, etc.
\usepackage{microtype}      % microtypography
\usepackage[table, dvipsnames]{xcolor}         % colors
\usepackage{color,soul}

\usepackage{amsmath}
\usepackage{amssymb}
\usepackage{mathtools}
\usepackage{amsthm}
\usepackage{enumitem}
\usepackage{algorithm}
\usepackage{tikz}
\usepackage{subcaption}
\usepackage[normalem]{ulem} 
\usepackage{wrapfig}
\usepackage{titletoc}
\usepackage[most]{tcolorbox}
\usetikzlibrary{bayesnet,positioning}

\usepackage[capitalize,noabbrev]{cleveref}

\theoremstyle{plain}

\newtheorem{theorem}{Theorem}[section]
\newtheoremstyle{myproposition}
  {6pt}                % Space above
  {6pt}                % Space below
  {\itshape}           % Body font: italic
  {}                   % Indentation
  {\bfseries}          % Heading font: bold
  {:}                  % Punctuation after heading
  {0.5em}              % Space after heading
  {}                   % Heading specification

\theoremstyle{myproposition}
\newtheorem{proposition}{Proposition}[section]
\tcolorboxenvironment{proposition}{
    enhanced,
    breakable,
    colback=cyan!2,
    colframe=cyan!2,
    boxrule=0pt,
    arc=1mm,
    left=8pt,
    right=8pt,
    top=3pt,
    bottom=3pt
}

\newtheorem{corollary}[theorem]{Corollary}
\theoremstyle{definition}

\theoremstyle{remark}
\newtheorem{remark}[theorem]{Remark}

\usepackage{xcolor}

\newcommand{\revise}[1]{\textcolor{black}{#1}}

\title{CLUE: Correlated Latent Uncertainty for Single-Pass Deep Uncertainty Estimation}

\author{%
  {\bfseries
    Yucheng Wang\textsuperscript{*}, \enspace
    Wenyuan Zhao\textsuperscript{*}, \enspace
    Weifeng Zhang\textsuperscript{*}, \enspace
    Chao Tian\textsuperscript{*}, \enspace
    Xiaoning Qian\textsuperscript{*,\dag}
  } \\[6pt]
  {
    \textsuperscript{*}Department of Electrical \& Computer Engineering,
    Texas A\&M University
  } \\[1pt]
  {
    \textsuperscript{\dag}Department of Computer Science \& Engineering,
    Texas A\&M University
  } \\[1pt]  
  {
    \textsuperscript{\dag}Brookhaven National Laboratory
  } \\[5pt]
  {\small
    \texttt{\{wangyucheng,wyzhao,weifengzhang,chao.tian,xqian\}@tamu.edu}
  } \\[1pt]
  {\small
    \texttt{xqian1@bnl.gov}
  }
}
\begin{document}
\maketitle
\vspace{-3mm}
\begin{abstract}
We present \emph{Correlated Latent Uncertainty Estimation} (CLUE), a single-pass deep uncertainty quantification framework that combines efficient amortized neural prediction with Bayesian-style information propagation across inputs. CLUE introduces a kernel-based prior, allowing cross-input dependence over latent variables while preserving test-time inference efficiency. CLUE requires neither posterior sampling nor ensembles, and avoids matrix inversion during inference, yet recovers posterior contraction behavior analogous to conventional Bayesian models.
In the white-noise limit of the kernel, CLUE reduces to standard evidential deep learning~(EDL). This limiting case reveals standard EDL as amortized variational inference with an independent latent structure, providing a probabilistic explanation for several pathologies of EDL identified in prior work. Empirically, CLUE exhibits consistent Bayesian-like uncertainty contraction and improved uncertainty quality across synthetic and real-world benchmarks,
while maintaining competitive predictive accuracy and fast single-pass inference. 
% The implementation is publicly available.\footnote{\url{https://github.com/wangyucheng1234/clue}}
\end{abstract}

\section{Introduction}\label{sec:intro}
Uncertainty quantification~(UQ) is important in scientific modeling, decision making, and other high-stakes prediction settings, where a model should communicate not only what it predicts but also how strongly the data support that prediction. Gaussian processes (GPs)~\citep{williams2006gaussian} and Bayesian neural networks (BNNs)~\citep{lampinen2001bayesian, titterington2004bayesian, neal2012bayesian,blundell2015weight,gal2016dropout, gal2017concretedropout} provide principled frameworks for this purpose by explicitly modeling posterior uncertainty over model parameters or functions, but their practical cost can be substantial: Gaussian processes scale poorly with dataset size, while Bayesian neural networks typically require approximate posterior inference and repeated stochastic forward passes at inference time. 

These limitations motivate a central question: \emph{\uline{can we obtain Bayesian-style uncertainty quantification while retaining the deployment simplicity of standard deep neural networks?}} An ideal method would produce uncertainty estimates in a single forward pass, and still produce epistemic uncertainty estimates that contract as relevant observations accumulate. Existing single-pass uncertainty methods make progress toward the first goal, but often fall short of the second. In particular, evidential deep learning (EDL)~\citep{sensoy2018evidential,malinin2018predictive,amini2020deep,malinin2020regression,ulmer2021prior,charpentier2020posterior,charpentier2021natural,stadler2021graph,ye2024uncertainty,yoon2025uncertainty} trains a deterministic network to output the parameters of a higher-order distribution over likelihood parameters, yielding both predictions and uncertainty estimates in one forward pass. Despite its computational appeal, recent work has identified a recurring failure mode: the epistemic uncertainty produced by EDL often does not contract in a Bayesian-like way as data become denser, and its uncertainty estimates can remain difficult to interpret even when predictive accuracy is competitive~\citep{bengs2022pitfalls,bengs2023second,juergens2024epistemic,shen2024uncertainty}.

In this paper, we introduce \emph{Correlated Latent Uncertainty Estimation} (CLUE), a single-pass UQ framework combining efficient amortized neural prediction~\citep{kingma2013auto, alemi2016deep, margossian2023amortized} with Bayesian-style information propagation across inputs. CLUE introduces latent variables whose prior distribution is correlated through a kernel, allowing observations to propagate information to the latent of nearby input locations. 
% \revise{As shown in Figure~\ref{fig:teaser}, CLUE appropriately contracts epistemic uncertainty in data-rich regions and achieves approximately 95\% coverage for nominal 95\% predictive intervals, whereas EDR fails to capture uncertainty in data-sparse regions and produces severely under-covered intervals.} 
When the kernel degenerates to white noise, cross-input dependence among latent variables vanishes and the model reduces to pointwise amortized inference~\citep{kingma2013auto, alemi2016deep, margossian2023amortized}. This limiting case reveals standard EDL as amortized variational inference in a latent-variable model with independent latents, providing a probabilistic explanation for several pathologies identified in prior work~\citep{bengs2022pitfalls,bengs2023second,juergens2024epistemic,shen2024uncertainty}. 

Our contributions are summarized as follows:
\begin{itemize}
    \item We propose CLUE, a single-pass uncertainty quantification framework that preserves efficient amortized prediction while enabling kernel-mediated information propagation across inputs.

    \item We show that standard EDL arises as the independent-latent, white-noise limit of CLUE, yielding an amortized variational inference interpretation and explaining why EDL can fail to exhibit Bayesian-like uncertainty contraction.

    \item We demonstrate empirically that modeling cross-input latent dependencies improves uncertainty contraction and uncertainty quality on synthetic, UCI, and image-based age regression benchmarks, while maintaining competitive predictive accuracy and fast test-time prediction.
\end{itemize}
\vspace{-5mm}
\revise{\paragraph{Paper organization.} The remainder of this paper is organized as follows. Section~\ref{sec:clue} introduces the CLUE framework, including its correlated latent prior, amortized variational inference objective, and scalable likelihood approximation. Section~\ref{sec:prelim} establishes the connection between CLUE and standard evidential deep learning (EDL) through the white-noise Gaussian process limit, and discusses the implications of the independent latent structure for epistemic uncertainty contraction. Section~\ref{sec:experiments} evaluates CLUE on synthetic and real-world regression benchmarks, comparing its predictive performance, uncertainty quantification, and computational efficiency against existing methods. Finally, Section~\ref{sec:summary} summarizes the paper with a discussion of limitations and future directions. Additional theoretical results, implementation details, and experimental analyses are provided in the appendix.}
\vspace{-2mm}
% \begin{figure}[t]
%     \centering
%     \makebox[\linewidth]{%
%         \hfill
%         \begin{subfigure}[t]{0.33\linewidth}
%             \centering
%             \includegraphics[width=\linewidth]{
%                 Figures/IllustrativeExample/clue_toy.pdf}
%         \end{subfigure}%
%         \hfill
%         \begin{subfigure}[t]{0.33\linewidth}
%             \centering
%             \includegraphics[width=\linewidth]{
%                 Figures/IllustrativeExample/edr_toy.pdf}
%         \end{subfigure}%
%         \hfill
%     }
%     \caption{Epistemic and aleatoric uncertainty predicted by our proposed CLUE and evidential deep regression (EDR)~\citep{amini2020deep} using synthetic toy data. \revise{The blue and orange shaded regions represent the estimated epistemic uncertainty (posterior uncertainty in the mean function $f(\cdot)$) and aleatoric uncertainty (observation noise scale), respectively, both visualized as $\pm 2$ standard deviation bands.}
%     \label{fig:teaser}}
% \end{figure}

\section{CLUE: Correlated latent uncertainty estimation}
\label{sec:clue}
\vspace{-2mm}

CLUE is designed to enable Bayesian-style information propagation across inputs while preserving the efficiency of single-pass neural prediction at test time. However,
exact joint posterior inference is often computationally
expensive. CLUE takes a middle ground: it introduces a correlated latent prior
so that information can propagate across latent variables associated with different inputs, and learns an amortized
variational posterior so that prediction requires only a single
forward pass. This section formalizes the CLUE model, derives its amortized variational
training objective, introduces a factorized message approximation for scalable
learning, and presents homoscedastic and heteroscedastic regression
instantiations.

\subsection{Problem setup and notations}\label{sec:notation}
\vspace{-2mm}
% \paragraph{Notation.} 
We consider the regression problem with training data $\mathcal{D} = \{(\mathbf{x}_i,y_i)\}_{i=1}^N$, where $\mathbf{x}_i \in \mathcal{X}$ and $y_i \in \mathbb{R}$.  Throughout the paper, italic letters, such as $f$, $s$, and $z$, denote scalar-valued functions unless otherwise specified. For an input $\mathbf{x}_i\in\mathcal{X}$, we write $f(\mathbf{x}_i)$ or $f_i:= f(\mathbf{x}_i)$ for brevity to denote the corresponding function value given $\mathbf{x}_i$. 
For vector-valued latents, we analogously write $\boldsymbol{z}_i := \boldsymbol{z}(\mathbf{x}_i)$ and $\boldsymbol{z}_* := \boldsymbol{z}(\mathbf{x}_*)$. Bold lowercase letters such as $\boldsymbol{f}$ and $\boldsymbol{z}$ denote random vectors, while bold uppercase letters such as $\mathbf{K}$ denote matrices. 
% Capital letters such as $Z$ denote constants independent of the learned parameters. 
Subscripts $i,j$ index data samples or coordinates, and superscripts $(k)$ index models when needed. A hat denotes an estimator or learned quantity, so $f(\mathbf{x}_i)$ denotes the latent function value, whereas $\hat f_{\boldsymbol{\theta}}(\mathbf{x}_i)$ denotes its amortized estimate with the neural inference network parameter $\boldsymbol{\theta}$. 

% \paragraph{Problem setup.}

% \subsection{Probabilistic model and training objective}
\subsection{Amortized variational inference for Gaussian process}

% For a query input $\mathbf{x}_*\in\mathcal{X}$, we target the query-wise marginal posterior $p(\boldsymbol{z}_* | \mathcal{D})$, yielding the predictive distribution
% \begin{align}
%     p(y_* \mid \mathbf{x}_*, \mathcal{D})=\int p(y_* \mid \boldsymbol{z}_*) \, p(\boldsymbol{z}_* \mid \mathcal{D}) d\boldsymbol{z}_*.
% \end{align}
% In a regression task, the observation $y_i$ is drawn from a Gaussian likelihood $p(y_i | \boldsymbol{z}_i)=\mathcal{N}(y_i; f_i,\sigma_i^2)$, where $\boldsymbol{z}_i:=(f_i,\sigma^2_i)$ consists of the prediction $f_i$ and the observation noise $\sigma^2_i$. For simplicity of notation, we formulate the model only for regression problems. More generally, however, one can place a Softmax or Dirichlet likelihood on top of $f_i$ to extend the framework to classification tasks, which is discussed in Appendix~\ref{app:edlreview}.

\paragraph{Model.}
For each input $\mathbf{x}_i$, we consider a latent variable $\boldsymbol{z}_i$ governing the distribution of the observation $y_i$:
\begin{equation*}
    y_i \mid \boldsymbol{z}_i \sim p(y_i\mid \boldsymbol{z}_i),
    \qquad 
    i=1,\ldots,N.
\end{equation*}

We assume that observations are conditionally independent given their local
latent variables,
$p(y_{1:N}\mid \boldsymbol z_{1:N})
=
\prod_{i=1}^N p(y_i\mid \boldsymbol z_i).$
The joint distribution is therefore
\begin{equation*}
    p(y_{1:N},\boldsymbol z_{1:N})
    =
    p(\boldsymbol z_{1:N})
    \prod_{i=1}^N p(y_i\mid \boldsymbol z_i).
\end{equation*}
The latent
variables at the training inputs, together with any query latent
\(\boldsymbol z_*=\boldsymbol z(\mathbf{x}_*)\), are jointly distributed
according to a kernel-induced Gaussian process prior. For scalar latents,
\begin{equation*}
    z(\cdot)
    \sim
    \mathcal{GP}\!\left(0,k(\cdot,\cdot)\right).
    \label{eq:clue-abstract-gp}
\end{equation*}
For vector-valued latents, we use independent Gaussian process priors over
latent dimensions unless otherwise stated. This is the standard Gaussian-process latent-variable model. 

\paragraph{Inference.}
For a query input $\mathbf{x}_*\in\mathcal{X}$, CLUE targets the query-wise posterior
\begin{equation}
    p(\boldsymbol{z}_*\mid \mathcal{D}) \propto p(\boldsymbol{z}_*)\, p(\mathcal{D}\mid \boldsymbol{z}_*),
    \qquad
    \boldsymbol{z}_*:=\boldsymbol{z}(\mathbf{x}_*),
    \label{eq:clue-target-posterior}
\end{equation}
where $\boldsymbol{z}_*$ denotes the latent random variable evaluated at the query location. We approximate the intractable target posterior in~\eqref{eq:clue-target-posterior} with an amortized variational family 
\begin{equation*}
    q_{\boldsymbol{\theta}}(\boldsymbol{z}_*)
    =
    q\bigl(\boldsymbol{z}_* \mid \phi_{\boldsymbol{\theta}}(\mathbf{x}_*)\bigr),
\end{equation*}
where the inference network $\phi_{\boldsymbol{\theta}}$ maps the query input to the variational parameters of the latent variable $\boldsymbol{z}$. In practice, $\phi_{\boldsymbol{\theta}}(\mathbf{x}_i)$ is a shared neural network under the mean-field assumption, which factorizes the variational distribution as $q(\boldsymbol{z}_{1:N})=\prod_{i=1}^N q_{\boldsymbol{\theta}}(\boldsymbol{z}(\mathbf{x}_i))$.

\paragraph{Optimization objective.}
CLUE performs amortized VI for posterior marginals over query locations of latent variables $\boldsymbol{z}_*$.
We train $q_{\boldsymbol{\theta}}$ by minimizing the expected KL divergence to the query-wise posterior over a query distribution $p(\mathbf{x}_*)$:
\begin{equation}
    \min_{\boldsymbol{\theta}}
    \mathbb{E}_{p(\mathbf{x}_*)}
    \left[
    \mathrm{KL}\!\left(
    q_{\boldsymbol{\theta}}(\boldsymbol{z}_*)
    \,\|\,
    p(\boldsymbol{z}_*\mid \mathcal{D})
    \right)
    \right].
    \label{eq:clue-kl-objective}
\end{equation}
The choice of $p(\mathbf{x}_*)$ determines where this amortized approximation is trained to be accurate. We use a Gaussian-smoothed empirical distribution, $p(\mathbf{x}_*)=\frac{1}{N}\sum_{i=1}^N \mathcal{N}(\mathbf{x}_i,\sigma_{\mathrm{data}}^2\mathbf{I})$,
which concentrates query points near the observed data support while still providing training signal in nearby off-support regions. The scale $\sigma_{\mathrm{data}}$ controls the trade-off between fitting the empirical support and shaping how the amortized posterior behaves in local neighborhoods around that support.
Up to a constant independent of $\boldsymbol{\theta}$, this is equivalent to minimizing
\begin{equation}
\begin{split}
    \mathcal{L}_{\mathrm{CLUE}}(\boldsymbol{\theta})
    =
    \mathbb{E}_{p(\mathbf{x}_*)}
    \Big[
    -
    \mathbb{E}_{q_{\boldsymbol{\theta}}(\boldsymbol{z}_*)}
    \big[
        \log p(y_{1:N}\mid \boldsymbol{z}_*)
    \big]
    +
    \mathrm{KL}\!\left(
        q_{\boldsymbol{\theta}}(\boldsymbol{z}_*)
        \,\|\,
        p(\boldsymbol{z}_*)
    \right)
    \Big].
\end{split}
\label{eq:clue-objective-exact}
\end{equation}

\subsection{Factorized likelihood approximation}\label{sec:fac-lik}

\definecolor{latentcol}{HTML}{DCEBFA}
\definecolor{latentborder}{HTML}{3B6EA8}
\definecolor{obscol}{HTML}{F7E6C4}
\definecolor{obsborder}{HTML}{B7791F}
\definecolor{platecol}{HTML}{EFEAF7}
\definecolor{plateborder}{HTML}{8E7CC3}
\definecolor{arrowcol}{HTML}{4A5568}

\tikzset{
    latent/.style={
        circle,
        draw=latentborder,
        fill=latentcol,
        line width=0.9pt,
        minimum size=1.05cm,
        inner sep=1pt,
        font=\Large,
    },
    obs/.style={
        circle,
        draw=obsborder,
        fill=obscol,
        line width=0.9pt,
        minimum size=1.05cm,
        inner sep=1pt,
        font=\Large
    },
    const/.style={
        circle,
        draw=none,
        fill=none,
        minimum size=0.1cm,
        inner sep=0pt
    },
    edge/.style={
        ->,
        >=stealth,
        line width=0.85pt,
        draw=arrowcol
    },
    plate/.style={
        draw=plateborder,
        fill=platecol,
        fill opacity=0.32,
        rounded corners=5pt,
        line width=0.8pt,
        fit=#1, 
    }
}

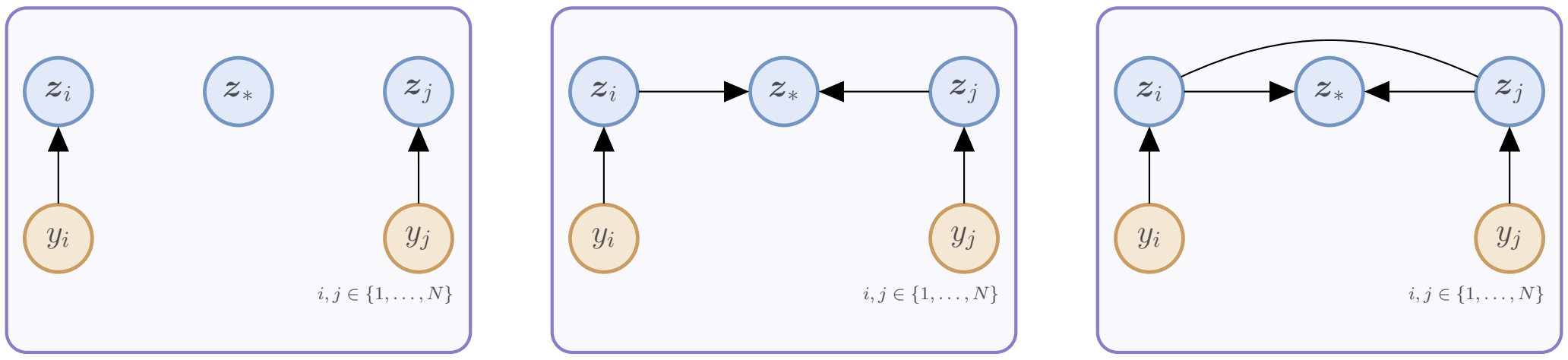
\begin{figure*}[t]
    \centering
    \begin{minipage}[t]{0.32\textwidth}
        \centering
        \begin{tikzpicture}[scale=0.56, transform shape, node distance=1.4cm]
            \node[const] (theta) {};

            \node[latent, below=0.8cm of theta] (z2) {$\boldsymbol{z}_*$};
            \node[latent] (z1) at ([xshift=-2.8cm]z2) {$\boldsymbol{z}_i$};
            \node[latent] (z3) at ([xshift= 2.8cm]z2) {$\boldsymbol{z}_j$};

            \node[obs, below=1.2cm of z1] (y1) {$y_i$};
            \node[obs, below=1.2cm of z3] (y3) {$y_j$};

            \plate [inner sep=4pt, minimum width=2.0cm, minimum height=3cm]{plateEDL} {(z1)(z2)(z3)(y1)(y3)} {$i,j\in\{1,\ldots,N\}$};

            \edge {y1} {z1};
            \edge {y3} {z3};
        \end{tikzpicture}

        \par\smallskip
        \small {(a) EDL}
    \end{minipage}
    \hfill
    \begin{minipage}[t]{0.32\textwidth}
        \centering
        \begin{tikzpicture}[scale=0.56, transform shape, node distance=1.4cm]
            \node[const] (theta) {};

            \node[latent, below=0.8cm of theta] (z2) {$\boldsymbol{z}_*$};
            \node[latent] (z1) at ([xshift=-2.8cm]z2) {$\boldsymbol{z}_i$};
            \node[latent] (z3) at ([xshift= 2.8cm]z2) {$\boldsymbol{z}_j$};

            \node[obs, below=1.2cm of z1] (y1) {$y_i$};
            \node[obs, below=1.2cm of z3] (y3) {$y_j$};

            \plate [inner sep=4pt, minimum width=2.0cm, minimum height=3cm]{plateCLUE} {(z1)(z2)(z3)(y1)(y3)} {$i,j\in\{1,\ldots,N\}$};

            \edge {y1} {z1};
            \edge {y3} {z3};
            \edge {z1} {z2};
            \edge {z3} {z2};
        \end{tikzpicture}

        \par\smallskip
        \small {(b) CLUE}
    \end{minipage}
    \hfill
    \begin{minipage}[t]{0.32\textwidth}
        \centering
        \begin{tikzpicture}[scale=0.56, transform shape, node distance=1.4cm]
            \node[const] (theta) {};

            \node[latent, below=0.8cm of theta] (z2) {$\boldsymbol{z}_*$};
            \node[latent] (z1) at ([xshift=-2.8cm]z2) {$\boldsymbol{z}_i$};
            \node[latent] (z3) at ([xshift= 2.8cm]z2) {$\boldsymbol{z}_j$};

            \node[obs, below=1.2cm of z1] (y1) {$y_i$};
            \node[obs, below=1.2cm of z3] (y3) {$y_j$};

            \plate [inner sep=4pt, minimum width=2.0cm, minimum height=3cm]{plateGP} {(z1)(z2)(z3)(y1)(y3)} {$i,j\in\{1,\ldots,N\}$};

            \edge {y1} {z1};
            \edge {y3} {z3};
            \edge {z1} {z2};
            \edge {z3} {z2};
            \path (z1) edge[bend left=25] (z3);
        \end{tikzpicture}

        \par\smallskip
        \small {(c) GP}
    \end{minipage}
    \caption{Conceptual comparison of (a) EDL, (b) CLUE and \revise{(c) Bayesian model such as GP}. \revise{Edges represent conditional dependencies among random variables in the probabilistic graphical model, while arrows indicate the direction of information propagation during inference. }}
    % The shared amortization network is omitted for clarity: although it can induce similarity among variational marginals at different inputs, it does not introduce statistical dependence among the corresponding latent variables. 
    \label{fig:edl-clue-propagation}
\end{figure*}

The optimization objective in~\eqref{eq:clue-objective-exact} leaves an unsolved likelihood term $\log p(y_{1:N}|\boldsymbol{z}_*)$. Under the correlated latent prior, 
\begin{equation}
    p(y_{1:N}\mid \boldsymbol{z}_*)
    =
    \int
    p(y_{1:N}\mid \boldsymbol{z}_{1:N})
    \,
    p(\boldsymbol{z}_{1:N}\mid \boldsymbol{z}_*)
    \,d\boldsymbol{z}_{1:N}.
    \label{eq:clue-exact-likelihood}
\end{equation}
The exact evaluation of $p(\boldsymbol{z}_{1:N},\boldsymbol{z}_*)$ inherits the computational burden of GP-style joint inference. Instead, CLUE approximates~\eqref{eq:clue-exact-likelihood} with a factorized likelihood~\citep{lindsay11988composite},
\begin{equation}
    \widetilde p(y_{1:N}\mid \boldsymbol{z}_*)
    =
    \prod_{i=1}^N
    \int
    p(y_i\mid \boldsymbol{z}_i)
    \,
    p(\boldsymbol{z}_i\mid \boldsymbol{z}_*)
    \,d\boldsymbol{z}_i
    := 
    \prod_{i=1}^N m_i(\boldsymbol{z}_*),
    \label{eq:clue-factorized-likelihood}
\end{equation}
where we define the message from observation $y_i$ to $\boldsymbol{z}_*$ by $m_i(\boldsymbol{z}_*):=\int p(y_i | \boldsymbol{z}_i)p(\boldsymbol{z}_i | \boldsymbol{z}_*)d\boldsymbol{z}_i$.

The optimization objective in~\eqref{eq:clue-objective-exact} can therefore be factorized by
\begin{equation}
\begin{split}
    \widetilde{\mathcal{L}}_{\mathrm{CLUE}}(\boldsymbol{\theta})
    =
    \mathbb{E}_{p(\mathbf{x}_*)}
    \left[
    -
    \sum_{i=1}^N
    \mathbb{E}_{q_{\boldsymbol{\theta}}(\boldsymbol{z}_*)}
    \big[
        \log m_i(\boldsymbol{z}_*)
    \big]
    +
    \mathrm{KL}\!\left(
        q_{\boldsymbol{\theta}}(\boldsymbol{z}_*)
        \,\|\,
        p(\boldsymbol{z}_*)
    \right)
    \right].
\end{split}
\label{eq:clue-objective-approx}
\end{equation}
Equation~\eqref{eq:clue-factorized-likelihood} can be viewed as sum-product message passing~\citep{kschischang2001factor} on an approximate star-shaped factor graph, in which the conditional GP prior is replaced by the product approximation
$p(\boldsymbol z_{1:N} | \boldsymbol z_*) \approx \prod_i p(\boldsymbol z_i | \boldsymbol z_*)$. The kernel controls the strength of this message: nearby inputs yield stronger influence, while distant inputs yield weaker influence. 

\subsection{Model instantiations}\label{sec:model}

We consider two regression instantiations, with homoscedastic and heteroscedastic observation noise. In both cases, the prior introduces cross-input correlation, while the variational posterior remains amortized and factorized at each query location. 
\revise{We further extend CLUE to classification tasks with the formulation and preliminary results provided in Appendix~\ref{app:clue-cls}. }

\paragraph{Known homoscedastic noise.}
Assume a Gaussian observation model with known variance $\sigma_{\mathrm{obs}}^2$ and latent mean $f$: $
    y_i\mid f_i
    \sim
    \mathcal{N}(f_i,\sigma_{\mathrm{obs}}^2)$. 
In this case, the query latent is scalar, $z_*=f_*$. We use the Gaussian amortized posterior $q_{\boldsymbol{\theta}}(f_*)=
    \mathcal{N}\!\bigl(
        f_*;\hat f_{\boldsymbol{\theta}}(\mathbf{x}_*),
        \tau_{\boldsymbol{\theta}}^2(\mathbf{x}_*)
    \bigr).$
The GP prior implies the conditional Gaussian distribution
\begin{equation*}
    f_i\mid f_*
    \sim
    \mathcal{N}\!\bigl(
        a_i(\mathbf{x}_*)f_*,\,c_i(\mathbf{x}_*)
    \bigr),
\end{equation*}
with
\begin{equation*}
    a_i(\mathbf{x}_*)
    :=
    \frac{k_f(\mathbf{x}_i,\mathbf{x}_*)}{k_f(\mathbf{x}_*,\mathbf{x}_*)},
    \qquad
    c_i(\mathbf{x}_*)
    :=
    k_f(\mathbf{x}_i,\mathbf{x}_i)
    -
    \frac{k_f(\mathbf{x}_i,\mathbf{x}_*)^2}{k_f(\mathbf{x}_*,\mathbf{x}_*)}.
\end{equation*}
Therefore each message has a closed form,
\begin{equation*}
    m_i(f_*)
    =
    \mathcal{N}\!\bigl(
        y_i;
        a_i(\mathbf{x}_*)f_*,
        c_i(\mathbf{x}_*)+\sigma_{\mathrm{obs}}^2
    \bigr),
\end{equation*}
and the expected log message under $q_{\boldsymbol{\theta}}$ is analytic:
\begin{equation}
\begin{aligned}
    &\mathbb{E}_{q_{\boldsymbol{\theta}}(f_*)}
    \big[
        \log m_i(f_*)
    \big] \\
    \qquad = &
    -\frac{1}{2}
    \Bigg[
    \frac{
        \bigl(y_i-a_i(\mathbf{x}_*)\hat f_{\boldsymbol{\theta}}(\mathbf{x}_*)\bigr)^2
        +
        a_i(\mathbf{x}_*)^2\tau_{\boldsymbol{\theta}}^2(\mathbf{x}_*)
    }{
        c_i(\mathbf{x}_*)+\sigma_{\mathrm{obs}}^2
    }
    +
    \log\!\Big(2\pi\big(c_i(\mathbf{x}_*)+\sigma_{\mathrm{obs}}^2\big)\Big)
    \Bigg].
\end{aligned}
\label{eq:clue-homo-log-message}
\end{equation}
The KL term in~\eqref{eq:clue-objective-approx} is likewise closed form, because the variational factor for $f_*$ and its prior marginal are both Gaussian.
The same closed form also yields an explicit precision decomposition for the factorized CLUE query posterior. Under persistent local kernel overlap, each nearby observation contributes a nonvanishing precision increment, so the approximate posterior variance at $\mathbf{x}_*$ shrinks to zero as such observations accumulate; see Proposition~\ref{prop:clue-approx-contraction} and Corollary~\ref{cor:clue-neighborhood-contraction} in Appendix.

\paragraph{Unknown heteroscedastic noise.}
In a setup where the observation is assumed to be heteroscedastic and unknown, we model both the latent mean and the latent log-variance as random. Let $s_i=s(\mathbf{x}_i)$ denote the log observation variance, so that
\begin{equation*}
    y_i\mid f_i,s_i
    \sim
    \mathcal{N}\!\bigl(f_i,\sigma^2_i\bigr), \quad \sigma^2_i \triangleq \exp(s_i).
\end{equation*}
We place independent GP priors on the mean and log-variance functions,
\begin{equation*}
    f(\cdot)\sim \mathcal{GP}(0,k_f),
    \qquad
    s(\cdot)\sim \mathcal{GP}(0,k_s),
    \qquad
    f\perp s,
\end{equation*}
so the query latent is $\boldsymbol{z}_*=(f_*,s_*)$. We use a factorized Gaussian variational posterior,
\begin{equation*}
    q_{\boldsymbol{\theta}}(f_*,s_*)
    =
    q_{\boldsymbol{\theta}}(f_*)
    \,
    q_{\boldsymbol{\theta}}(s_*),
\end{equation*}
with
\begin{equation*}
    q_{\boldsymbol{\theta}}(f_*)
    =
    \mathcal{N}\!\bigl(
        f_*;\hat f_{\boldsymbol{\theta}}(\mathbf{x}_*),
        \tau_{\boldsymbol{\theta}}^2(\mathbf{x}_*)
    \bigr),
    \qquad
    q_{\boldsymbol{\theta}}(s_*)
    =
    \mathcal{N}\!\bigl(
        s_*;\hat s_{\boldsymbol{\theta}}(\mathbf{x}_*),
        \rho_{\boldsymbol{\theta}}^2(\mathbf{x}_*)
    \bigr).
\end{equation*}

The conditional priors $p(f_i\mid f_*)$ and $p(s_i\mid s_*)$ have exactly the same form as in the homoscedastic case. The message term now takes the form
\begin{equation*}
    m_i(f_*,s_*)
    =
    \iint
    p(y_i\mid f_i,s_i)
    \,
    p(f_i\mid f_*)
    \,
    p(s_i\mid s_*)
    \,df_i\,ds_i,
\end{equation*}
which does not admit a closed form in general. We therefore estimate it by Monte Carlo:
\begin{equation*}
    \widehat m_i(f_*,s_*)
    =
    \frac{1}{J}
    \sum_{j=1}^J
    p\bigl(y_i\mid f_i^{(j)},s_i^{(j)}\bigr),
\end{equation*}
where $f_i^{(j)}\sim p(f_i\mid f_*)$ and $s_i^{(j)}\sim p(s_i\mid s_*)$. The resulting estimator of $\log m_i$ is biased for finite $J$ as the logarithm is applied after Monte Carlo averaging, but the bias will asymptotically diminish as $J\rightarrow\infty$. The outer expectation is then estimated with $L$ reparameterized samples from $q_{\boldsymbol{\theta}}(f_*,s_*)$. The observation noise at a query point can be estimated by the log-normal mean
$
\mathbb{E}_{q_{\boldsymbol{\theta}}(s_*\mid \mathbf{x}_*)}[\exp(s_*)]
=
\exp\!\left(
    \hat s_{\boldsymbol{\theta}}(\mathbf{x}_*)
    +
    \frac{1}{2}\rho_{\boldsymbol{\theta}}^2(\mathbf{x}_*)
\right).
$

In our experiments we use RBF kernels for $k_f$ and $k_s$, but the formulation above only requires positive semidefinite kernels. Kernel hyperparameters encode inductive biases about latent smoothness and scale, and play roles analogous to those in GP models. Detailed training procedures for the homoscedastic and heteroscedastic settings are deferred to Appendix~\ref{app:training-algorithms}.

\subsection{Discussion on complexity and scalability}
When the full summation over $i=1,\ldots,N$ is used in~\eqref{eq:clue-objective-approx}, message aggregation at a single query location costs $\mathcal{O}(N)$ in the homoscedastic setting and $\mathcal{O}(NLJ)$ in the heteroscedastic setting. For query minibatch size $B$ and observation minibatch size $M$, the resulting training costs are $\mathcal{O}(c_{\mathrm{net}}B+c_{\mathrm{msg}}BM)$ and $\mathcal{O}(c_{\mathrm{net}}B+c_{\mathrm{mc}}BMLJ)$ per iteration, where $c_{\mathrm{net}}$ denotes the per-query forward/backward cost of the network, $c_{\mathrm{msg}}$ the cost of one scalar message evaluation, and $c_{\mathrm{mc}}$ the cost of one Monte Carlo sample in the heteroscedastic approximation, with $c_{\mathrm{msg}},c_{\mathrm{mc}}\ll c_{\mathrm{net}}$. 
% By comparison, standard EDL with minibatch size $B$ has cost $\mathcal{O}(c_{\mathrm{net}}B)$. Hence, for moderate $M$ and fixed $J$, CLUE is often comparable to EDL in training time because the dominant wall-clock cost remains the network forward/backward pass.

CLUE's main efficiency advantage emerges at test time: unlike exact GP regression, ensembles, or sampling-based Bayesian neural networks, it makes predictions in $\mathcal{O}(1)$ time via a single forward pass of $\phi_{\boldsymbol{\theta}}$. The price of this efficiency is that CLUE does not perform exact joint inference: it targets query-wise marginals rather than the full joint posterior and replaces the exact likelihood coupling with the factorized approximation in~\eqref{eq:clue-factorized-likelihood}. 
This approximation
preserves single-pass test-time inference but may introduce failure modes under strong residual
latent correlations, kernel misspecification, or poorly chosen query smoothing. We discuss these
approximation errors and practical failure modes in Appendix~\ref{app:approx-error-failure-modes}.
\section{Evidential learning: the white-noise GP limit of CLUE}\label{sec:prelim}
\revise{We establish a connection between CLUE and EDL to better understand the limitations of EDL in uncertainty quantification. We show that, when the kernel degenerates to white noise and the query distribution is restricted to observed inputs, CLUE reduces to a canonical EDL formulation. This connection provides a probabilistic interpretation of EDL as amortized variational inference over independent latent variables. We further formalize this interpretation through a white-noise Gaussian process model and empirically investigate its implications for epistemic uncertainty contraction. }
% When the CLUE kernel degenerates to white noise, cross-input dependence among
% latent variables vanishes, and the resulting model corresponds exactly to
% standard EDL. 
% This section makes this connection precise.
% We first state an amortized variational inference interpretation of EDL in Sec.~\ref{sec:edl-as-avi}, whose objective is equivalent to train a neural network to fit the posterior of a white noise GP as we discuss in Sec.~\ref{sec:white-noise-gp}. We empirically examine the consequences of this
% fully independent latent structure for uncertainty quantification in Sec.~\ref{sec:edltoy}.

\subsection{Canonical EDL as the white-noise limit of CLUE}
We show that standard EDL arises as a
degenerate case of CLUE when the kernel removes all cross-input dependence.
EDL is a single-pass approach to uncertainty estimation that specifies a
likelihood \(p(y\mid \boldsymbol z)\) with likelihood parameter
\(\boldsymbol z\), places a conjugate higher-order distribution over
\(\boldsymbol z\), and uses a neural network
\(\phi_{\boldsymbol\theta}(\mathbf x)\) to predict the parameters of this
higher-order distribution from the input. We review representative EDL
instantiations and \revise{summarize} their canonical forms in Appendix~\ref{app:edlreview}.
\paragraph{Canonical EDL form.}
The canonical amortized form of EDL is
\begin{equation*}
% \label{eq:canonical-edl-map}
    \mathbf{x}
    \xrightarrow{\;\phi_{\boldsymbol{\theta}}\;}
    q_{\boldsymbol{\theta}}(\boldsymbol{z}_\mathbf{x})
    =
    q_{\phi_{\boldsymbol{\theta}}(\mathbf{x})}(\boldsymbol{z}),
    \qquad
    y\mid \boldsymbol{z}\sim p(y\mid \boldsymbol{z}),
\end{equation*}
where \(q_{\boldsymbol{\theta}}(\boldsymbol{z}_\mathbf{x})\) is a
conjugate higher-order distribution over likelihood parameters. The usual
ELBO-type training objective is
\begin{equation}
\label{eq:canonical-edl-elbo-loss}
\begin{split}
    \mathcal{L}_{\mathrm{EDL}}(\boldsymbol{\theta})
    =
    \frac{1}{N}\sum_{i=1}^N
    \Bigg[
    -
    \mathbb{E}_{q_{\boldsymbol{\theta}}(\boldsymbol{z}_i)}
    \big[
        \log p(y_i\mid \boldsymbol{z}_i)
    \big]
    +
    \lambda\,
    \mathrm{KL}\!\left(
        q_{\boldsymbol{\theta}}(\boldsymbol{z}_i)
        \,\|\, p_0(\boldsymbol{z}_i)
    \right)
    \Bigg],
\end{split}
\end{equation}
where \(p_0(\boldsymbol z)\) is a fixed conjugate prior and \(\lambda>0\)
controls the strength of regularization.
\paragraph{White-noise limit of CLUE.}
Now consider CLUE with query distribution $p(\mathbf{x}_*)=\frac{1}{N}\sum_{j=1}^N \delta_{\mathbf{x}_j},$ which corresponds to the limit \(\sigma_{\mathrm{data}}\to 0\) of the
Gaussian-smoothed empirical query distribution. Suppose that the CLUE
kernel also degenerates to a white-noise kernel,
$k_{\mathrm{WN}}(\mathbf{x},\mathbf{x}')
=
\sigma_z^2\,\delta_{\mathbf{x}=\mathbf{x}'} .$
Then latent variables at distinct input locations are independent \emph{a priori}.
For a query \(\mathbf{x}_*=\mathbf{x}_j\), the conditional distribution
\(p(\boldsymbol z_i\mid \boldsymbol z_*)\) is independent of
\(\boldsymbol z_*\) for every \(i\neq j\). Hence the corresponding messages
\[
    m_i(\boldsymbol z_*)
    =
    \int p(y_i\mid \boldsymbol z_i)
    p(\boldsymbol z_i\mid \boldsymbol z_*)\,d\boldsymbol z_i
\]
are constants with respect to \(\boldsymbol z_*\) and do not affect the
optimization over \(q_{\boldsymbol\theta}\). The only nonconstant message is
the local one, \(i=j\), for which \(\boldsymbol z_*=\boldsymbol z_j\) and
$m_j(\boldsymbol z_*)
=
p(y_j\mid \boldsymbol z_*).$
Therefore, up to constants independent of \(\boldsymbol\theta\), the CLUE
objective reduces to
\begin{equation}
\begin{split}
    \widetilde{\mathcal L}_{\mathrm{CLUE}}(\boldsymbol\theta)
    =
    \frac{1}{N}\sum_{j=1}^N
    \Bigg[
    -
    \mathbb E_{q_{\boldsymbol\theta}(\boldsymbol z_j)}
    \big[
        \log p(y_j\mid \boldsymbol z_j)
    \big]
    +
    \mathrm{KL}\!\left(
        q_{\boldsymbol\theta}(\boldsymbol z_j)
        \,\|\,
        p_0(\boldsymbol z_j)
    \right)
    \Bigg],
\end{split}
\end{equation}
where \(p_0(\boldsymbol z_j)\) is the white-noise prior marginal at
\(\mathbf x_j\). This is the canonical EDL objective in
Eq.~\eqref{eq:canonical-edl-elbo-loss} with \(\lambda=1\). 

% This limiting case shows that EDL is the input-wise independent, white-noise
% special case of CLUE. In this regime, cross-input messages vanish: observations
% at \(\mathbf x_i\) cannot directly reduce uncertainty at a distinct query
% location \(\mathbf x_j\). Any smoothness in the resulting uncertainty estimates
% comes only from the shared amortization network
% \(\phi_{\boldsymbol\theta}\), not from posterior dependence among latent
% variables. By contrast, a nondegenerate CLUE kernel introduces conditional
% dependence between nearby latent variables, allowing observations to propagate
% information to neighboring query locations.

Figure~\ref{fig:edl-clue-propagation} summarizes this distinction. In EDL,
the independent-latent structure prevents observations \(y_{1:N}\) from
propagating information to a distinct query latent \(\boldsymbol z_*\). In
CLUE, the correlated prior creates kernel-mediated information paths from
training latents to \(\boldsymbol z_*\), allowing nearby observations to
influence query uncertainty. In exact GP-style joint Bayesian inference,
information reaches \(\boldsymbol z_*\) through the full joint posterior over
latent values, while dependencies among the training latents are also
maintained.

\subsection{EDL is trained to approximate white-noise GP posterior}
\label{sec:white-noise-gp}

The same limiting argument can be stated as a white-noise GP result: \emph{\uline{standard
EDL amortizes posterior marginals of a latent GP whose kernel has no
cross-input covariance.}} We state the result below and defer the proof to
Appendix~\ref{app:edl-white-noise-gp}.

% \begin{proposition}[EDL as amortized VI for a white-noise GP]
% \label{prop:edl-white-noise-gp}
% Let $\mathcal{D}=\{(\mathbf{x}_i,y_i)\}_{i=1}^N$ and $\forall i\neq j, \mathbf{x}_i\neq \mathbf{x}_j$. Let $\boldsymbol{\mu}(\cdot) = [\mu^{(1)}(\cdot), \dots, \mu^{(K)}(\cdot)]^T$ be a vector-valued Gaussian process with prior of each $\mu^{(k)}$ induced by a white-noise GP,
% \[
%     \mu^{(k)}(\cdot)\sim \mathcal{GP}(0,k_{\mathrm{WN}}),
%     \qquad
%     k_{\mathrm{WN}}(\mathbf{x},\mathbf{x}')
%     =
%     \sigma_{\mu}^2\delta_{\mathbf{x}=\mathbf{x}'} .
% \]
% Suppose observations
% are generated through a deterministic transformation $g$,
% \[
%     \boldsymbol{z}_i = g(\boldsymbol{\mu}_i),
%     \qquad
%     y_i \mid \boldsymbol{\mu}_i
%     \sim
%     p(y_i\mid g(\boldsymbol{\mu}_i)).
% \]
% Then maximizing the amortized ELBO in~\eqref{eq:canonical-edl-elbo-loss} is equivalent to training an EDL-style network to amortize variational inference in this transformed white-noise GP model.
% \end{proposition}

\begin{proposition}[EDL as amortized VI for a transformed white-noise GP]
\label{prop:edl-white-noise-gp}
Let $\mathcal{D}=\{(\mathbf{x}_i,y_i)\}_{i=1}^N$ have distinct inputs $\mathbf{x}_i\neq\mathbf{x}_j$ for $i\neq j$.
Let $\boldsymbol{\mu}(\cdot)
=[\mu^{(1)}(\cdot),\ldots,\mu^{(K)}(\cdot)]^\top$
have independent white-noise GP components:
\[
    \mu^{(k)}(\cdot)\sim\mathcal{GP}(0,k_{\mathrm{WN}}),
    \qquad
    k_{\mathrm{WN}}(\mathbf{x},\mathbf{x}')
    =\sigma_\mu^2\delta_{\mathbf{x}=\mathbf{x}'}.
\]
Suppose observations are generated through a fixed deterministic transformation $g_0$:
\[
    \boldsymbol{z}_i=g_0(\boldsymbol{\mu}(\mathbf{x}_i)),
    \qquad
    y_i\mid\boldsymbol{z}_i\sim p(y_i\mid\boldsymbol{z}_i).
\]
Then minimizing the canonical EDL objective in~\eqref{eq:canonical-edl-elbo-loss}, with the induced prior, is equivalent to amortized variational inference in this transformed white-noise GP model.
\end{proposition}

\textbf{Pathology of white-noise \revise{prior}. }
% Proposition~\ref{prop:edl-white-noise-gp} formalizes the sense in which EDL performs Bayesian inference over independent per-input latent variables. 
\revise{Proposition~\ref{prop:edl-white-noise-gp} provides a formal characterization of EDL as Bayesian inference over independent, input-specific latent variables. Unlike GPs with nontrivial covariance kernels or BNNs, EDL assumes independent latent variables $\boldsymbol{z}_i$ and $\boldsymbol{z}_j$ under its white-noise prior. There is no posterior covariance through which observation at $\mathbf{x}_i$ can directly reduce uncertainty at $\mathbf{x}_j$. Although the amortization network $\mathbf{x}\mapsto q_{\boldsymbol{\theta}}(\boldsymbol{z}\mid\mathbf{x})$ shares parameters across inputs, it does not introduce \emph{probabilistic dependence} between their latent variables. The implications of this independence structure for uncertainty estimation are illustrated in Section~\ref{sec:edltoy} and Appendix~\ref{app:edlbehavior}.}
% Unlike GPs and BNNs, the latent variables $\boldsymbol{z}_i$ and $\boldsymbol{z}_j$ remain independent under the variational model, and there is no posterior covariance through which evidence at $\mathbf{x}_i$ can directly reduce uncertainty at $\mathbf{x}_j$. 
% EDL can share statistical strength only through the amortization network $\mathbf{x}\mapsto q_{\boldsymbol{\theta}}(\boldsymbol{z})$, not through covariance in the latent prior. 
% The consequences of this independent latent structure for uncertainty behavior are illustrated in Section~\ref{sec:edltoy} as well as in Appendix~\ref{app:edlbehavior}. 

\subsection{Analyzing uncertainty contraction in EDL}\label{sec:edltoy}
\begin{figure*}[h!]
    \centering
    \vspace{-5mm}
    \hspace{-6mm}
    \includegraphics[width=\textwidth]{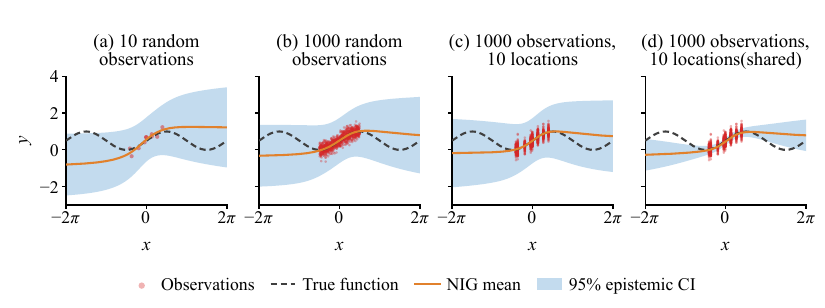}
    % \centering
    % \begin{subfigure}[b]{0.24\textwidth}
    %     \centering
    %     \includegraphics[width=\textwidth]{Figures/EDR_Behavior/EDL_Epi_10Points.pdf}
    %     \caption{}
    %     \label{fig:epi_10points}
    % \end{subfigure}
    % \hfill
    % \begin{subfigure}[b]{0.24\textwidth}
    %     \centering
    %     \includegraphics[width=\textwidth]{Figures/EDR_Behavior/EDL_Epi_1000Points.pdf}
    %     \caption{}
    %     \label{fig:epi_1000points}
    % \end{subfigure}
    % \hfill
    % \begin{subfigure}[b]{0.24\textwidth}
    %     \centering
    %     \includegraphics[width=\textwidth]{Figures/EDR_Behavior/EDL_Epi_10Points_Repeat_C.pdf}
    %     \caption{}
    %     \label{fig:epi_10repeated_points_c}
    % \end{subfigure}
    % \hfill
    % \begin{subfigure}[b]{0.24\textwidth}
    %     \centering
    %     \includegraphics[width=\textwidth]{Figures/EDR_Behavior/EDL_Epi_10Points_Repeat.pdf}
    %     \caption{}
    %     \label{fig:epi_10repeated_points}
    % \end{subfigure}
    % \vspace{-2mm}
    \caption{Epistemic uncertainty predicted by evidential deep regression under different data regimes. \revise{Under the canonical ELBO (a–c), increasing the number of observations or repeating measurements yields little epistemic uncertainty contraction, whereas the shared-latent ELBO (d) produces pronounced contraction.}}
    \label{fig:edl_epi}
\end{figure*}

%\textcolor{red}{The equation numbers in the paragraph are mixed up.}
We empirically examine the UQ \revise{behavior} of EDL. Specifically,  
Figure~\ref{fig:edl_epi} shows the epistemic uncertainty predicted by evidential deep regression with: (a) 10 random observations; (b) 1000 random observations; (c) 10 distinct input locations with 100 noisy observations per location, all trained using the canonical ELBO objective in~\eqref{eq:canonical-edl-elbo-loss}.  Consistent with an independent-latent Bayesian interpretation, each observation constrains only its associated latent variable. Although the latent variables are independent, the amortization network induces locally smooth constraints, so the reduction of uncertainty extends to neighborhoods of the training inputs and increases smoothly away from the data, as shown in Figure 2c. Increasing the number of random observations in EDL does not yield a progressive reduction in epistemic uncertainty: Even with 1000 distinct inputs, the local magnitude of epistemic uncertainty remains similar to that observed with only 10 inputs. Repeated observations at identical input locations also do not substantially contract epistemic uncertainty. 
% under the canonical objective in Eq.~\eqref{eq:canonical-edl-elbo-loss}. 

Figure 2d further shows 10 distinct input locations with 100 noisy observations per location, trained using a \revise{shared-latent} ELBO objective in~\eqref{eq:canonical-location-elbo}, which assigns one shared latent variable to each distinct input location and only differs from~\eqref{eq:canonical-edl-elbo-loss} when repeated observations are presented. See Appendix~\ref{app:canonical-edl} for details and difference. Repeated observations produce a pronounced collapse of epistemic uncertainty under this \revise{shared-latent} objective, since they increase the effective sample size for the same latent variable and drive posterior concentration at those inputs. Additional discussion of aleatoric uncertainty, the role of $\lambda$, and on-/off-dataset behavior is provided in Appendix~\ref{app:edlbehavior}.

\section{Experiments}\label{sec:experiments}

% \textcolor{red}{We conducted experiments on both a synthetic setting and real-world datasets to evaluate the effectiveness of the proposed approach.}
% We conduct experiments on both a synthetic setting and real-world datasets to evaluate the effectiveness of the proposed approach. The synthetic setting tests uncertainty behavior under heteroscedastic noise, while UCI and UTKFace evaluate performance in practical regression tasks. We compare against evidential, Bayesian, and ensemble baselines on accuracy, calibration, and test-time efficiency.
\revise{We evaluate the proposed approach on both synthetic and real-world datasets. The synthetic experiment examines uncertainty behavior under heteroscedastic noise, while the UCI and UTKFace benchmarks assess performance on real-world regression tasks. We compare against evidential, Bayesian, and ensemble baselines in terms of predictive accuracy, uncertainty estimation, and test-time efficiency.}
\subsection{Synthetic examples: 1D  regression}\label{sec:toy_heter}
\begin{figure}
    \centering
    \vspace{-5mm}\hspace{-6mm}
    \includegraphics[width=\linewidth]{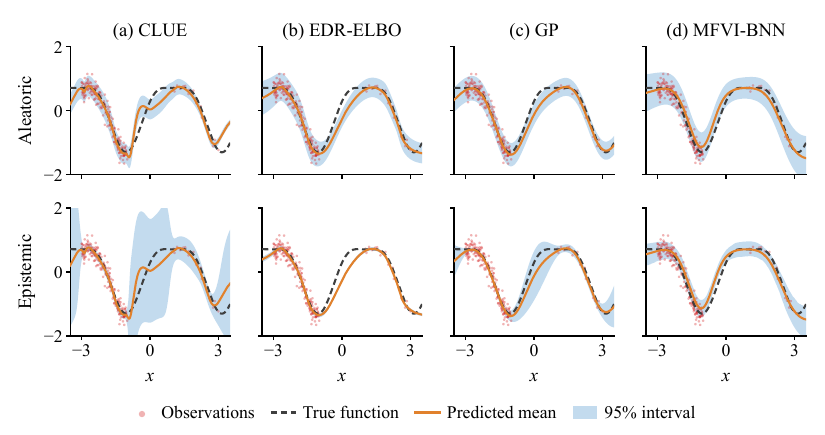}
    \vspace{-2mm}
    \caption{Aleatoric (first row) and epistemic (second row) uncertainty for CLUE, EDR-ELBO, GP, and MFVI-BNN under unknown heteroscedastic noise. \revise{CLUE closely matches GP in capturing heteroscedastic noise and data-dependent epistemic uncertainty contraction, whereas EDR-ELBO overestimates aleatoric uncertainty and shows weak sensitivity to data density.}}
    \label{fig:toyheter-main}
\end{figure}

% The true observation noise standard deviation is $\sigma_{\mathrm{obs}}=0.2$ for $x\in[-3,-1]$ and $\sigma_{\mathrm{obs}}=0.1$ for $x\in[1,3]$.

We consider regression with unknown heteroscedastic observation noise,
evaluating whether our proposed CLUE can capture both aleatoric and epistemic uncertainty.
A well-specified model should align aleatoric uncertainty with the true
observation noise while expressing epistemic uncertainty in regions with limited
data coverage. We compare CLUE against evidential deep regression (EDR,~\citet{amini2020deep}) trained using canonical ELBO objective~(EDR-ELBO), two independent Gaussian Process Models~(GP), and Bayesian Neural Network with mean field Gaussian variational inference~\citep{blundell2015weight}~(MFVI-BNN); with detailed experiment setup and additional baselines, including
evidential deep regression trained with out-of-distribution regularization~(EDR-OOD) and deep ensembles~\citep{lakshminarayanan2017simple} provided in Appendix~\ref{app:1dtoy}.

\paragraph{Aleatoric calibration.}
The first row of Figure~\ref{fig:toyheter-main} shows predictive means with
aleatoric uncertainty visualized as $\pm 2$ standard-deviation bands. CLUE and
GPR produce well-aligned aleatoric uncertainty: roughly $95\%$ of training
samples fall within the $95\%$ predictive intervals, and the different noise
levels across input regions are clearly distinguished. In contrast, EDR-ELBO
substantially overestimates observation noise, with intervals covering nearly all
training points. This reflects its lack of cross-input dependency, which prevents
noise-related information from propagating across nearby inputs. While EDL-style
aleatoric uncertainty can become asymptotically calibrated with repeated
observations at the same input, as discussed in Appendix~\ref{app:edlbehavior},
CLUE achieves accurate noise estimation more data-efficiently through latent
dependency.

\paragraph{Epistemic contraction.}\label{app:toy_heter}
The second row of Figure~\ref{fig:toyheter-main} shows epistemic uncertainty
under the same setting. GPR again serves as a reference, with uncertainty that
contracts in dense regions, remains elevated in sparse regions, and increases
outside the training support. CLUE qualitatively matches this behavior: correlation in
the latent predictive mean allows epistemic uncertainty to propagate across
nearby inputs, even under input-dependent observation noise. 
By contrast, EDR-ELBO is weakly sensitive to data density, since its independent
latent structure only reduces epistemic uncertainty at observed inputs and does
not propagate this reduction nearby. MFVI-BNN identifies dense and unsupported
regions, but tends to underestimate epistemic uncertainty in intermediate
regions, aligned with previous observation~\citep{foong2020expressiveness}. Overall, these results show the effectiveness of CLUE under the
heteroscedastic setting, preserving structured epistemic uncertainty while
accurately estimating input-dependent aleatoric noise.

\begin{table}[t]
\centering
\caption{UCI regression results. RMSE, NLL, and ECE are reported as mean $\pm$ standard \revise{deviation} over $3$ seeds; test time is reported in milliseconds. Deep ensembles average predictions from $5$ independently trained models, and MFVI-BNN uses $20$ stochastic forward passes at test time. The \textbf{Bold} font indicate the lowest mean value in each row (including ties).}
\label{tab:uci-main}
\scriptsize
\setlength{\tabcolsep}{4pt}
\resizebox{\linewidth}{!}{%
\begin{tabular}{l >{\columncolor{gray!15}}c >{\columncolor{gray!15}}c c c | c c}
\toprule
& \multicolumn{6}{c}{\textbf{RMSE}} \\
\cmidrule(lr){2-7}
Dataset & CLUE & CLUE-H & EDR & EDR-ELBO & MFVI-BNN & Ensemble \\
\midrule
Concrete & $4.002 \pm 0.278$ & $4.098 \pm 0.299$ & $4.404 \pm 0.600$ & $4.576 \pm 0.509$ & $3.929 \pm 0.250$ & {\bfseries\boldmath$3.881 \pm 0.020$} \\
Housing  & $2.393 \pm 0.108$ & $2.254 \pm 0.137$ & $2.376 \pm 0.183$ & $2.386 \pm 0.135$ & {\bfseries\boldmath$2.202 \pm 0.119$} & $2.274 \pm 0.017$ \\
Yacht    & $0.474 \pm 0.032$ & $0.468 \pm 0.029$ & $0.498 \pm 0.040$ & $0.504 \pm 0.026$ & {\bfseries\boldmath$0.450 \pm 0.035$} & $0.489 \pm 0.001$ \\
Energy   & $0.374 \pm 0.040$ & $0.424 \pm 0.070$ & $0.438 \pm 0.013$ & $0.707 \pm 0.141$ & {\bfseries\boldmath$0.347 \pm 0.048$} & $0.663 \pm 0.037$ \\
Airfoil  & $1.110 \pm 0.049$ & $1.159 \pm 0.068$ & $1.475 \pm 0.076$ & $2.803 \pm 0.093$ & $1.134 \pm 0.057$ & {\bfseries\boldmath$1.029 \pm 0.012$} \\
\midrule
& \multicolumn{6}{c}{\textbf{NLL}} \\
\cmidrule(lr){2-7}
Dataset & CLUE & CLUE-H & EDR & EDR-ELBO & MFVI-BNN & Ensemble \\
\midrule
Concrete & $0.253 \pm 0.172$ & {\bfseries\boldmath$0.076 \pm 0.083$} & $0.794 \pm 0.202$ & $31.458 \pm 26.281$ & $14.388 \pm 1.559$ & $2.426 \pm 0.515$ \\
Housing  & $0.449 \pm 0.116$ & {\bfseries\boldmath$0.136 \pm 0.067$} & $1.564 \pm 0.827$ & $8.798 \pm 13.140$ & $8.718 \pm 0.309$ & $3.788 \pm 0.989$ \\
Yacht    & $0.502 \pm 0.206$ & $0.471 \pm 0.239$ & {\bfseries\boldmath$-0.529 \pm 0.299$} & $-0.401 \pm 0.160$ & $0.810 \pm 1.916$ & $21.292 \pm 2.533$ \\
Energy   & $-0.943 \pm 0.006$ & $-0.729 \pm 0.027$ & $-1.659 \pm 0.163$ & $5.807 \pm 3.064$ & {\bfseries\boldmath$-1.961 \pm 0.159$} & $-0.143 \pm 0.153$ \\
Airfoil  & {\bfseries\boldmath$-0.406 \pm 0.052$} & $-0.228 \pm 0.038$ & $0.258 \pm 0.402$ & $1.589 \pm 0.973$ & $1.062 \pm 0.612$ & $0.300 \pm 0.101$ \\
\midrule
& \multicolumn{6}{c}{\textbf{ECE}} \\
\cmidrule(lr){2-7}
Dataset & CLUE & CLUE-H & EDR & EDR-ELBO & MFVI-BNN & Ensemble \\
\midrule
Concrete & {\bfseries\boldmath$0.044 \pm 0.007$} & $0.076 \pm 0.009$ & $0.109 \pm 0.030$ & $0.172 \pm 0.036$ & $0.104 \pm 0.009$ & $0.076 \pm 0.005$ \\
Housing  & $0.058 \pm 0.004$ & {\bfseries\boldmath$0.036 \pm 0.006$} & $0.176 \pm 0.030$ & $0.149 \pm 0.023$ & $0.153 \pm 0.013$ & $0.060 \pm 0.006$ \\
Yacht    & $0.207 \pm 0.017$ & $0.194 \pm 0.022$ & $0.117 \pm 0.065$ & $0.144 \pm 0.006$ & {\bfseries\boldmath$0.075 \pm 0.031$} & $0.117 \pm 0.015$ \\
Energy   & $0.192 \pm 0.013$ & $0.203 \pm 0.011$ & $0.073 \pm 0.027$ & $0.180 \pm 0.037$ & {\bfseries\boldmath$0.052 \pm 0.039$} & $0.226 \pm 0.006$ \\
Airfoil  & {\bfseries\boldmath$0.037 \pm 0.005$} & $0.101 \pm 0.018$ & $0.102 \pm 0.010$ & $0.112 \pm 0.016$ & $0.102 \pm 0.019$ & $0.076 \pm 0.005$ \\
\midrule
& \multicolumn{6}{c}{\textbf{Test Time (ms)}} \\
\cmidrule(lr){2-7}
Dataset & CLUE & CLUE-H & EDR & EDR-ELBO & MFVI-BNN & Ensemble \\
\midrule
Concrete & {\bfseries\boldmath$0.729$} & $0.812$ & $0.749$ & $0.747$ & $17.712$ & $3.553$ \\
Housing  & $0.623$ & $0.696$ & $0.621$ & {\bfseries\boldmath$0.620$} & $15.298$ & $2.972$ \\
Yacht    & $0.586$ & $0.651$ & {\bfseries\boldmath$0.582$} & {\bfseries\boldmath$0.582$} & $14.306$ & $2.648$ \\
Energy   & $0.688$ & $0.754$ & $0.702$ & {\bfseries\boldmath$0.682$} & $16.162$ & $3.267$ \\
Airfoil  & $0.848$ & $0.918$ & $0.852$ & {\bfseries\boldmath$0.837$} & $19.198$ & $4.034$ \\
\bottomrule
\end{tabular}}
\end{table}

We further evaluate whether these benefits of CLUE persist on real-world tabular regression dataset. Table~\ref{tab:uci-main} evaluates predictive accuracy, probabilistic prediction quality, calibration, and test-time cost on five UCI regression benchmarks. Overall, both the homoscedastic variant of CLUE and its heteroscedastic extension, CLUE-H, remain competitive with strong Bayesian and ensemble baselines while retaining the single-forward-pass efficiency of evidential methods. For RMSE, MFVI-BNN obtains the best result on three datasets and the
ensemble performs best on \texttt{Airfoil} and \texttt{Concrete}, indicating that sampling-based Bayesian
approaches can provide strong point prediction accuracy. Nevertheless, among
single-pass evidential methods, either CLUE or CLUE-H achieves the lowest RMSE
on all five datasets, showing that the proposed correlated latent structure
does not compromise predictive accuracy. More importantly, the proposed methods
perform strongly on uncertainty-sensitive metrics: CLUE-H achieves the best NLL
on \texttt{Concrete} and \texttt{Housing}, CLUE achieves the best NLL on \texttt{Airfoil}, and CLUE or
CLUE-H obtains the lowest ECE on \texttt{Concrete}, \texttt{Housing}, and \texttt{Airfoil}. These results
suggest that modeling correlated latent uncertainty can improve probabilistic
prediction and calibration over prior evidential baselines. 

The test-time results further \revise{demonstrate} the computational advantage of CLUE.
CLUE and CLUE-H require only a single forward pass and have test times below
1 ms across all datasets, comparable to EDR and EDR-ELBO. In contrast,
MFVI-BNN and deep ensembles require substantially higher inference cost, with
MFVI-BNN taking roughly 14--19 ms and ensembles taking roughly 2.6--4.0 ms per
test input. 
With significantly larger computational
overhead, MFVI-BNN and ensembles sometimes can achieve lower RMSE
or better calibration. However, as observed in Table~\ref{tab:uci-main}, the NLL by MFVI-BNN %incurs higher test-time computation due to multiple stochastic forward passes, its NLL 
remains poor on several datasets, potentially due to the limited expressiveness of the mean-field variational family in representing posterior uncertainty~\citep{foong2020expressiveness}. 
%Thus, although MFVI-BNN and ensembles sometimes achieve lower RMSE or better calibration, they do so with significantly larger computational overhead. 
CLUE therefore offers a favorable tradeoff: it preserves the speed of
single-pass evidential learning while improving uncertainty quality on several
datasets and remaining competitive with more expensive Bayesian and ensemble
methods. We provide an additional perturbation-based analysis in Appendix~\ref{app:clue-bayesian-behavior}, showing that CLUE and CLUE-H preserve the Bayesian-like behavior of increasing epistemic uncertainty under controlled input noise.

\subsection{Age prediction on UTKFace}

\begin{figure*}[th]
\centering
% {\small{(a) Results on UTKFace held-out test set}\par}
\caption{UTKFace held-out test results (mean $\pm$ standard deviation over three seeds). MFVI-BNN and MC Dropout use 30 stochastic forward passes at test time.}
\scriptsize
% \resizebox{\linewidth}{!}{%
\begin{tabular}{l c c c c c}
\toprule
\textbf{Method} & \textbf{RMSE} & \textbf{MAE} & \textbf{NLL} & \textbf{CRPS} & \textbf{Test time (s)} \\
\midrule
MFVI-BNN & $7.173\pm0.107$ & $5.103\pm0.093$ & $3.376\pm0.024$ & $3.738\pm0.053$ & $6.895$ \\
MC Dropout & $7.182\pm0.086$ & $5.074\pm0.124$ & $\textbf{3.307}\pm0.047$ & $3.704\pm0.059$ & $6.953$ \\
EDR & $7.141\pm0.069$ & $5.113\pm0.051$ & $3.536\pm0.025$ & $3.883\pm0.011$ & $0.230$ \\
EDR-ELBO & $7.134\pm0.050$ & $5.097\pm0.085$ & $3.508\pm0.096$ & $3.865\pm0.059$ & $0.230$ \\
\rowcolor{gray!15}
CLUE & $6.987\pm0.099$ & $4.940\pm0.147$ & $4.660\pm0.033$ & $3.925\pm0.101$ & $0.231$ \\
\rowcolor{gray!15}
CLUE-H & $\textbf{6.940}\pm0.058$ & $\textbf{4.836}\pm0.053$ & $3.350\pm0.330$ & $\textbf{3.545}\pm0.074$ & $0.230$ \\
\bottomrule
\end{tabular}
% }
\label{fig:utkface-results}
\end{figure*}

Finally, we test whether correlated-latent evidential inference remains useful
on a larger-scale structured dataset using UTKFace~\citep{zhifei2017cvpr}. As shown in
Figure~\ref{fig:utkface-results}, CLUE-H achieves the best performance across almost all
held-out test metrics, obtaining the lowest RMSE, MAE and CRPS, and second best NLL. Compared
with standard evidential baselines, CLUE-H improves both point prediction and
probabilistic prediction quality, while maintaining the same single-pass test
time as EDR and EDR-ELBO. In contrast, Bayesian and sampling-based methods such
as MFVI-BNN and MC Dropout impose substantially greater computational cost at test time, around
$30\times$ slower than CLUE-H in this experiment. These results suggest that
the correlated-latent formulation scales beyond small tabular benchmarks and
remains computationally efficient in a more realistic prediction setting.

\begin{wrapfigure}{r}{0.4\textwidth}
\centering
\begin{tikzpicture}[scale=0.7, transform shape, x=14cm,y=5.2cm,line cap=round,line join=round]

    \definecolor{idealcol}{HTML}{2F2F2F}
    \definecolor{bbbcol}{HTML}{1F77B4}
    \definecolor{edrcol}{HTML}{FF7F0E}
    \definecolor{edrelbocol}{HTML}{8C564B}
    \definecolor{mcdcol}{HTML}{2CA02C}
    \definecolor{cluecol}{HTML}{D62728}
    \definecolor{cluehcol}{HTML}{9467BD}
    \definecolor{gridcol}{HTML}{E5E7EB}

    \foreach \x/\lab in {0.50/0.50,0.80/0.80,0.90/0.90,0.95/0.95} {
        \draw[gridcol] (\x,0.00) -- (\x,0.95);
        \node[font=\normalsize,anchor=north] at (\x,0.00) {\lab};
    }
    \foreach \y/\lab in {0.00/0.00,0.25/0.25,0.50/0.50,0.75/0.75,0.95/0.95} {
        \draw[gridcol] (0.50,\y) -- (0.95,\y);
        \node[font=\normalsize,anchor=east] at (0.50,\y) {\lab};
    }

    \draw[->,line width=0.8pt] (0.50,0.00) -- (0.963,0.00);
    \draw[->,line width=0.8pt] (0.50,0.00) -- (0.50,0.973);
    \node[font=\normalsize] at (0.73,-0.10) {Nominal coverage};
    \node[font=\normalsize,rotate=90] at (0.435,0.49) {Empirical coverage};

    \draw[idealcol,line width=1.0pt] plot coordinates {(0.50,0.50) (0.80,0.80) (0.90,0.90) (0.95,0.95)};
    \draw[bbbcol,densely dashed,line width=1.0pt] plot coordinates {(0.50,0.457) (0.80,0.726) (0.90,0.827) (0.95,0.883)};
    \draw[edrcol,dotted,line width=1.1pt] plot coordinates {(0.50,0.280) (0.80,0.520) (0.90,0.649) (0.95,0.744)};
    \draw[edrelbocol,dash pattern=on 2pt off 1pt on 0.5pt off 1pt,line width=1.0pt] plot coordinates {(0.50,0.309) (0.80,0.557) (0.90,0.673) (0.95,0.757)};
    \draw[mcdcol,dash pattern=on 3pt off 1.5pt,line width=1.0pt] plot coordinates {(0.50,0.505) (0.80,0.769) (0.90,0.859) (0.95,0.906)};
    \draw[cluecol,line width=1.2pt] plot coordinates {(0.50,0.344) (0.80,0.546) (0.90,0.635) (0.95,0.698)};
    \draw[cluehcol,line width=1.3pt] plot coordinates {(0.50,0.447) (0.80,0.713) (0.90,0.813) (0.95,0.871)};

    \foreach \x/\y/\e in {0.50/0.457/0.019,0.80/0.726/0.023,0.90/0.827/0.019,0.95/0.883/0.018} {
        \draw[bbbcol,line width=0.65pt] (\x,{\y-\e}) -- (\x,{\y+\e});
        \draw[bbbcol,line width=0.65pt] ({\x-0.004},{\y-\e}) -- ({\x+0.004},{\y-\e});
        \draw[bbbcol,line width=0.65pt] ({\x-0.004},{\y+\e}) -- ({\x+0.004},{\y+\e});
    }
    \foreach \x/\y/\e in {0.50/0.280/0.021,0.80/0.520/0.021,0.90/0.649/0.010,0.95/0.744/0.003} {
        \draw[edrcol,line width=0.65pt] (\x,{\y-\e}) -- (\x,{\y+\e});
        \draw[edrcol,line width=0.65pt] ({\x-0.004},{\y-\e}) -- ({\x+0.004},{\y-\e});
        \draw[edrcol,line width=0.65pt] ({\x-0.004},{\y+\e}) -- ({\x+0.004},{\y+\e});
    }
    \foreach \x/\y/\e in {0.50/0.309/0.036,0.80/0.557/0.052,0.90/0.673/0.050,0.95/0.757/0.047} {
        \draw[edrelbocol,line width=0.65pt] (\x,{\y-\e}) -- (\x,{\y+\e});
        \draw[edrelbocol,line width=0.65pt] ({\x-0.004},{\y-\e}) -- ({\x+0.004},{\y-\e});
        \draw[edrelbocol,line width=0.65pt] ({\x-0.004},{\y+\e}) -- ({\x+0.004},{\y+\e});
    }
    \foreach \x/\y/\e in {0.50/0.505/0.058,0.80/0.769/0.076,0.90/0.859/0.062,0.95/0.906/0.049} {
        \draw[mcdcol,line width=0.65pt] (\x,{\y-\e}) -- (\x,{\y+\e});
        \draw[mcdcol,line width=0.65pt] ({\x-0.004},{\y-\e}) -- ({\x+0.004},{\y-\e});
        \draw[mcdcol,line width=0.65pt] ({\x-0.004},{\y+\e}) -- ({\x+0.004},{\y+\e});
    }
    \foreach \x/\y/\e in {0.50/0.344/0.027,0.80/0.546/0.017,0.90/0.635/0.015,0.95/0.698/0.014} {
        \draw[cluecol,line width=0.65pt] (\x,{\y-\e}) -- (\x,{\y+\e});
        \draw[cluecol,line width=0.65pt] ({\x-0.004},{\y-\e}) -- ({\x+0.004},{\y-\e});
        \draw[cluecol,line width=0.65pt] ({\x-0.004},{\y+\e}) -- ({\x+0.004},{\y+\e});
    }
    \foreach \x/\y/\e in {0.50/0.447/0.091,0.80/0.713/0.108,0.90/0.813/0.095,0.95/0.871/0.079} {
        \draw[cluehcol,line width=0.65pt] (\x,{\y-\e}) -- (\x,{\y+\e});
        \draw[cluehcol,line width=0.65pt] ({\x-0.004},{\y-\e}) -- ({\x+0.004},{\y-\e});
        \draw[cluehcol,line width=0.65pt] ({\x-0.004},{\y+\e}) -- ({\x+0.004},{\y+\e});
    }

    \foreach \x/\y in {0.50/0.457,0.80/0.726,0.90/0.827,0.95/0.883} \fill[bbbcol] (\x,\y) circle (1.1pt);
    \foreach \x/\y in {0.50/0.280,0.80/0.520,0.90/0.649,0.95/0.744} \fill[edrcol] (\x,\y) circle (1.1pt);
    \foreach \x/\y in {0.50/0.309,0.80/0.557,0.90/0.673,0.95/0.757} \fill[edrelbocol] (\x,\y) circle (1.1pt);
    \foreach \x/\y in {0.50/0.505,0.80/0.769,0.90/0.859,0.95/0.906} \fill[mcdcol] (\x,\y) circle (1.1pt);
    \foreach \x/\y in {0.50/0.344,0.80/0.546,0.90/0.635,0.95/0.698} \fill[cluecol] (\x,\y) circle (1.1pt);
    \foreach \x/\y in {0.50/0.447,0.80/0.713,0.90/0.813,0.95/0.871} \fill[cluehcol] (\x,\y) circle (1.1pt);

    \draw[idealcol,line width=1.0pt] (0.60,0.22) -- (0.625,0.22);
    \node[font=\small,anchor=west] at (0.63,0.22) {Ideal};

    \draw[bbbcol,densely dashed,line width=1.0pt] (0.60,0.17) -- (0.625,0.17);
    \node[font=\small,anchor=west] at (0.63,0.17) {MFVI-BNN};

    \draw[edrcol,dotted,line width=1.1pt] (0.60,0.12) -- (0.625,0.12);
    \node[font=\small,anchor=west] at (0.63,0.12) {EDR};

    \draw[edrelbocol,dash pattern=on 2pt off 1pt on 0.5pt off 1pt,line width=1.0pt] (0.60,0.07) -- (0.625,0.07);
    \node[font=\small,anchor=west] at (0.63,0.07) {EDR-ELBO};

    \draw[mcdcol,dash pattern=on 3pt off 1.5pt,line width=1.0pt] (0.79,0.17) -- (0.815,0.17);
    \node[font=\small,anchor=west] at (0.82,0.17) {MC Dropout};

    \draw[cluecol,line width=1.2pt] (0.79,0.12) -- (0.815,0.12);
    \node[font=\small,anchor=west] at (0.82,0.12) {CLUE};

    \draw[cluehcol,line width=1.3pt] (0.79,0.07) -- (0.815,0.07);
    \node[font=\small,anchor=west] at (0.82,0.07) {CLUE-H};

\end{tikzpicture}
\caption{Empirical versus nominal coverage for central predictive intervals at nominal levels $50\%$, $80\%$, $90\%$, and $95\%$; vertical error bars show one standard deviation across seeds.}
\end{wrapfigure}
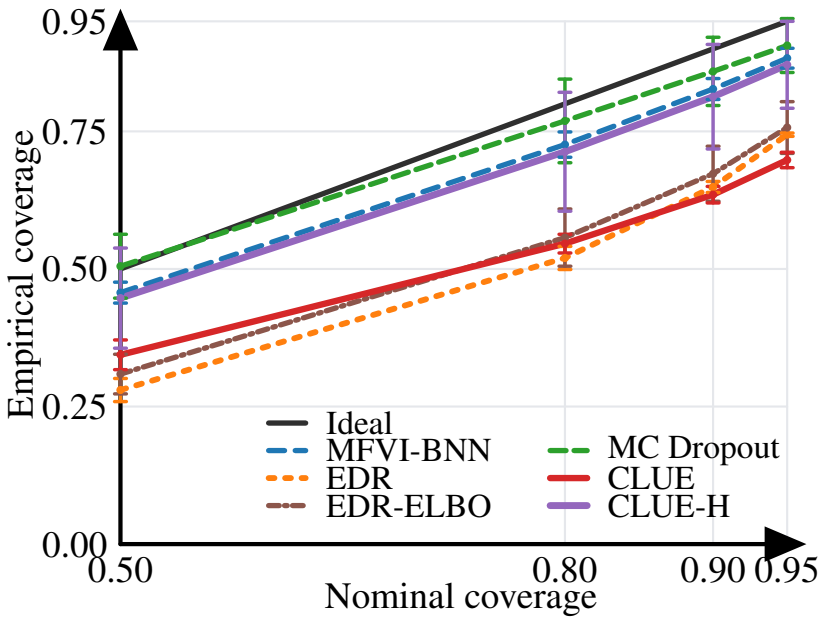

The calibration curve provides further evidence for the benefit of the
heteroscedastic \revise{CLUE} variant. CLUE-H closely follows the ideal
empirical-versus-nominal coverage curve, indicating well-calibrated predictive
intervals. By contrast, EDR severely under-covers across all nominal confidence
levels, suggesting overconfident uncertainty estimates, while the
homoscedastic CLUE variant also under-covers relative to CLUE-H. This gap is
consistent with the heteroscedastic nature of age prediction in UTKFace: the
amount of predictive noise can vary substantially across images due to
differences in age range, facial appearance, pose, illumination, and image
quality. CLUE-H appears to better capture
this input-dependent uncertainty, producing intervals that are both more
accurate and better calibrated. Overall, CLUE-H provides the most favorable
tradeoff on UTKFace: it matches the efficiency of single-pass evidential
methods while achieving stronger accuracy, sharper probabilistic scores, and
substantially better interval calibration.

\section{\revise{Summary} and limitations}\label{sec:summary}

We presented CLUE, a single-pass deep uncertainty estimation method
which addresses the pathological uncertainty behavior of EDL by introducing kernel-based latent dependence, enabling cross-input information propagation while retaining single-forward-pass prediction. Experiments on toy, UCI, and UTKFace regression tasks show improved uncertainty quality, calibration, and Bayesian-like contraction with efficient test-time prediction.

CLUE is designed as a middle ground between standard evidential learning and full joint Bayesian inference, and this tradeoff comes with limitations. CLUE does not perform exact joint posterior inference; instead, it amortizes query-wise posterior marginals and uses a factorized likelihood approximation to aggregate information from training observations. Thus, dependencies among training latents are not fully represented.
% , and the resulting uncertainty estimates should be interpreted as approximate rather than as exact GP or full Bayesian posterior uncertainty. 
Moreover, although CLUE remains efficient at test time, its training objective is slightly more expensive than standard EDL due to message aggregation.

Like other probabilistic machine learning models, CLUE is also subject to model mismatch. 
% Its uncertainty propagation depends on a kernel-induced latent prior, so
Misspecified kernels may cause evidence to propagate too broadly, too weakly, or to semantically inappropriate regions. The quality of the resulting uncertainty estimates also depends on how well the chosen likelihood family matches the data-generating process. 
% If these modeling assumptions are misspecified, CLUE's uncertainty estimates may partly reflect the assumed model rather than true epistemic or aleatoric uncertainty. 
Developing learned kernels, robust likelihoods, and diagnostics for misspecification are important directions for future work.

% \newpage
\begin{ack}
% \mytodo{Funding acknowledgment}
This work was supported in part by the U.S. National Science Foundation~(NSF) grants SHF-2215573, and IIS-2212419. The work of W. Zhao and C. Tian was supported in part by NSF via grants DMS-2312173 and ECCS-2433631. Portions of this research were conducted with the advanced computing resources provided by Texas A\&M High Performance Research Computing.

% Use unnumbered first level headings for the acknowledgments. All acknowledgments

% Do {\bf not} include this section in the anonymized submission, only in the final paper. You can use the \texttt{ack} environment provided in the style file to automatically hide this section in the anonymized submission.
\end{ack}

\newpage
%%%%%%%%%% References %%%%%%%%%%
\small
\bibliographystyle{apalike}
\bibliography{example_paper}

%%%%%%%%%%%%%%%%%%%%%%%%%%%%%%%%%%%%%%%%%%%%%%%%%%%%%%%%%%%%
\newpage
\appendix

\startcontents[appendix]

\section*{Appendix Contents}
\printcontents[appendix]{}{1}{}

\newpage

\section{Related works}\label{app:related-works}
\subsection{Evidential deep learning: Models and critiques}
Evidential deep learning (EDL) is a class of uncertainty-aware \revise{deep} learning methods that aim to \revise{predict the} uncertainty \revise{in supervised learning task} using a single neural network by modeling a meta distribution over predictive probabilities~\citep{sensoy2018evidential,malinin2018predictive,amini2020deep,malinin2020regression, ulmer2021prior,charpentier2020posterior,charpentier2021natural,stadler2021graph,ye2024uncertainty,yoon2025uncertainty}. Most EDL approaches parameterize this meta distribution using conjugate exponential-family priors, such as Dirichlet distributions for classification or normal–inverse-gamma distributions for regression, and learn its parameters via empirical risk minimization~\citep{sensoy2018evidential,malinin2018predictive,amini2020deep,malinin2020regression}. Early works motivated EDL as a computationally efficient alternative to Bayesian inference and ensemble-based methods, claiming the ability to disentangle aleatoric and epistemic uncertainty with a single forward pass.

Despite their empirical success, particularly in out-of-distribution detection, a growing body of work has raised fundamental concerns regarding the statistical meaning of uncertainty estimates produced by EDL~\citep{bengs2022pitfalls,bengs2023second,juergens2024epistemic,shen2024uncertainty}. Early critiques showed that epistemic uncertainty learned via common EDL objectives may fail to decrease with increasing data and may not vanish asymptotically, contradicting basic desiderata of \emph{epistemic uncertainty}~\citep{bengs2022pitfalls}. Subsequent theoretical analyses~\citep{bengs2023second, juergens2024epistemic} demonstrated that, under mild assumptions, no proper scoring rule exists for learning second-order (meta) distributions from first-order observations, implying intrinsic limitations of loss-based EDL training. More recent work further established that a broad class of EDL objectives implicitly enforces convergence to a fixed, sample-size-independent target distribution, leading to spurious representations of both epistemic and aleatoric uncertainty~\citep{shen2024uncertainty}. These studies also argue that the empirical effectiveness of EDL is better explained by its close connection to energy-based out-of-distribution detection rather than faithful uncertainty quantification~\citep{juergens2024epistemic, shen2024uncertainty}.

Complementing recent critiques of evidential learning, we show that the observed uncertainty pathologies arise naturally from interpreting standard EDL objectives as amortized variational inference with independent latent structure. This insight motivates CLUE, a minimal extension that injects latent correlation to recover desirable epistemic uncertainty behavior while retaining the computational advantages of EDL.

\subsection{Bayesian neural networks and Gaussian processes}

Bayesian neural networks (BNNs)~\citep{lampinen2001bayesian, titterington2004bayesian, neal2012bayesian,blundell2015weight,gal2016dropout, gal2017concretedropout} and Gaussian processes (GPs)~\citep{williams2006gaussian} provide principled frameworks for uncertainty quantification by explicitly modeling uncertainty over functions or model parameters. In these approaches, \revise{uncertainty is estimated using the posterior distribution conditioned on observed data and test input}, naturally decomposing into \emph{aleatoric uncertainty} due to noise in the data and \emph{epistemic uncertainty} reflecting limited knowledge. This explicit representation of model uncertainty ensures that epistemic uncertainty decreases as more data are observed and vanishes asymptotically under appropriate conditions, making Bayesian methods a natural reference point for evaluating the faithfulness of learned uncertainty estimates.

Gaussian processes regression~\citep{williams2006gaussian} is a nonparametric Bayesian approach with analytically tractable posterior inference and well-calibrated uncertainty estimates. While classical GP models provide strong theoretical guarantees, their computational cost scales cubically with the number of training samples, motivating extensive work on sparse approximations~\citep{titsias2009variational, matthews2016sparse}, inducing point methods~\citep{quinonero2005unifying}, and deep GP extensions~\citep{damianou2013deep} to improve scalability and expressiveness. Bayesian neural networks extend Bayesian inference to deep parametric models but require approximate inference techniques such as variational inference~\citep{blei2017variational}, Laplace approximations~\citep{ritter2018scalable}, or \revise{{Markov Chain Monte Carlo}}~(MCMC)~\citep{metropolis1953equation, neal2012bayesian, welling2011bayesian}, which can introduce additional approximation error and computational overhead.

To balance theoretical rigor with practical efficiency, several approximate Bayesian methods have been proposed~\citep{blundell2015weight}, including deep ensembles~\citep{lakshminarayanan2017simple} and MC dropout~\citep{gal2016dropout, gal2017concretedropout}, which approximate Bayesian model through explicit model stochasticity. Although these methods do not yield exact posterior inference, they introduce meaningful model variability and demonstrate empirical advantages in uncertainty-sensitive tasks~\citep{blundell2015weight, gal2016dropout, gal2017concretedropout, kendall2017uncertainties}. Compared to deterministic single-pass approaches, including evidential learning~\citep{sensoy2018evidential,malinin2018predictive,amini2020deep,malinin2020regression, ulmer2021prior,charpentier2020posterior,charpentier2021natural,stadler2021graph,ye2024uncertainty,yoon2025uncertainty}, Bayesian learning frameworks explicitly account for the role of model uncertainty in producing reliable epistemic uncertainty estimates.

% \mytodo{Do we need to discuss about amortized variational inference, AVI for GPs, BNN distillation, etc? }

\newpage

\section{A review of evidential deep learning}\label{app:edlreview}

This section reviews representative evidential deep learning for both classification and
regression~\citep{sensoy2018evidential,malinin2018predictive,amini2020deep,malinin2020regression}, with an emphasis on how higher-order predictive distributions are
used to represent epistemic uncertainty. For a recent critical review and unifying analysis of evidential deep learning,
see ~\cite{shen2024uncertainty}, who study EDL as learning a
meta-distribution over predictive distributions, unify several commonly used
objectives, and analyze limitations of the resulting epistemic uncertainty
estimates.
\subsection{Evidential classification: Dirichlet--Categorical model}\label{app:edl-classification}
We consider a standard supervised classification setting.
Let $\mathcal{D} = \{(\mathbf{x}_i, y_i)\}_{i = 1}^N$ denote a labeled dataset, where
$\mathbf{x}_i \in \mathbb{R}^d$ is an input feature vector and 
$y_i \in \{1,\dots,K\}$ is the corresponding class label.
Given an input $\mathbf{x}_i$, the network outputs non-negative evidence
$\mathbf{e}_{\boldsymbol\theta}(\mathbf{x}_i) \in \mathbb{R}_+^K$ for the $K$ classes.
Evidence is mapped to Dirichlet concentration parameters via
\begin{equation*}
    \boldsymbol{\alpha}_{\boldsymbol\theta}(\mathbf{x}_i) = \mathbf{e}_{\boldsymbol\theta}(\mathbf{x}_i) + \mathbf{1},
\end{equation*}
parameterizing a Dirichlet distribution over latent class probabilities:
\begin{equation*}
    \mathbf{p} \sim \mathrm{Dir}(\boldsymbol{\alpha}).
\end{equation*}

\paragraph{EDL loss.}
The original EDL~\citep{sensoy2018evidential} loss consists of an 
expected cross-entropy term under the Dirichlet posterior and a 
regularization term discouraging unwarranted evidence:
\begin{equation}
\label{eq:edl-classification-loss}
\begin{split}
\mathcal{L}_{\text{EDL}}
& = 
\mathbb{E}_{\mathbf{p}\sim \mathrm{Dir}(\boldsymbol{\alpha}_{\boldsymbol\theta}(\mathbf{x}_i))}[H(\mathbf{p}, y_i)] + \lambda\,
\mathrm{KL}\!\left[
   \mathrm{Dir}(\boldsymbol{\alpha}_{\boldsymbol\theta}(\mathbf{x}_i))\,\|\,\mathrm{Dir}(\mathbf{1})
\right],
\end{split}
\end{equation}
where $\lambda > 0$ controls the strength of the regularization.

\paragraph{Predictive distribution and epistemic uncertainty.}
The predictive categorical distribution is given by the Dirichlet mean:
\begin{equation*}
    p(y=k \mid \mathbf{x}) = \frac{\alpha_k}{S}, \qquad 
    S = \sum_{k=1}^K \alpha_k.
\end{equation*}
The total concentration $S$ serves as a measure of epistemic uncertainty, commonly summarized as
$u(\mathbf{x}) = K / S$.

\subsection{Prior network: Dirichlet models with explicit OOD supervision}\label{app:priornet}
\paragraph{Model.}
Prior Networks (PNs)~\citep{malinin2018predictive} adopt the same
Dirichlet--Categorical model as evidential classification.
Given an input $\mathbf{x}$, a neural network outputs Dirichlet concentration
parameters $\boldsymbol{\alpha}_{\boldsymbol{\theta}}(\mathbf{x}) \in \mathbb{R}_+^K$,
defining a distribution over latent class probabilities
$\mathbf{p} \sim \mathrm{Dir}(\boldsymbol{\alpha}_{\boldsymbol{\theta}}(\mathbf{x}))$
and a predictive categorical distribution given by the Dirichlet mean.
As in evidential learning, the total concentration controls epistemic uncertainty.

\paragraph{Training objective (forward KL).}
Unlike standard evidential learning, Prior Networks are trained by minimizing a
\emph{forward} Kullback--Leibler divergence between the predicted Dirichlet
distribution and a target Dirichlet distribution,
\[
\mathcal{L}_{\text{PN}}
=
\mathrm{KL}\!\left(
\mathrm{Dir}(\boldsymbol{\alpha}^{\star})
\;\|\;
\mathrm{Dir}(\boldsymbol{\alpha}_{\boldsymbol{\theta}}(\mathbf{x}))
\right).
\]
where $\boldsymbol{\alpha}^{\star}$ specifies the desired predictive behavior.
For in-distribution inputs, $\boldsymbol{\alpha}^{\star}$ is chosen to be
class-specific and concentrated, encouraging confident predictions, while for
out-of-distribution inputs, $\boldsymbol{\alpha}^{\star} = \mathbf{1}$ enforces a
uniform, high-entropy predictive distribution.

\paragraph{Explicit OOD injection.}
A defining feature of Prior Networks is the explicit inclusion of OOD samples
during training.
Synthetic or auxiliary OOD inputs are provided and optimized against a uniform
Dirichlet target, directly supervising the model to express high epistemic
uncertainty outside the training distribution.
As a result, uncertainty under distribution shift is learned through explicit OOD
exposure rather than emerging implicitly from regularization alone.

\paragraph{Relation to evidential learning.}
Both Prior Networks and evidential learning parameterize predictive uncertainty
using Dirichlet distributions and rely on forward KL regularization toward a
fixed prior.
The key difference lies in how uncertainty outside the training distribution is
encouraged: evidential learning applies a KL regularizer only on in-distribution
data, whereas Prior Networks use explicit OOD supervision.

\subsection{Evidential regression: Normal--Inverse-Gamma model}\label{app:edl-regression}
The evidential framework extends naturally from classification to regression by modeling uncertainty over continuous outputs, an approach commonly referred to as evidential deep regression (EDR)~\citep{amini2020deep}. 
In this setting, evidence is used to parameterize a distribution over the mean and variance of a Gaussian likelihood, enabling principled uncertainty estimation for real-valued targets.
For regression tasks with $y \in \mathbb{R}$, EDR places a Normal--Inverse-Gamma (NIG) prior over the mean and variance of a Gaussian likelihood:
\begin{align*}
    y \mid f,\sigma^2 &\sim \mathcal{N}(\mu,\sigma^2), \\
    (f,\sigma^2) &\sim \mathrm{NIG}(\gamma,\nu,\alpha,\beta).
\end{align*}
A neural network predicts the NIG parameters $(\gamma_{\boldsymbol\theta}(x_i),\nu_{\boldsymbol\theta}(x_i),\alpha_{\boldsymbol\theta}(x_i),\beta_{\boldsymbol\theta}(x_i))$, where $\nu > 0$, $\alpha > 1$, and $\beta > 0 $ control the strength of the evidence.

\paragraph{EDL regression loss.}
Using the exact marginal likelihood, the evidential regression objective is
\begin{equation}
\label{eq:edl-regression-loss}
\begin{split}
\mathcal{L}_{\text{NIG}} =
& -\log p(y_i \mid \gamma_{\boldsymbol{\theta}}(\mathbf{x}_i),\nu_{\boldsymbol{\theta}}(\mathbf{x}_i),\alpha_{\boldsymbol{\theta}}(\mathbf{x}_i),\beta_{\boldsymbol{\theta}}(\mathbf{x}_i)) \\
& + \lambda\, \mathrm{Reg}(\gamma_{\boldsymbol{\theta}}(\mathbf{x}_i),\nu_{\boldsymbol{\theta}}(\mathbf{x}_i),\alpha_{\boldsymbol{\theta}}(\mathbf{x}_i),\beta_{\boldsymbol{\theta}}(\mathbf{x}_i)).
\end{split}
\end{equation}

The regularization term discourages unwarranted confidence by penalizing large predictive precision when residuals are high. While the original evidential deep regression (EDR) formulation motivates this regularization in terms of a KL divergence between Normal--Inverse-Gamma distributions, the objective ultimately implemented in that work corresponds to a heuristic evidence penalty that increases with prediction error.

\paragraph{Predictive marginal.}
Integrating out $(f,\sigma^2)$ yields a Student-$t$ predictive distribution:
\begin{equation*}
\begin{split}
    p(y \mid \gamma,\nu,\alpha,\beta)
    = & \mathbb{E}_{f, \sigma^2 \sim \mathrm{NIG}(\gamma,\nu,\alpha,\beta)}[p(y \mid f,\sigma^2)] =  \mathrm{Student\text{-}t}\!\left(
        \gamma,\;
        \frac{\beta(1+\nu)}{\nu\alpha},\;
        2\alpha
    \right),
\end{split}
\end{equation*}
with mean $\gamma$ and $2\alpha$ degrees of freedom.

\paragraph{Aleatoric and Epistemic Uncertainty.}
The NIG parameterization allows the predictive uncertainty to be decomposed into aleatoric and epistemic components. Under the standard NIG hierarchy,
$f \mid \sigma^2 \sim \mathcal{N}(\gamma,\sigma^2/\nu)$ and
$\sigma^2 \sim \mathrm{InvGamma}(\alpha,\beta)$, the expected observation noise is
\begin{equation*}
    \mathbb{E}[\sigma^2]
    =
    \frac{\beta}{\alpha-1},
\end{equation*}
which is interpreted as the aleatoric uncertainty. The uncertainty in the latent mean is
\begin{equation*}
    \mathrm{Var}[f]
    =
    \frac{\beta}{\nu(\alpha-1)},
\end{equation*}
which captures epistemic uncertainty and decreases as the evidence parameter $\nu$ increases. Consequently, the total predictive variance is
\begin{equation*}
    \mathrm{Var}[y]
    =
    \frac{\beta(1+\nu)}{\nu(\alpha-1)}
    =
    \underbrace{\frac{\beta}{\alpha-1}}_{\text{aleatoric}}
    +
    \underbrace{\frac{\beta}{\nu(\alpha-1)}}_{\text{epistemic}}.
\end{equation*}
This decomposition makes EDR particularly attractive for uncertainty-aware regression: aleatoric uncertainty reflects irreducible noise in the target, while epistemic uncertainty reflects lack of evidence about the predictive mean and can therefore be reduced with additional informative data.% The regularization term discourages unwarranted confidence by penalizing large predictive precision when residuals are high.
% While the original evidential deep regression (EDR) formulation motivates this regularization in terms of a KL divergence between Normal--Inverse-Gamma distributions, the objective ultimately implemented in that work corresponds to a heuristic evidence penalty that increases with prediction error.

% To enable a unified and principled connection between evidential learning and amortized variational inference, we instead adopt an explicit KL-regularized evidential objective,
% \[
% \mathrm{Reg}(\gamma,\nu,\alpha,\beta)
% =
% \mathrm{KL}\!\left(
% \mathrm{NIG}(\gamma,\nu,\alpha,\beta)
% \;\|\;
% \mathrm{NIG}(\gamma_0,\nu_0,\alpha_0,\beta_0)
% \right),
% \]
% where $(\gamma_0,\nu_0,\alpha_0,\beta_0)$ denote fixed prior hyperparameters.
% This formulation preserves the practical behavior of EDR while providing a mathematically well-defined variational interpretation.
% Moreover, it mirrors evidential classification, where a KL divergence between Dirichlet distributions is used directly, and enables a precise connection between evidential models and amortized variational inference, which we analyze in the next section.

\subsection{Regression prior networks: Normal--Wishart Models}\label{app:regression-priornet}
Regression Prior Networks (RPNs)~\citep{malinin2020regression} extend the Prior Network framework from
classification to regression by replacing the Dirichlet distribution over
categorical probabilities with a higher-order distribution over Gaussian
regression models.
For multivariate regression with $\mathbf{y} \in \mathbb{R}^{d_y}$, the
predictive likelihood is modeled as
\begin{align*}
    \mathbf{y} \mid \boldsymbol{f},\boldsymbol{\Lambda}
    &\sim \mathcal{N}(\boldsymbol{f},\boldsymbol{\Lambda}^{-1}), \\
    (\boldsymbol{f},\boldsymbol{\Lambda})
    &\sim \mathrm{NW}(\mathbf{m},\mathbf{L},\kappa,\nu),
\end{align*}
where $\boldsymbol{\Lambda}$ denotes the precision matrix.
The Normal--Wishart distribution acts as a conjugate prior over the mean and
precision of a Gaussian likelihood, in direct analogy to the role of the
Dirichlet distribution in classification Prior Networks.
A neural network predicts the Normal--Wishart parameters
\[
(\mathbf{m}_{\boldsymbol{\theta}}(\mathbf{x}),
 \mathbf{L}_{\boldsymbol{\theta}}(\mathbf{x}),
 \kappa_{\boldsymbol{\theta}}(\mathbf{x}),
 \nu_{\boldsymbol{\theta}}(\mathbf{x})),
\]
where $\kappa$ and $\nu$ control the strength of evidence assigned to the
mean and precision, respectively.

\paragraph{Predictive marginal and uncertainty.}
Integrating out $(\boldsymbol{f},\boldsymbol{\Lambda})$ yields a multivariate
Student-$t$ predictive distribution:
\begin{equation*}
\begin{split}
p(\mathbf{y}\mid \mathbf{x})
&=
\mathbb{E}_{(\boldsymbol{f},\boldsymbol{\Lambda})
\sim \mathrm{NW}(\mathbf{m},\mathbf{L},\kappa,\nu)}
[
p(\mathbf{y}\mid \boldsymbol{f},\boldsymbol{\Lambda})
] \\
&=
\mathrm{Student\text{-}t}
\!\left(
\mathbf{m},\;
\frac{\kappa+1}{\kappa(\nu-d_y+1)}\mathbf{L}^{-1},\;
\nu-d_y+1
\right).
\end{split}
\end{equation*}
This predictive distribution captures both data uncertainty and knowledge
uncertainty.
Data uncertainty corresponds to the expected noise of Gaussian likelihoods drawn
from the Normal--Wishart distribution, while knowledge uncertainty corresponds to
the diversity of the Gaussian parameters themselves.
Equivalently, the total predictive variance can be decomposed as
\[
\mathrm{Var}(\mathbf{y}\mid \mathbf{x})
=
\mathbb{E}_{\boldsymbol{\Lambda}}[\boldsymbol{\Lambda}^{-1}]
+
\mathrm{Var}(\boldsymbol{f}),
\]
where the first term represents aleatoric uncertainty and the second term represents
epistemic uncertainty.

\paragraph{Training objective (reverse KL).}
Regression Prior Networks are trained by matching the predicted
Normal--Wishart distribution to target Normal--Wishart distributions.
For in-distribution examples, the target distribution is obtained by updating a
semi-informative Normal--Wishart prior with the observed regression target:
\[
\mathrm{NW}^{\star}_i
\propto
p(\mathbf{y}_i\mid \boldsymbol{f},\boldsymbol{\Lambda})^{T}
\,
\mathrm{NW}(\mathbf{m}_0,\mathbf{L}_0,\kappa_0,\nu_0),
\]
where $T$ controls the effective strength of the observation and
$(\mathbf{m}_0,\mathbf{L}_0,\kappa_0,\nu_0)$ denote fixed prior
hyperparameters.
The resulting RPN objective can be written as
\begin{equation*}
\label{eq:rpn-loss}
\begin{split}
\mathcal{L}_{\text{RPN}}
=
&\;
\mathbb{E}_{(\mathbf{x}_i,\mathbf{y}_i)\sim \mathcal{D}_{\mathrm{in}}}
\left[
\mathrm{KL}\!\left(
\mathrm{NW}_{\boldsymbol{\theta}}(\mathbf{x}_i)
\;\|\;
\mathrm{NW}^{\star}_i
\right)
\right] \\
&+
\lambda_{\mathrm{OOD}}\,
\mathbb{E}_{\mathbf{x}_j\sim \mathcal{D}_{\mathrm{OOD}}}
\left[
\mathrm{KL}\!\left(
\mathrm{NW}_{\boldsymbol{\theta}}(\mathbf{x}_j)
\;\|\;
\mathrm{NW}_0
\right)
\right].
\end{split}
\end{equation*}
The first term encourages confident and calibrated regression predictions on
in-distribution data, while the second term encourages the model to revert to
the prior on out-of-distribution inputs.

\paragraph{Explicit OOD injection.}
As in classification Prior Networks, a defining feature of Regression Prior
Networks is the use of explicit OOD samples during training.
For classification, OOD inputs are typically assigned a uniform Dirichlet target.
For regression, however, a fully uninformative continuous prior may be improper
and can lead to ill-defined differential entropy.
RPNs therefore use a weak or semi-informative Normal--Wishart prior as the OOD
target, causing the model to express high knowledge uncertainty outside the
training distribution while retaining a proper predictive distribution.

\paragraph{Relation to evidential regression.}
Regression Prior Networks are closely related to evidential regression.
Both approaches place a conjugate distribution over the parameters of a Gaussian
likelihood and produce a Student-$t$ predictive marginal after integrating out
the latent Gaussian parameters.
In the scalar case, the Normal--Wishart construction reduces, up to a
precision-versus-variance parameterization, to the Normal--Inverse-Gamma model
used in evidential deep regression.

The main difference lies in the training mechanism.
Evidential regression is typically trained using the marginal likelihood together
with a regularizer that discourages unwarranted evidence.
Regression Prior Networks instead specify target higher-order distributions and
train the model to match them directly, with explicit OOD supervision used to
control epistemic uncertainty under distribution shift.
Thus, RPNs provide the regression analogue of Prior Networks, whereas evidential
regression provides the regression analogue of evidential classification.

\subsection{Canonical form of evidential deep learning}
\label{app:canonical-edl}

The models reviewed above share a common structure: a neural network maps an
input to the parameters of a higher-order distribution over the parameters of a
predictive likelihood.  We use this common structure as the canonical form for
our analysis, abstracting away from the details of any particular likelihood
family.  Let $\boldsymbol{z}$ denote the latent parameter of the predictive
likelihood.  For example, $\boldsymbol{z}=\mathbf{p}$ in
Dirichlet--Categorical classification,
$\boldsymbol{z}=(f,\sigma^2)$ in scalar evidential regression, and
$\boldsymbol{z}=(\boldsymbol{f},\boldsymbol{\Lambda})$ in multivariate
Gaussian regression.  The canonical amortized form is
\begin{equation}
\label{eq:canonical-edl-map-app}
    \mathbf{x}
    \xrightarrow{\;\phi_{\boldsymbol{\theta}}\;}
    q_{\boldsymbol{\theta}}(\boldsymbol{z}_\mathbf{x})
    =
    q_{\phi_{\boldsymbol{\theta}}(\mathbf{x})}(\boldsymbol{z}),
    \qquad
    y\mid \boldsymbol{z}\sim p(y\mid \boldsymbol{z}),
\end{equation}
where $q_{\boldsymbol{\theta}}(\boldsymbol{z}_\mathbf{x})$ is a conjugate
higher-order distribution over likelihood parameters.

\paragraph{Canonical ELBO objective.}The canonical ELBO-type objective is
\begin{equation}
\label{eq:canonical-edl-elbo-loss-app}
\begin{split}
    \mathcal{L}_{\mathrm{ELBO}}(\boldsymbol{\theta})
    =
    \frac{1}{N}\sum_{i=1}^N
    \Bigg[
    \mathbb{E}_{q_{\boldsymbol{\theta}}(\boldsymbol{z}_i)}
    \big[
        -\log p(y_i\mid \boldsymbol{z}_i)
    \big]
    +
    \lambda\,
    \mathrm{KL}\!\left(
        q_{\boldsymbol{\theta}}(\boldsymbol{z}_i)
        \,\|\, p_0(\boldsymbol{z}_i)
    \right)
    \Bigg],
\end{split}
\end{equation}
where $p_0(\boldsymbol{z})$ is a fixed conjugate prior and $\lambda>0$ controls
the strength of regularization.  

Target-matching methods, such as Prior Networks and Regression Prior Networks,
can be interpreted through the same canonical form.  For a input
location $\mathbf{x}_i$, a conjugate target distribution may be written as
\begin{equation*}
\label{eq:canonical-location-target}
    p^{\star}(\boldsymbol{z}_i)
    =
    \frac{
    p(y_{i}\mid \boldsymbol{z}_i)^{T}
    p_0(\boldsymbol{z}_i)
    }{
    Z_i
    },
\end{equation*}
where $T>0$ is an effective observation weight and $Z_{i}$ is the
normalizing constant.  Reverse-KL matching to this target satisfies
\begin{equation*}
\label{eq:reverse-kl-location-elbo-equivalence}
\begin{split}
    \mathrm{KL}\!\left(
        q_{\boldsymbol{\theta}}(\boldsymbol{z}_{i})
        \,\|\,
        p^{\star}(\boldsymbol{z}_i)
    \right)
    &=
    \mathrm{KL}\!\left(
        q_{\boldsymbol{\theta}}(\boldsymbol{z}_{i})
        \,\|\,
        p_0(\boldsymbol{z}_i)
    \right) -
    T\,
    \mathbb{E}_{q_{\boldsymbol{\theta}}}
    \big[
        \log p(y_{\mathbf{x}}\mid \boldsymbol{z}_{i})
    \big]
    +
    \log Z_{i}.
\end{split}
\end{equation*}
Since $\log Z_{i}$ is independent of $\boldsymbol{\theta}$,
reverse-KL target matching has the same minimizers as the corresponding
tempered ELBO contribution.  Forward-KL target matching is not algebraically
identical to this ELBO, but when the target distribution is representable by the
network, both KL directions share the same ideal global minimizer with flexible $q_{\boldsymbol{\theta}}$.  Therefore,
for the purpose of analyzing the evidential model, the
methods reviewed above can be studied through the canonical location-indexed
objective in Eq.~\eqref{eq:canonical-edl-elbo-loss-app}.

This canonical view is consistent with recent unifying analyses of evidential
deep learning, which interpret EDL as learning a meta-distribution over
predictive distributions and show that several apparently distinct objectives
can be written as divergence matching to a target higher-order distribution
\cite{shen2024uncertainty}.  The analysis below therefore works directly with
the generic representation in Eq.~\eqref{eq:canonical-edl-map-app}.  The specific
choices of Dirichlet, Normal--Inverse-Gamma, or Normal--Wishart determine the
closed-form expressions, but not the structural conclusion: EDL learns an
amortized map from inputs to input-specific distributions over likelihood
parameters.

\paragraph{\revise{Shared-latent} ELBO objective.}In our analysis, we also consider a \revise{shared-latent} version which is slightly different from Eq.~\eqref{eq:canonical-edl-elbo-loss-app}.
Let
\[
    \mathcal{X}_{\mathcal{D}}
    =
    \{\mathbf{x}_i : i=1,\ldots,N\}
\]
denote the set of distinct observed inputs, and for each
$\mathbf{x}\in\mathcal{X}_{\mathcal{D}}$ define
\[
    \mathcal{D}_{\mathbf{x}}
    =
    \{y_i : \mathbf{x}_i=\mathbf{x}\}.
\]
Thus, $\mathcal{D}_{\mathbf{x}}$ collects all observations associated with the
same input location $\mathbf{x}$.  Instead of assigning one latent parameter to
each observation, we assign one latent likelihood parameter
$\boldsymbol{z}_{\mathbf{x}}$ to each distinct input location.

The \revise{shared-latent} independent latent-variable model is
\begin{equation*}
\label{eq:canonical-location-latent-model}
    p\!\left(
    \mathcal{D},
    \{\boldsymbol{z}_{\mathbf{x}}\}_{\mathbf{x}\in\mathcal{X}_{\mathcal{D}}}
    \mid
    \mathcal{X}_{\mathcal{D}}
    \right)
    =
    \prod_{\mathbf{x}\in\mathcal{X}_{\mathcal{D}}}
    p_0(\boldsymbol{z}_{\mathbf{x}})
    p(\mathcal{D}_{\mathbf{x}}\mid \boldsymbol{z}_{\mathbf{x}}),
\end{equation*}
where
\begin{equation*}
\label{eq:location-likelihood}
    p(\mathcal{D}_{\mathbf{x}}\mid \boldsymbol{z}_{\mathbf{x}})
    =
    \prod_{y_i\in\mathcal{D}_{\mathbf{x}}}
    p(y_i\mid \boldsymbol{z}_{\mathbf{x}}).
\end{equation*}
The amortized variational family factorizes over distinct observed inputs:
\begin{equation*}
\label{eq:canonical-location-variational-family}
    q_{\boldsymbol{\theta}}
    \left(
    \{\boldsymbol{z}_{\mathbf{x}}\}_{\mathbf{x}\in\mathcal{X}_{\mathcal{D}}}
    \mid
    \mathcal{X}_{\mathcal{D}}
    \right)
    =
    \prod_{\mathbf{x}\in\mathcal{X}_{\mathcal{D}}}
    q_{\boldsymbol{\theta}}(\boldsymbol{z}_{\mathbf{x}}).
\end{equation*}
The resulting negative tempered ELBO is
\begin{equation}
\label{eq:canonical-location-elbo}
\begin{split}
    \mathcal{L}_{\mathrm{ELBO-Loc}}(\boldsymbol{\theta})
    =
    \frac{1}{|\mathcal{X}_{\mathcal{D}}|}
    \sum_{\mathbf{x}\in\mathcal{X}_{\mathcal{D}}}
    \Bigg[
    &
    \mathbb{E}_{q_{\boldsymbol{\theta}}(\boldsymbol{z}_{\mathbf{x}})}
    \big[
        -\log p(\mathcal{D}_{\mathbf{x}}\mid \boldsymbol{z}_{\mathbf{x}})
    \big] +
    \lambda\,
    \mathrm{KL}\!\left(
        q_{\boldsymbol{\theta}}(\boldsymbol{z}_{\mathbf{x}})
        \,\|\, p_0(\boldsymbol{z}_{\mathbf{x}})
    \right)
    \Bigg].
\end{split}
\end{equation}
When $\lambda=1$, Eq.~\eqref{eq:canonical-location-elbo} is the negative ELBO
for the independent latent-variable model in
Eq.~\eqref{eq:canonical-location-latent-model}; when $\lambda\neq 1$, it is a
tempered or regularized version of the same objective.

The distinction between
Eq.~\eqref{eq:canonical-edl-elbo-loss-app} and
Eq.~\eqref{eq:canonical-location-elbo} only matters when repeated observations
are presented: $\exists i\not=j, \mathbf{x}_i = \mathbf{x}_j$.  The objective Eq.~\eqref{eq:canonical-edl-elbo-loss-app} assigns separate latent
variables $\boldsymbol{z}_i$ and $\boldsymbol{z}_j$ to repeated observations, whereas the \revise{shared-latent} objective(Eq.~\eqref{eq:canonical-location-elbo})
assigns a single latent variable $\boldsymbol{z}_{\mathbf{x}}$ to each distinct
input location and treats observations in $\mathcal{D}_{\mathbf{x}}$ as
conditionally independent given this shared latent parameter.  If all inputs are
distinct, i.e. $\mathbf{x}_i\neq \mathbf{x}_j$ for all $i\neq j$, then
$|\mathcal{X}_{\mathcal{D}}|=N$ and
Eq.~\eqref{eq:canonical-location-elbo} reduces to the
objective in Eq.~\eqref{eq:canonical-edl-elbo-loss-app}.

\newpage

\section{Additional proofs and technical results}

\subsection{Detailed training algorithms}\label{app:training-algorithms}

Algorithms~\ref{alg:clue-homo-training} and~\ref{alg:clue-hetero-training} give detailed training procedures for the two CLUE instantiations in Section~\ref{sec:clue}. The homoscedastic setting uses the analytic expected log message in Eq.~\eqref{eq:clue-homo-log-message}, while the heteroscedastic setting replaces it with Monte Carlo estimates of the expectation under $q_{\boldsymbol{\theta}}$ and the inner message integral.

Both algorithms optimize the same stochastic minibatch objective,
\begin{equation}
\begin{split}
    \widehat{\mathcal{J}}_{\mathrm{CLUE}}(\boldsymbol{\theta})
    =
    \frac{1}{B}
    \sum_{b=1}^B
    \Bigg[
    -
    \frac{N}{M}
    \sum_{i\in \mathcal{I}}
    \widehat{\ell}_i\bigl(\mathbf{x}_*^{(b)}\bigr)
    +
    \mathrm{KL}\!\left(
        q_{\boldsymbol{\theta}}(\boldsymbol{z}_*\mid \mathbf{x}_*^{(b)})
        \,\|\,
        p(\boldsymbol{z}_*\mid \mathbf{x}_*^{(b)})
    \right)
    \Bigg],
\end{split}
\label{eq:clue-minibatch-objective}
\end{equation}
where $\widehat{\ell}_i(\mathbf{x}_*^{(b)})$ denotes the exact expected log message in the homoscedastic case or its Monte Carlo approximation in the heteroscedastic case.

\begin{algorithm}[t]
\caption{CLUE training with known homoscedastic noise}
\label{alg:clue-homo-training}
\footnotesize
\textbf{Input:} data $\mathcal{D}=\{(\mathbf{x}_i,y_i)\}_{i=1}^N$, kernel $k_f$, known noise variance $\sigma_{\mathrm{obs}}^2$, query distribution $p(\mathbf{x}_*)$, inference network $\phi_{\boldsymbol{\theta}}$, minibatch sizes $B,M$, optimizer $\mathsf{Opt}$.\\
\textbf{Repeat until convergence:}
\begin{enumerate}[leftmargin=1.4em,label=\arabic*.,itemsep=0.2em,topsep=0.3em]
    \item Sample a query minibatch $\{\mathbf{x}_*^{(b)}\}_{b=1}^B \sim p(\mathbf{x}_*)$ and an observation minibatch $\mathcal{I}\subseteq\{1,\ldots,N\}$ with $|\mathcal{I}|=M$.
    \item For each query point $b=1,\ldots,B$:
    \begin{enumerate}[leftmargin=1.2em,label*=\arabic*.,itemsep=0.15em,topsep=0.15em]
        \item Compute $(\hat f_b,\tau_b^2)=\phi_{\boldsymbol{\theta}}(\mathbf{x}_*^{(b)})$ and $k_{**}^{(b)}=k_f(\mathbf{x}_*^{(b)},\mathbf{x}_*^{(b)})$.
        \item For every $i\in\mathcal{I}$, compute
        \[
            a_{ib}=\frac{k_f(\mathbf{x}_i,\mathbf{x}_*^{(b)})}{k_{**}^{(b)}},
            \qquad
            c_{ib}=k_f(\mathbf{x}_i,\mathbf{x}_i)-\frac{k_f(\mathbf{x}_i,\mathbf{x}_*^{(b)})^2}{k_{**}^{(b)}},
        \]
        then evaluate the expected log message $\ell_{ib}$ with Eq.~\eqref{eq:clue-homo-log-message}.
        \item Compute
        \[
            \mathrm{KL}_b=
            \mathrm{KL}\bigl(q_{\boldsymbol{\theta}}(f_*\mid \mathbf{x}_*^{(b)})\,\|\,p(f_*\mid \mathbf{x}_*^{(b)})\bigr).
        \]
    \end{enumerate}
    \item Assemble $\widehat{\mathcal{J}}_{\mathrm{CLUE}}(\boldsymbol{\theta})$ using Eq.~\eqref{eq:clue-minibatch-objective}.
    \item Update
    \[
        \boldsymbol{\theta}\leftarrow
        \mathsf{Opt}\bigl(\boldsymbol{\theta},\nabla_{\boldsymbol{\theta}}\widehat{\mathcal{J}}_{\mathrm{CLUE}}(\boldsymbol{\theta})\bigr).
    \]
\end{enumerate}
\textbf{Output:} trained parameters $\boldsymbol{\theta}$.
\end{algorithm}

\begin{algorithm}[t]
\caption{CLUE training with unknown heteroscedastic noise}
\label{alg:clue-hetero-training}
\footnotesize
\textbf{Input:} data $\mathcal{D}=\{(\mathbf{x}_i,y_i)\}_{i=1}^N$, kernels $k_f,k_s$, query distribution $p(\mathbf{x}_*)$, inference network $\phi_{\boldsymbol{\theta}}$, minibatch sizes $B,M$, outer message-sample count $L$, inner message-sample count $J$, optimizer $\mathsf{Opt}$.\\
\textbf{Repeat until convergence:}
\begin{enumerate}[leftmargin=1.4em,label=\arabic*.,itemsep=0.2em,topsep=0.3em]
    \item Sample a query minibatch $\{\mathbf{x}_*^{(b)}\}_{b=1}^B \sim p(\mathbf{x}_*)$ and an observation minibatch $\mathcal{I}\subseteq\{1,\ldots,N\}$ with $|\mathcal{I}|=M$.
    \item For each query point $b=1,\ldots,B$:
    \begin{enumerate}[leftmargin=1.2em,label*=\arabic*.,itemsep=0.15em,topsep=0.15em]
        \item Compute $(\hat f_b,\tau_b^2,\hat s_b,\rho_b^2)=\phi_{\boldsymbol{\theta}}(\mathbf{x}_*^{(b)})$.
        \item For every $i\in\mathcal{I}$, initialize $\widehat{\ell}_{ib}=0$ and approximate $\mathbb{E}_{q_{\boldsymbol{\theta}}(f_*,s_*\mid \mathbf{x}_*^{(b)})}[\log m_i(f_*,s_*)]$ as follows:
        \begin{enumerate}[leftmargin=1.2em,label*=\alph*.,itemsep=0.15em,topsep=0.15em]
            \item For $l=1,\ldots,L$, sample $\epsilon_f,\epsilon_s\sim\mathcal{N}(0,1)$ and set
            \[
                f_{*b}^{(l)}=\hat f_b+\tau_b\epsilon_f,
                \qquad
                s_{*b}^{(l)}=\hat s_b+\rho_b\epsilon_s.
            \]
            \item From the two kernels, form the conditional Gaussian laws $p(f_i\mid f_{*b}^{(l)})$ and $p(s_i\mid s_{*b}^{(l)})$ exactly as in the homoscedastic construction for $f$ and analogously for $s$.
            \item Draw $J$ inner samples $(f_i^{(lj)},s_i^{(lj)})$ from those conditional laws and compute
            \[
                \widehat m_{ib}^{(l)}=
                \frac{1}{J}
                \sum_{j=1}^J
                p\bigl(y_i\mid f_i^{(lj)},s_i^{(lj)}\bigr).
            \]
            \item Accumulate $\widehat{\ell}_{ib}\leftarrow \widehat{\ell}_{ib}+\frac{1}{L}\log \widehat m_{ib}^{(l)}$.
        \end{enumerate}
        \item Compute
        \[
            \mathrm{KL}_b=
            \mathrm{KL}\bigl(q_{\boldsymbol{\theta}}(f_*\mid \mathbf{x}_*^{(b)})\,\|\,p(f_*\mid \mathbf{x}_*^{(b)})\bigr)
            +
            \mathrm{KL}\bigl(q_{\boldsymbol{\theta}}(s_*\mid \mathbf{x}_*^{(b)})\,\|\,p(s_*\mid \mathbf{x}_*^{(b)})\bigr).
        \]
    \end{enumerate}
    \item Assemble $\widehat{\mathcal{J}}_{\mathrm{CLUE}}(\boldsymbol{\theta})$ from $\widehat{\ell}_{ib}$ using Eq.~\eqref{eq:clue-minibatch-objective}.
    \item Update
    \[
        \boldsymbol{\theta}\leftarrow
        \mathsf{Opt}\bigl(\boldsymbol{\theta},\nabla_{\boldsymbol{\theta}}\widehat{\mathcal{J}}_{\mathrm{CLUE}}(\boldsymbol{\theta})\bigr).
    \]
\end{enumerate}
\textbf{Output:} trained parameters $\boldsymbol{\theta}$.
\end{algorithm}

\subsection{Proof of Proposition~\ref{prop:edl-white-noise-gp}}
\label{app:edl-white-noise-gp}

\begin{proposition}[EDL as amortized VI under a transformed white-noise GP prior]
\label{prop:edl-white-noise-gp-app}
Let $\mathcal{D}=\{(\mathbf{x}_i,y_i)\}_{i=1}^N$ be a dataset with distinct inputs $\mathbf{x}_i\neq\mathbf{x}_j$ for all $i\neq j$.
Consider a vector-valued white-noise Gaussian process
$\boldsymbol{\mu}(\cdot)=(\mu^{(1)}(\cdot),\ldots,\mu^{(m)}(\cdot))^\top$,
whose components are independent GPs with covariance
\[
    \mu^{(k)}(\cdot)\sim
    \mathcal{GP}(0,k_{\mathrm{WN}}),
    \qquad
    k_{\mathrm{WN}}(\mathbf{x},\mathbf{x}')
    =
    \delta_{\mathbf{x}=\mathbf{x}'}.
\]
Consequently, for distinct inputs,
\[
    \boldsymbol{\mu}_i
    :=
    \boldsymbol{\mu}(\mathbf{x}_i)
    \sim
    \mathcal{N}(\mathbf{0},\mathbf{I}_m),
    \qquad
    \boldsymbol{\mu}_i\perp\boldsymbol{\mu}_j
    \quad (i\neq j).
\]

Let $\boldsymbol{z}_i\in\mathcal{Z}$ denote the parameters of the observation likelihood $p(y_i\mid\boldsymbol{z}_i)$.
For each admissible evidential hyperparameter $\boldsymbol{\eta}$, suppose there exists a measurable deterministic transformation
\[
    \boldsymbol{g}_{\boldsymbol{\eta}}:
    \mathbb{R}^m\to\mathcal{Z}
\]
such that
\[
    (\boldsymbol{g}_{\boldsymbol{\eta}})_{\#}
    \mathcal{N}(\mathbf{0},\mathbf{I}_m)
    =
    Q_{\boldsymbol{\eta}},
\]
where $Q_{\boldsymbol{\eta}}$ is a conjugate distribution over likelihood parameters, such as a Dirichlet, Normal--Inverse-Gamma, or Normal--Inverse-Wishart distribution, and $(\cdot)_{\#}$ denotes the pushforward measure.

Fix an admissible hyperparameter $\boldsymbol{\eta}_0$ and define the local Bayesian model
\[
    \boldsymbol{z}_i
    =
    \boldsymbol{g}_{\boldsymbol{\eta}_0}
    (\boldsymbol{\mu}_i),
    \qquad
    y_i\mid\boldsymbol{z}_i
    \sim p(y_i\mid\boldsymbol{z}_i).
\]
The resulting prior over likelihood parameters is
$p_0(\boldsymbol{z}_i)=Q_{\boldsymbol{\eta}_0}(\boldsymbol{z}_i)$.

Let a neural network predict the evidential hyperparameters
\[
    \boldsymbol{\eta}_i
    =
    \phi_{\boldsymbol{\theta}}(\mathbf{x}_i),
\]
and define the amortized variational family
\[
\begin{aligned}
    q_{\boldsymbol{\theta}}
    (\boldsymbol{z}_i\mid\mathbf{x}_i)
    &=
    Q_{\phi_{\boldsymbol{\theta}}(\mathbf{x}_i)}
    (\boldsymbol{z}_i) =
    \left(
    \boldsymbol{g}_{\phi_{\boldsymbol{\theta}}(\mathbf{x}_i)}
    \right)_{\#}
    \mathcal{N}(\mathbf{0},\mathbf{I}_m).
\end{aligned}
\]
Then minimizing the amortized negative evidence lower bound (ELBO) is equivalent to training an EDL-style network with an expected negative log-likelihood and a KL regularizer toward the fixed prior $p_0$.
Under this interpretation, the local latent variables are independent across distinct inputs, while information sharing is induced through the amortization network $\phi_{\boldsymbol{\theta}}$.
\end{proposition}

\begin{proof}
Since $\boldsymbol{\mu}(\cdot)$ is a white-noise GP, its finite-dimensional distributions factorize across distinct inputs:
\[
    p(\boldsymbol{\mu}_{1:N})
    =
    \prod_{i=1}^N
    \mathcal{N}(
        \boldsymbol{\mu}_i;
        \mathbf{0},\mathbf{I}_m
    ).
\]
Under the fixed transformation
$\boldsymbol{g}_{\boldsymbol{\eta}_0}$,
each likelihood parameter
$\boldsymbol{z}_i=
\boldsymbol{g}_{\boldsymbol{\eta}_0}(\boldsymbol{\mu}_i)$
depends only on the corresponding local Gaussian variable.
Because deterministic pointwise transformations preserve independence across inputs, the induced prior factorizes as
\[
    p_0(\boldsymbol{z}_{1:N})
    =
    \prod_{i=1}^N
    p_0(\boldsymbol{z}_i)
    =
    \prod_{i=1}^N
    Q_{\boldsymbol{\eta}_0}(\boldsymbol{z}_i).
\]

Similarly, the inference network predicts an evidential hyperparameter
$\boldsymbol{\eta}_i=
\phi_{\boldsymbol{\theta}}(\mathbf{x}_i)$
for each input.
By the assumed pushforward representation, the corresponding variational marginal is
\[
    q_{\boldsymbol{\theta}}
    (\boldsymbol{z}_i\mid\mathbf{x}_i)
    =
    Q_{\phi_{\boldsymbol{\theta}}(\mathbf{x}_i)}
    (\boldsymbol{z}_i).
\]
Applying these transformations independently at each input yields the factorized amortized variational distribution
\[
\begin{aligned}
    q_{\boldsymbol{\theta}}
    (\boldsymbol{z}_{1:N}\mid\mathbf{x}_{1:N})
    &=
    \prod_{i=1}^N
    q_{\boldsymbol{\theta}}
    (\boldsymbol{z}_i\mid\mathbf{x}_i) =
    \prod_{i=1}^N
    Q_{\phi_{\boldsymbol{\theta}}(\mathbf{x}_i)}
    (\boldsymbol{z}_i).
\end{aligned}
\]

The observation likelihood also factorizes:
\[
    p(y_{1:N}\mid\boldsymbol{z}_{1:N})
    =
    \prod_{i=1}^N
    p(y_i\mid\boldsymbol{z}_i).
\]
Therefore, the amortized negative ELBO is
\[
\begin{aligned}
    \mathcal{L}_{\mathrm{AVI}}(\boldsymbol{\theta})
    =&-
    \mathbb{E}_{q_{\boldsymbol{\theta}}}
    \left[
        \log p(y_{1:N}\mid\boldsymbol{z}_{1:N})
    \right] +
    \mathrm{KL}\left(
        q_{\boldsymbol{\theta}}
        (\boldsymbol{z}_{1:N}\mid\mathbf{x}_{1:N})
        \,\|\,p_0(\boldsymbol{z}_{1:N})
    \right).
\end{aligned}
\]
Using the factorization of the prior, likelihood, and variational distribution, this objective decomposes into
\[
\begin{aligned}
    \mathcal{L}_{\mathrm{AVI}}(\boldsymbol{\theta})
    =
    \sum_{i=1}^N
    \Bigg[
    &-
    \mathbb{E}_{
        q_{\boldsymbol{\theta}}
        (\boldsymbol{z}_i\mid\mathbf{x}_i)
    }
    \log p(y_i\mid\boldsymbol{z}_i) +
    \mathrm{KL}\left(
        q_{\boldsymbol{\theta}}
        (\boldsymbol{z}_i\mid\mathbf{x}_i)
        \,\|\,p_0(\boldsymbol{z}_i)
    \right)
    \Bigg].
\end{aligned}
\]
Substituting the evidential variational family gives
\[
\begin{aligned}
    \mathcal{L}_{\mathrm{AVI}}(\boldsymbol{\theta})
    =
    \sum_{i=1}^N
    \Bigg[
    &-
    \mathbb{E}_{
        Q_{\phi_{\boldsymbol{\theta}}(\mathbf{x}_i)}
    }
    \log p(y_i\mid\boldsymbol{z}_i) +
    \mathrm{KL}\left(
        Q_{\phi_{\boldsymbol{\theta}}(\mathbf{x}_i)}
        \,\|\,p_0
    \right)
    \Bigg].
\end{aligned}
\]
This is precisely the expected-log-likelihood and KL-regularized EDL formulation discussed in Appendix~\ref{app:canonical-edl}.
The neural network amortizes variational inference by mapping each input to the hyperparameters of a conjugate distribution over its local likelihood parameters.

The white-noise GP construction makes the underlying independence structure explicit: distinct inputs have independent latent variables under the prior, and the factorized variational family does not introduce probabilistic dependence between them.
Instead, statistical information is shared through the learned deterministic mapping $\phi_{\boldsymbol{\theta}}$, whose parameters are optimized jointly across the dataset.
\end{proof}

\paragraph{Classification.}
For $K$-class classification, the likelihood parameter is a categorical probability vector
\[
    \boldsymbol{z}_i
    =
    \mathbf{p}_i\in\Delta^{K-1},
    \qquad
    y_i\mid\mathbf{p}_i
    \sim\operatorname{Cat}(\mathbf{p}_i).
\]
The corresponding evidential distribution is Dirichlet:
\[
    Q_{\boldsymbol{\eta}_i}(\boldsymbol{z}_i)
    =
    \operatorname{Dir}
    (\mathbf{p}_i;\boldsymbol{\alpha}_i),
    \qquad
    \boldsymbol{\eta}_i=\boldsymbol{\alpha}_i.
\]

We show that this distribution can be constructed as a deterministic transformation of a $K$-dimensional standard Gaussian variable.
Let
\[
    \boldsymbol{\mu}_i
    =
    (\mu_i^{(1)},\ldots,\mu_i^{(K)})^\top
    \sim\mathcal{N}(\mathbf{0},\mathbf{I}_K),
\]
and define the transformation
$\boldsymbol{g}^{\mathrm{Dir}}_{\boldsymbol{\alpha}_i}$
by
\[
\begin{aligned}
    u_{ik}
    &=
    \Phi(\mu_i^{(k)}),\\
    r_{ik}
    &=
    F^{-1}_{\operatorname{Gamma}(\alpha_{ik},1)}
    (u_{ik}),\\
    p_{ik}
    &=
    \frac{r_{ik}}
    {\sum_{\ell=1}^K r_{i\ell}},
    \qquad k=1,\ldots,K,
\end{aligned}
\]
where $\Phi$ is the standard normal cumulative distribution function (CDF) and
$F^{-1}_{\operatorname{Gamma}(\alpha_{ik},1)}$
is the inverse CDF of a Gamma distribution with shape $\alpha_{ik}$ and unit scale.

By the probability integral transform,
$u_{ik}\sim\operatorname{Unif}(0,1)$,
and hence
\[
    r_{ik}
    \sim
    \operatorname{Gamma}(\alpha_{ik},1).
\]
Since the Gaussian components are independent, the resulting Gamma variables are also independent.
Normalizing these variables therefore yields
\[
    \mathbf{p}_i
    =
    \frac{\mathbf{r}_i}
    {\sum_{\ell=1}^K r_{i\ell}}
    \sim
    \operatorname{Dir}(\boldsymbol{\alpha}_i).
\]
Consequently,
\[
    \left(
    \boldsymbol{g}^{\mathrm{Dir}}_{\boldsymbol{\alpha}_i}
    \right)_{\#}
    \mathcal{N}(\mathbf{0},\mathbf{I}_K)
    =
    \operatorname{Dir}(\boldsymbol{\alpha}_i).
\]

In evidential classification, the concentration parameters are predicted by a neural network, for example,
\[
    \boldsymbol{\alpha}_i
    =
    \mathbf{1}
    +
    \operatorname{softplus}
    \left(
        h_{\boldsymbol{\theta}}(\mathbf{x}_i)
    \right).
\]
Thus, each input induces a Dirichlet distribution over its categorical likelihood parameters through a deterministic transformation of an independent Gaussian white-noise variable.

\paragraph{Regression.}
For scalar regression, the likelihood parameters are the mean and variance,
\[
    \boldsymbol{z}_i=(f_i,\sigma_i^2),
    \qquad
    y_i\mid f_i,\sigma_i^2
    \sim
    \mathcal{N}(f_i,\sigma_i^2).
\]
The evidential distribution is Normal--Inverse-Gamma (NIG):
\[
\begin{aligned}
    Q_{\boldsymbol{\eta}_i}(\boldsymbol{z}_i)
    &=
    \operatorname{NIG}
    (f_i,\sigma_i^2;
    \gamma_i,\nu_i,\alpha_i,\beta_i),\\
    \boldsymbol{\eta}_i
    &=
    (\gamma_i,\nu_i,\alpha_i,\beta_i),
\end{aligned}
\]
where $\nu_i,\alpha_i,\beta_i>0$.
Under this parameterization,
\[
\begin{aligned}
    \sigma_i^2
    &\sim
    \operatorname{InvGamma}(\alpha_i,\beta_i),\\
    f_i\mid\sigma_i^2
    &\sim
    \mathcal{N}\left(
        \gamma_i,\frac{\sigma_i^2}{\nu_i}
    \right).
\end{aligned}
\]

We construct the NIG distribution from two independent standard Gaussian variables.
Let
\[
    \boldsymbol{\mu}_i
    =
    (\mu_i^{(1)},\mu_i^{(2)})^\top
    \sim
    \mathcal{N}(\mathbf{0},\mathbf{I}_2).
\]
Define the deterministic transformation
$\boldsymbol{g}^{\mathrm{NIG}}_{\boldsymbol{\eta}_i}$
by
\[
\begin{aligned}
    u_i
    &=
    \Phi(\mu_i^{(2)}),\\
    s_i
    &=
    F^{-1}_{\operatorname{InvGamma}(\alpha_i,\beta_i)}
    (u_i),\\
    \sigma_i^2
    &=
    s_i,\\
    f_i
    &=
    \gamma_i+
    \sqrt{\frac{s_i}{\nu_i}}\,
    \mu_i^{(1)}.
\end{aligned}
\]
Here
$F^{-1}_{\operatorname{InvGamma}(\alpha_i,\beta_i)}$
denotes the inverse CDF of an inverse-Gamma distribution with shape $\alpha_i$ and scale $\beta_i$.

Since $\Phi(\mu_i^{(2)})$ is uniformly distributed on $(0,1)$, the inverse-CDF transformation gives
\[
    s_i
    \sim
    \operatorname{InvGamma}(\alpha_i,\beta_i).
\]
Moreover, $\mu_i^{(1)}$ is independent of $s_i$, so that
\[
    f_i\mid s_i
    \sim
    \mathcal{N}\left(
        \gamma_i,\frac{s_i}{\nu_i}
    \right).
\]
Together, these two conditional distributions define the Normal--Inverse-Gamma distribution:
\[
    (f_i,\sigma_i^2)
    \sim
    \operatorname{NIG}
    (\gamma_i,\nu_i,\alpha_i,\beta_i).
\]
Equivalently,
\[
    \left(
    \boldsymbol{g}^{\mathrm{NIG}}_{\boldsymbol{\eta}_i}
    \right)_{\#}
    \mathcal{N}(\mathbf{0},\mathbf{I}_2)
    =
    \operatorname{NIG}
    (\gamma_i,\nu_i,\alpha_i,\beta_i).
\]

In evidential regression, the neural network predicts
$\boldsymbol{\eta}_i
=\phi_{\boldsymbol{\theta}}(\mathbf{x}_i)$,
which determines a local NIG distribution over the Gaussian likelihood parameters.
Thus, as in classification, the evidential distribution admits a pointwise transformation from independent Gaussian white noise.

Both constructions establish that the Dirichlet and Normal--Inverse-Gamma variational families can be represented as transformations of a white-noise GP.
Consequently, EDL admits an interpretation as amortized variational inference in a local Bayesian model with independent per-input latent variables, where cross-input information sharing arises from the common inference network rather than from covariance in the latent prior.

% \paragraph{Multivariate regression.}
% For multivariate regression, the likelihood parameter may be written as
% \[
%     \boldsymbol{z}_i
%     =
%     (\boldsymbol{\mu}_i,\boldsymbol{\Sigma}_i),
%     \qquad
%     \mathbf{y}_i
%     \mid
%     \boldsymbol{\mu}_i,\boldsymbol{\Sigma}_i
%     \sim
%     \mathcal{N}(\boldsymbol{\mu}_i,\boldsymbol{\Sigma}_i).
% \]
% Using a Normal--Inverse-Wishart parameterization, the evidential distribution is
% \[
%     Q_{\boldsymbol{\eta}_i}(\boldsymbol{z}_i)
%     =
%     \mathrm{NIW}(
%         \boldsymbol{\mu}_i,\boldsymbol{\Sigma}_i;
%         \mathbf{m}_i,\kappa_i,\nu_i,\mathbf{\Psi}_i
%     ).
% \]
% Equivalently, using a precision parameterization gives the Normal--Wishart
% family.  In either case, one may define a transport map
% \[
%     (\boldsymbol{\mu}_i,\boldsymbol{\Sigma}_i)
%     =
%     T^{\mathrm{NIW}}_{\mathbf{m}_i,\kappa_i,\nu_i,\mathbf{\Psi}_i}
%     (\boldsymbol{\epsilon}_i),
%     \qquad
%     \boldsymbol{\epsilon}_i\sim\mathcal{N}(\mathbf{0},\mathbf{I}),
% \]
% such that
% \[
%     T^{\mathrm{NIW}}_{\mathbf{m}_i,\kappa_i,\nu_i,\mathbf{\Psi}_i\#}
%     \mathcal{N}(\mathbf{0},\mathbf{I})
%     =
%     \mathrm{NIW}(\mathbf{m}_i,\kappa_i,\nu_i,\mathbf{\Psi}_i).
% \]
% This can be implemented, for example, by transforming Gaussian base noise into
% an inverse-Wishart random covariance matrix and then sampling
% \[
%     \boldsymbol{\mu}_i\mid \boldsymbol{\Sigma}_i
%     \sim
%     \mathcal{N}\!\left(
%         \mathbf{m}_i,
%         \frac{1}{\kappa_i}\boldsymbol{\Sigma}_i
%     \right).
% \]

\subsection{EDL as amortized VI with independent latent variables}
\label{sec:edl-as-avi}

We interpret EDL as amortized VI~\citep{kingma2013auto,blei2017variational} for a local Bayesian model with independent latent variables per input. 
For each input $\mathbf{x}_i$, 
% EDL defines the local latent variables $\boldsymbol{z}_i$ governing the likelihood distribution of the observation $y_i$:
% \begin{equation}
%     y_i \mid \boldsymbol{z}_i \sim p(y_i\mid \boldsymbol{z}_i),
%     \qquad 
%     \boldsymbol{z}_i \sim p(\boldsymbol{z}_i), 
%     \quad 
%     i=1,\ldots,N,
% \end{equation}
% where 
the key assumption is that $\boldsymbol{z}_i$ is independent \emph{a priori}: $p(\boldsymbol{z}_{1:N}) = \prod_{i=1}^N p(\boldsymbol{z}_i)$. The joint distribution given all observations can therefore be factorized by 
$p(y_{1:N}, \boldsymbol{z}_{1:N}) = \prod_{i=1}^N p(y_i|\boldsymbol{z}_i) p(\boldsymbol{z}_i)$. 

EDL performs VI to approximate intractable posteriors, $p(\boldsymbol{z}_{1:N}|\mathcal{D})$, with an amortized mean-field variational family $q(\boldsymbol{z}_{1:N})=\prod_{i=1}^N q_{\boldsymbol{\theta}}(\boldsymbol{z}(\mathbf{x}_i))$.
Under this factorized and conditionally independent assumption, the \revise{negative} Evidence Lower BOund (ELBO) yields the decomposition across observations:
\begin{equation}\label{eq:avi-elbo}
\begin{split}
    \mathcal{L}_{\mathrm{ELBO}}(\boldsymbol{\theta})
    =
    \sum_{i=1}^N \left[
    \mathbb{E}_{q_{\boldsymbol{\theta}}(\boldsymbol{z}_i)}
    \big[
        - \log p(y_i\mid \boldsymbol{z}_i)
    \big]
    +
    \mathrm{KL}\!\left(
        q_{\boldsymbol{\theta}}(\boldsymbol{z}_i)
        \,\|\, p(\boldsymbol{z}_i)
    \right)\right].
\end{split}
\end{equation}
For conjugate pairs like the Normal–Inverse-Gamma (NIG)–Gaussian or the Dirichlet–Categorical model, both terms can be written in closed form.
In regression, EDL places an independent NIG prior on $\boldsymbol{z}_i:=(f_i,\sigma_i^2)$, and the observation $y_i$ is drawn from a Gaussian likelihood. For each input $\mathbf{x}_i$, the network $\phi_{\boldsymbol{\theta}}$ outputs parameters of the NIG distribution:
\begin{align}
    y_i \mid \boldsymbol{z}_i \sim \mathcal{N}(f_i,\sigma_i^2), 
    \qquad 
    \boldsymbol{z}_i \sim \mathrm{NIG}(\gamma_{\boldsymbol{\theta}}(\mathbf{x}_i),
\nu_{\boldsymbol{\theta}}(\mathbf{x}_i),
\alpha_{\boldsymbol{\theta}}(\mathbf{x}_i),
\beta_{\boldsymbol{\theta}}(\mathbf{x}_i)).
\end{align}
Marginalizing these latent parameters yields a Student-$t$ predictive distribution and closed-form uncertainty estimates. 
% The usual evidential objective consists of a data-fit term, given by the negative log marginal likelihood, together with a regularizer that discourages unwarranted evidence.

This interpretation clarifies the type of Bayesian inference performed by EDL. The shared neural network induces a smooth input-to-distribution map $\mathbf{x}\mapsto q_{\boldsymbol{\theta}}(\boldsymbol{z}_{\mathbf{x}})$, so nearby inputs may receive similar evidential parameters. However, this smoothness is a property of the amortization network rather than a property of a joint posterior over latent function values. 
% This independent latent structure admits an interesting interpretation through the lens of white-noise Gaussian processes, which we discuss next. 

\subsection{Variance contraction for the homoscedastic CLUE approximation}

For a fixed query input $\mathbf{x}_*$, the factorized likelihood in~\eqref{eq:clue-factorized-likelihood} induces the approximate query posterior
\begin{equation}
    \widetilde{p}(f_*\mid \mathcal{D},\mathbf{x}_*)
    \propto
    p(f_*\mid \mathbf{x}_*)
    \prod_{i=1}^N m_i(f_*;\mathbf{x}_i,\mathbf{x}_*),
    \label{eq:clue-factorized-query-posterior}
\end{equation}
where $m_i$ is the homoscedastic message defined in Section~\ref{sec:clue}. The next proposition concerns this approximate query posterior induced by the factorized CLUE approximation, not the exact GP posterior under full joint inference.

\begin{proposition}[Variance contraction for the homoscedastic CLUE approximation]
\label{prop:clue-approx-contraction}
Consider the known-homoscedastic CLUE model of Section~\ref{sec:clue}, fix a query location $\mathbf{x}_*$, and write
\[
    k_{**} := k_f(\mathbf{x}_*,\mathbf{x}_*) > 0,
    \qquad
    r_i(\mathbf{x}_*) := c_i(\mathbf{x}_*) + \sigma_{\mathrm{obs}}^2.
\]
Then the approximate posterior in~\eqref{eq:clue-factorized-query-posterior} is Gaussian,
\[
    \widetilde{p}(f_*\mid \mathcal{D},\mathbf{x}_*)
    =
    \mathcal{N}\!\bigl(
        f_*;\widetilde{m}_*(\mathbf{x}_*),
        \widetilde{v}_*(\mathbf{x}_*)
    \bigr),
\]
with variance
\[
    \widetilde{v}_*(\mathbf{x}_*)
    =
    \left(
        k_{**}^{-1}
        +
        \sum_{i=1}^N
        \frac{a_i(\mathbf{x}_*)^2}{r_i(\mathbf{x}_*)}
    \right)^{-1}.
\]
In particular, each observation contributes additive precision $a_i(\mathbf{x}_*)^2/r_i(\mathbf{x}_*)$ at the query location.
Consequently, if there exists $\eta>0$ and infinitely many indices $i$ such that
\[
    \frac{a_i(\mathbf{x}_*)^2}{r_i(\mathbf{x}_*)}
    \ge
    \eta,
\]
then $\widetilde{v}_*(\mathbf{x}_*)\to 0$ as the number of such observations tends to infinity.
\end{proposition}

\begin{proof}
Using the closed-form message from the homoscedastic model,
\[
    m_i(f_*;\mathbf{x}_i,\mathbf{x}_*)
    =
    (2\pi r_i)^{-1/2}
    \exp\!\left(
        -\frac{(y_i-a_i f_*)^2}{2r_i}
    \right)
    \propto
    \exp\!\left(
        -\frac{a_i^2}{2r_i}f_*^2
        +
        \frac{a_i y_i}{r_i}f_*
    \right),
\]
where for brevity $a_i=a_i(\mathbf{x}_*)$ and $r_i=r_i(\mathbf{x}_*)$. Multiplying these terms with the prior marginal
\[
    p(f_*\mid \mathbf{x}_*)
    =
    \mathcal{N}(f_*;0,k_{**})
\]
gives
\[
    \widetilde{p}(f_*\mid \mathcal{D},\mathbf{x}_*)
    \propto
    \exp\!\Bigg\{
        -\frac{1}{2}
        \left(
            k_{**}^{-1}
            +
            \sum_{i=1}^N \frac{a_i^2}{r_i}
        \right)f_*^2
        +
        \left(
            \sum_{i=1}^N \frac{a_i y_i}{r_i}
        \right)f_*
    \Bigg\},
\]
which is Gaussian with the stated variance. If $a_i(\mathbf{x}_*)^2/r_i(\mathbf{x}_*)\ge \eta$ for infinitely many $i$, then the precision
\[
    k_{**}^{-1}
    +
    \sum_{i=1}^N \frac{a_i(\mathbf{x}_*)^2}{r_i(\mathbf{x}_*)}
\]
diverges to $+\infty$, and therefore its reciprocal $\widetilde{v}_*(\mathbf{x}_*)$ converges to $0$.
\end{proof}

\begin{corollary}[Neighborhood contraction under continuous kernels]
\label{cor:clue-neighborhood-contraction}
Assume $k_f$ is continuous at $(\mathbf{x}_*,\mathbf{x}_*)$, with $k_f(\mathbf{x}_*,\mathbf{x}_*)>0$, and that there are infinitely many training inputs satisfying $\mathbf{x}_i\to \mathbf{x}_*$. Then the lower-bound condition in Proposition~\ref{prop:clue-approx-contraction} holds, and hence $\widetilde{v}_*(\mathbf{x}_*)\to 0$.
\end{corollary}

\begin{proof}
If $\mathbf{x}_i\to \mathbf{x}_*$, continuity implies
\[
    k_f(\mathbf{x}_i,\mathbf{x}_*)
    \to
    k_f(\mathbf{x}_*,\mathbf{x}_*),
    \qquad
    k_f(\mathbf{x}_i,\mathbf{x}_i)
    \to
    k_f(\mathbf{x}_*,\mathbf{x}_*).
\]
Hence
\[
    a_i(\mathbf{x}_*)
    =
    \frac{k_f(\mathbf{x}_i,\mathbf{x}_*)}{k_f(\mathbf{x}_*,\mathbf{x}_*)}
    \to 1,
    \qquad
    c_i(\mathbf{x}_*)
    =
    k_f(\mathbf{x}_i,\mathbf{x}_i)
    -
    \frac{k_f(\mathbf{x}_i,\mathbf{x}_*)^2}{k_f(\mathbf{x}_*,\mathbf{x}_*)}
    \to 0.
\]
Therefore $r_i(\mathbf{x}_*) \to \sigma_{\mathrm{obs}}^2$ and
\[
    \frac{a_i(\mathbf{x}_*)^2}{r_i(\mathbf{x}_*)}
    \to
    \frac{1}{\sigma_{\mathrm{obs}}^2}.
\]
So there exists $\eta>0$ such that $a_i(\mathbf{x}_*)^2/r_i(\mathbf{x}_*)\ge \eta$ for all sufficiently large $i$, and the claim follows from Proposition~\ref{prop:clue-approx-contraction}.
\end{proof}

\begin{remark}[Contrast with the white-noise limit]
For the white-noise kernel $k_{\mathrm{WN}}(\mathbf{x},\mathbf{x}') = \sigma_\mu^2\delta_{\mathbf{x}=\mathbf{x}'}$, one has $a_i(\mathbf{x}_*)=0$ whenever $\mathbf{x}_i\neq \mathbf{x}_*$. Thus observations at nearby but distinct inputs contribute no precision to~\eqref{eq:clue-factorized-query-posterior}; only exact replicates at $\mathbf{x}_*$ reduce the variance. This recovers the pointwise uncertainty behavior diagnosed for independent-latent EDL.
\end{remark}

\subsection{Approximation error and potential failure modes}
\label{app:approx-error-failure-modes}

CLUE trades exact joint Bayesian inference for efficient amortized marginal inference. 
The main approximation arises from the factorized message objective in Eq.~\eqref{eq:clue-exact-likelihood}, where the exact conditional likelihood
\begin{equation}
p(y_{1:N} \mid \boldsymbol{z}_*)
=
\int p(y_{1:N} \mid \boldsymbol{z}_{1:N}) p(z_{1:N} \mid \boldsymbol{z}_*) \, d\boldsymbol{z}_{1:N}
\end{equation}
is replaced by a product of one-observation messages,
\begin{equation}
\widetilde p(y_{1:N} \mid \boldsymbol{z}_*)
=
\prod_{i=1}^N
\int p(y_i \mid \boldsymbol{z}_i) p(\boldsymbol{z}_i \mid \boldsymbol{z}_*) \, d\boldsymbol{z}_i .
\end{equation}
Equivalently, this replaces the conditional joint distribution
$p(\boldsymbol{z}_{1:N} \mid \boldsymbol{z}_*)$ with the product of its conditional marginals
$\prod_i p(\boldsymbol{z}_i \mid \boldsymbol{z}_*)$. This approximation preserves the desired
kernel-mediated influence of each observation on a query latent, but it
discards residual dependencies among the training latents after conditioning
on $\boldsymbol{z}_*$. As a result, CLUE should be interpreted as an amortized
composite-likelihood approximation to query-wise posterior marginals, rather
than as exact GP-style posterior inference.

This approximation may fail in several regimes. First, when many observations
are close to one another under the kernel, their associated latent variables
may remain strongly correlated even after conditioning on the query latent.
Treating their messages as conditionally independent can overcount redundant
evidence, causing epistemic uncertainty to contract too aggressively. This may
lead to overconfident predictions in dense but highly correlated regions.
Second, when the kernel lengthscale is too short, evidence propagates only
locally and CLUE can revert toward behavior similar to independent-latent
evidential learning. Conversely, when the lengthscale is too long, evidence may
propagate across semantically unrelated inputs, leading to underestimation of
uncertainty away from genuinely supported regions. Third, in high-dimensional
or structured input spaces, simple input-space kernels such as RBF kernels may
not capture semantic similarity, so nearby points under the kernel need not
correspond to observations that should share uncertainty information.

The query distribution used for amortized training introduces an additional
source of approximation. In this work, we train query-wise marginals around a
smoothed empirical distribution. This focuses the inference network on regions
near the observed data support, but it does not guarantee calibrated behavior
far from that support. If the smoothing scale is too small, off-support
uncertainty may be poorly constrained by the objective; if it is too large, the
model may learn overly smooth uncertainty behavior in regions where little
evidence exists.

Finally, in the heteroscedastic variant, the message term is estimated by Monte
Carlo and the logarithm is applied after Monte Carlo averaging. This yields a
biased estimator for finite sample size. Although the bias vanishes as the
number of inner samples increases, finite-sample bias may affect calibration,
especially when the likelihood is heavy-tailed, the observation noise is large,
or the conditional distribution over latent noise variables has high variance.

These limitations suggest that CLUE should be viewed as a scalable middle ground
between standard evidential learning and full joint Bayesian inference. It
restores cross-input information propagation absent from independent-latent EDL
while retaining single-pass prediction, but its uncertainty estimates depend on
the quality of the kernel, likelihood specification, query distribution, and
message approximation. In safety-critical applications, these choices should be
validated with calibration diagnostics and sensitivity analysis.

% \newpage

\section{Extension to classification~(C-CLUE)}\label{app:clue-cls}
\revise{In this section, we introduce the extension of CLUE for classification, which we refer to as C-CLUE (classification CLUE). We first describe the binary setting and then generalize the construction to multiclass classification. }

\paragraph{Binary classification.}
Consider a binary classification dataset
$\mathcal D=\{(x_i,y_i)\}_{i=1}^N$, where $y_i\in\{0,1\}$.
We place a Gaussian process prior on a latent decision function $f(\cdot)$ and adopt a Bernoulli observation model:
\begin{equation}
    f(\cdot)\sim\mathcal{GP}(0,k),\qquad
    y_i\mid f_i\sim
    \operatorname{Bernoulli}(\sigma(f_i)),
    \label{eq:cclue_binary_model}
\end{equation}
where $f_i=f(x_i)$ and
$\sigma(t)=(1+\exp(-t))^{-1}$ is the sigmoid function.
As in regression, the kernel $k$ captures prior dependence between latent function values, allowing observations to inform the posterior at nearby query locations.

For a query input $x_*$, we approximate the marginal posterior of $f_*=f(x_*)$ using an amortized Gaussian variational distribution:
\begin{equation}
    q_{\boldsymbol{\theta}}(f_*\mid x_*)
    =\mathcal N\left(
        f_*;m_{\boldsymbol{\theta}}(x_*),
        v_{\boldsymbol{\theta}}(x_*)
    \right),
    \label{eq:cclue_variational}
\end{equation}
where an inference network $\phi_{\boldsymbol{\theta}}$ predicts the posterior mean $m_{\boldsymbol{\theta}}(x_*)$ and variance $v_{\boldsymbol{\theta}}(x_*)>0$.

\paragraph{Kernel-mediated likelihood approximation.}
Following the factorized likelihood approximation in Section~\ref{sec:fac-lik}, we approximate the likelihood conditioned on the query latent variable $f_*$ as a product of observation-wise messages:
\begin{equation}
    \widetilde p(y_{1:N}\mid f_*)
    =\prod_{i=1}^{N}m_i(f_*),
    \qquad
    m_i(f_*)
    =\int p(y_i\mid f_i)
        p(f_i\mid f_*)\,df_i.
    \label{eq:cclue_messages}
\end{equation}
Under the GP prior, the conditional distribution of each latent variable $f_i$ given $f_*$ is Gaussian:
\begin{equation}
    f_i\mid f_*
    \sim \mathcal N\left(
        a_i(x_*)f_*,c_i(x_*)
    \right),
\end{equation}
where
\begin{equation}
    a_i(x_*)=
    \frac{k(x_i,x_*)}{k(x_*,x_*)},
    \qquad
    c_i(x_*)=
    k(x_i,x_i)-
    \frac{k(x_i,x_*)^2}{k(x_*,x_*)}.
\end{equation}
The resulting likelihood message for binary classification is
\begin{equation}
    m_i(f_*)=
    \mathbb E_{f_i\sim
    \mathcal N(a_i f_*,c_i)}
    \left[
       \sigma(f_i)^{y_i}
       (1-\sigma(f_i))^{1-y_i}
    \right],
    \label{eq:cclue_logistic_message}
\end{equation}
where the dependence of $a_i$ and $c_i$ on $x_*$ is omitted for brevity.
The kernel therefore controls how strongly each observation influences the query latent variable. Observations that are strongly correlated with $x_*$ contribute informative likelihood messages, whereas weakly correlated observations yield messages that depend only weakly on $f_*$.

\paragraph{Amortized variational objective.}
Using the same query distribution $p(x_*)$ as in the regression formulation, we minimize the approximate negative evidence lower bound:
\begin{equation}
\begin{aligned}
    \widetilde{\mathcal L}_{\mathrm{C\text{-}CLUE}}
    (\boldsymbol{\theta})
    =\mathbb E_{p(x_*)}\Bigg[
       &-\sum_{i=1}^{N}
       \mathbb E_{q_{\boldsymbol{\theta}}(f_*\mid x_*)}
       \left[\log m_i(f_*)\right] +\mathrm{KL}\left(
       q_{\boldsymbol{\theta}}(f_*\mid x_*)
       \,\|\,p(f_*)\right)
    \Bigg],
\end{aligned}
\label{eq:cclue_objective}
\end{equation}
where $p(f_*)=\mathcal N(0,k(x_*,x_*))$.
Since both the prior marginal and the variational posterior are Gaussian, the KL divergence admits a closed-form expression.

Unlike the Gaussian likelihood in homoscedastic regression, the logistic likelihood does not generally admit a closed-form message integral. We therefore approximate the expected log messages using nested reparameterized Monte Carlo estimation, following the heteroscedastic regression construction in Section~\ref{sec:model}.
Specifically, for each query point, we first sample
\begin{equation}
    f_*^{(\ell)}
    =m_{\boldsymbol{\theta}}(x_*)+
       \sqrt{v_{\boldsymbol{\theta}}(x_*)}\,
       \epsilon^{(\ell)},
    \qquad
    \epsilon^{(\ell)}\sim\mathcal N(0,1),
\end{equation}
and then draw conditional latent samples
\begin{equation}
    f_i^{(\ell,j)}
    =a_i(x_*)f_*^{(\ell)}
       +\sqrt{c_i(x_*)}\,
       \xi_i^{(\ell,j)},
    \qquad
    \xi_i^{(\ell,j)}\sim\mathcal N(0,1).
\end{equation}
The expected log message is estimated as
\begin{equation}
    \widehat{\ell}_i(x_*)
    =
    \frac{1}{L}\sum_{\ell=1}^{L}
    \log\left[
       \frac{1}{J}\sum_{j=1}^{J}
       p(y_i\mid f_i^{(\ell,j)})
    \right],
    \label{eq:cclue_mc_message}
\end{equation}
where $L$ and $J$ are the outer and inner Monte Carlo sample counts, respectively.
The reparameterization enables gradient-based optimization through the sampled latent variables.
As in heteroscedastic regression, applying the logarithm to a finite-sample estimate of each message introduces bias, which vanishes asymptotically as $J$ increases.
The stochastic minibatch objective follows Eq.~\eqref{eq:clue-minibatch-objective}, replacing the exact expected log messages with $\widehat{\ell}_i(x_*)$.

\paragraph{Predictive probabilities and uncertainty.}
At test time, C-CLUE obtains the approximate latent posterior from a single forward pass of the inference network.
The predictive probability for binary classification is then obtained by marginalizing the Bernoulli likelihood over this posterior:
\begin{equation}
    p_{\boldsymbol{\theta}}(y_*=1\mid x_*)
    =
    \mathbb E_{q_{\boldsymbol{\theta}}(f_*\mid x_*)}
    [\sigma(f_*)].
    \label{eq:cclue_prediction}
\end{equation}
Although this logistic-normal expectation has no general closed form, it can be efficiently approximated using fixed-order Gauss--Hermite quadrature without additional neural network evaluations.
Alternatively, under a probit observation model
$p(y_i=1\mid f_i)=\Phi(f_i)$, the predictive integral admits the closed-form expression
\begin{equation}
    p_{\boldsymbol{\theta}}(y_*=1\mid x_*)
    =
    \Phi\left(
       \frac{m_{\boldsymbol{\theta}}(x_*)}
       {\sqrt{1+v_{\boldsymbol{\theta}}(x_*)}}
    \right),
    \label{eq:cclue_probit_prediction}
\end{equation}
where $\Phi$ denotes the standard Gaussian cumulative distribution function.

The variational posterior further enables the decomposition of predictive uncertainty into aleatoric and epistemic components.
In particular, epistemic uncertainty can be quantified by the mutual information between the predicted label and the latent decision function:
\begin{equation}
\begin{aligned}
    U_{\mathrm{epi}}(x_*)
    =&\ H\left[
       p_{\boldsymbol{\theta}}(y_*\mid x_*)
       \right] -\mathbb E_{q_{\boldsymbol{\theta}}(f_*\mid x_*)}
       \left[
          H[p(y_*\mid f_*)]
       \right],
\end{aligned}
\label{eq:cclue_mutual_information}
\end{equation}
where $H[\cdot]$ denotes entropy.
The first term measures total predictive uncertainty, while the second captures the expected conditional uncertainty associated with the observation model.
Both terms can be efficiently evaluated using one-dimensional deterministic quadrature.

\paragraph{Multiclass extension.}
For $K$-class classification, we introduce a vector-valued latent decision function
$\mathbf f(x)=(f^{(1)}(x),\ldots,f^{(K)}(x))^\top$,
with independent GP priors across classes:
\begin{equation}
    f^{(k)}(\cdot)\sim
    \mathcal{GP}(0,k_k),
    \qquad k=1,\ldots,K.
\end{equation}
The observation model is defined by a categorical likelihood with softmax probabilities:
\begin{equation}
    y_i\mid\mathbf f_i
    \sim
    \operatorname{Categorical}
    \left(\operatorname{softmax}(\mathbf f_i)\right).
    \label{eq:cclue_multiclass}
\end{equation}
We adopt a factorized Gaussian amortized posterior:
\begin{equation}
    q_{\boldsymbol{\theta}}(\mathbf f_*\mid x_*)
    =
    \prod_{k=1}^{K}
    \mathcal N\left(
       f_*^{(k)};
       m_{{\boldsymbol{\theta}},k}(x_*),
       v_{{\boldsymbol{\theta}},k}(x_*)
    \right).
\end{equation}
The corresponding observation-wise likelihood message becomes
\begin{equation}
    m_i(\mathbf f_*)
    =
    \int
       \operatorname{softmax}_{y_i}(\mathbf f_i)
       \prod_{k=1}^{K}
       p(f_i^{(k)}\mid f_*^{(k)})
       \,d\mathbf f_i.
    \label{eq:cclue_multiclass_message}
\end{equation}
As in binary classification, these non-conjugate integrals are approximated using reparameterized Monte Carlo estimation during training.
Under the independent-GP construction and factorized variational posterior, the Gaussian KL regularizer decomposes across latent dimensions.

At inference time, the predictive class probabilities are obtained by marginalizing the softmax likelihood over the amortized posterior:
\begin{equation}
    p_{\boldsymbol{\theta}}(y_*=k\mid x_*)
    =
    \mathbb E_{q_{\boldsymbol{\theta}}(\mathbf f_*\mid x_*)}
    \left[
       \operatorname{softmax}_k(\mathbf f_*)
    \right],
    \label{eq:cclue_multiclass_prediction}
\end{equation}
which can be approximated using Monte Carlo estimation.
Thus, both binary and multiclass C-CLUE preserve the defining amortized inference property of CLUE: a single neural network evaluation yields an approximate query posterior, without requiring test-time posterior optimization or ensemble evaluation.
While computing predictive probabilities may involve numerical integration, this requires no additional inference-network evaluations.
For a fixed integration budget, the computational cost depends on the numerical integration scheme and the number of classes, but not on the number of training observations.

As in regression, C-CLUE approximates query-wise posterior marginals rather than the full joint GP posterior.
Consequently, its uncertainty estimates remain subject to the limitations arising from the factorized likelihood approximation, kernel specification, and amortized inference.

\newpage

\section{Supplementary experimental results}\label{app:experiments}

\subsection{Simulated experiment: on the contraction of EDL uncertainty}
\subsubsection{Experiment setup}

\paragraph{Data generation.}
We consider a one-dimensional regression problem with ground-truth function
\[
f^\star(x)=0.5+0.5\sin(x).
\]
Training inputs are sampled uniformly from $[-\pi/2,\pi/2]$, and observations are
generated according to
\[
y=f^\star(x)+\epsilon,
\qquad
\epsilon \sim \mathcal{N}(0,\sigma_{\text{obs}}^2),
\]
with $\sigma_{\text{obs}}=0.2$. Predictions are
evaluated on a dense grid of $900$ points over $[-2\pi,2\pi]$, which includes a
large extrapolation region outside the training support.

\paragraph{Model architectures.}
We use a Normal-Inverse-Gamma evidential regressor with the ELBO training objective described in Eq.~\eqref{eq:canonical-location-elbo}. It uses a fully
connected multilayer perceptron with two hidden layers of width $1024$ and Tanh
activations. The network outputs four quantities parameterizing a
Normal-Inverse-Gamma distribution:
\[
(\mu, v, \alpha, \beta),
\]
where $\mu$ is the predictive mean, $v>0$ controls epistemic uncertainty,
$\alpha>1$ is the inverse-gamma shape parameter, and $\beta>0$ is the
inverse-gamma scale parameter. Positivity constraints are enforced using
softplus activation.

\paragraph{Training details.}
The model is trained with stochastic gradient descent using learning rate
$2\times 10^{-3}$ for $1000$ epochs. The objective is the Student-$t$ negative
log-likelihood induced by the Normal-Inverse-Gamma marginal predictive
distribution, plus a KL regularization term between the predicted NIG
distribution and a fixed NIG prior $\mathrm{NIG}(\mu_0,v_0,\alpha_0,\beta_0)$. 
The KL weight is set to $\lambda_{\mathrm{KL}}=0.3$ unless specified. The prior parameters are
$\mu_0=0$, $v_0=10^{-3}$, $\alpha_0=1$, and $\beta_0=1$. The random seed is fixed
to $0$.

\subsubsection{Additional experiment results}\label{app:edlbehavior}

This appendix provides additional discussion of empirical behaviors of evidential
deep learning that complement the uncertainty concentration analysis in the main
text. In particular, we examine asymptotic calibration of aleatoric uncertainty
under correct model specification, the effect of the regularization
hyperparameter $\lambda$ on posterior concentration, and the resulting on- and
off-dataset uncertainty behavior. These observations offer further intuition
without introducing additional modeling assumptions.

\begin{figure*}[]
    \centering
    \begin{subfigure}[b]{0.24\textwidth}
        \centering
        \includegraphics[width=\textwidth]{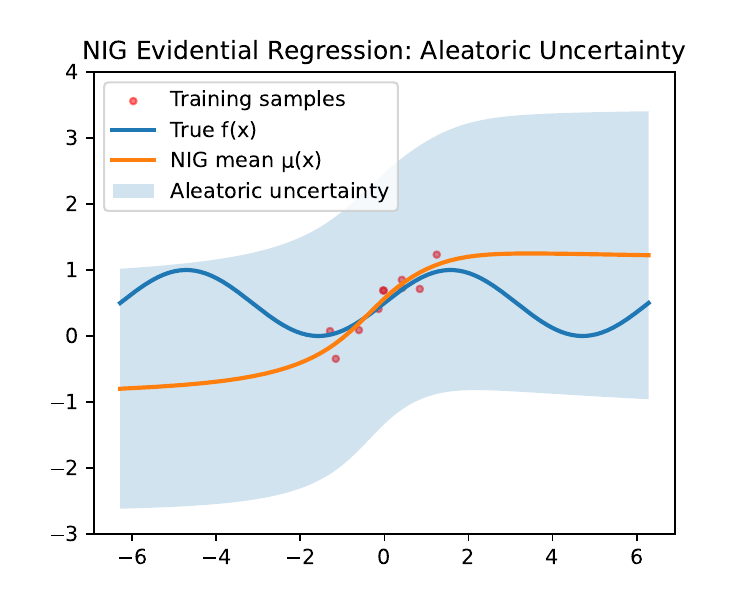}
        \caption{}
        \label{fig:ale_10points}
    \end{subfigure}
    \hfill
    \begin{subfigure}[b]{0.24\textwidth}
        \centering
        \includegraphics[width=\textwidth]{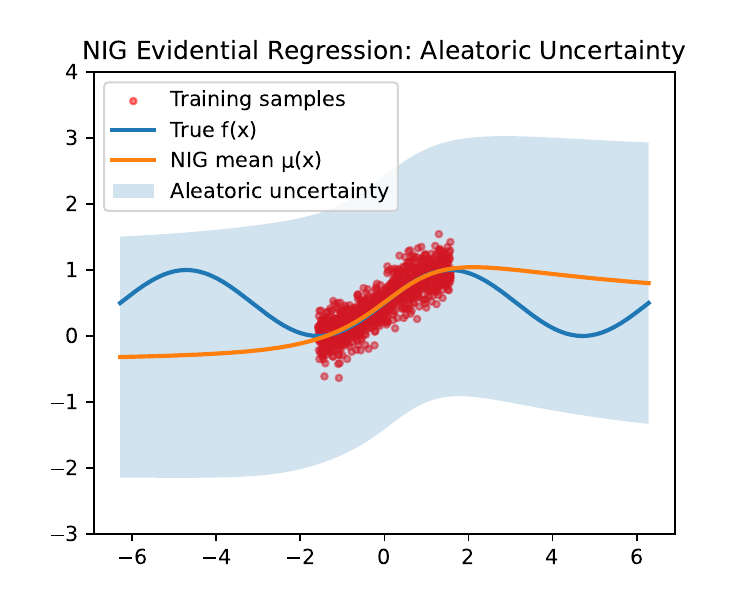}
        \caption{}
        \label{fig:ale_1000points}
    \end{subfigure}
    \hfill
    \begin{subfigure}[b]{0.24\textwidth}
        \centering
        \includegraphics[width=\textwidth]{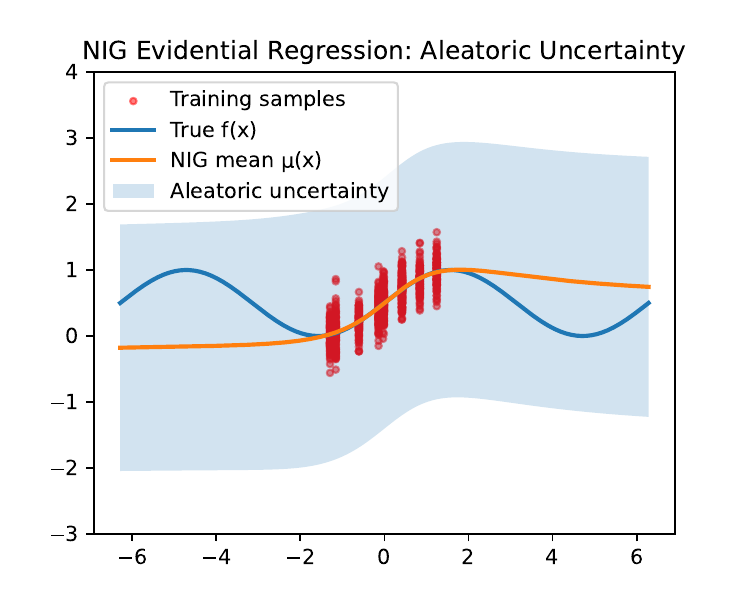}
        \caption{}
        \label{fig:ale_10repeated_points_c}
    \end{subfigure}
    \hfill
    \begin{subfigure}[b]{0.24\textwidth}
        \centering
        \includegraphics[width=\textwidth]{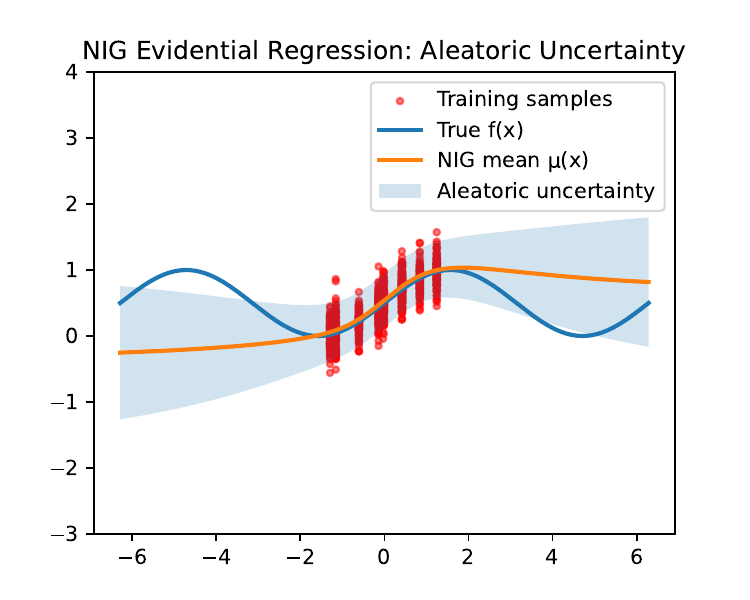}
        \caption{}
        \label{fig:ale_10repeated_points}
    \end{subfigure}

    \caption{Aleatoric uncertainty predicted by evidential deep regression under different data regimes. Panels (a–c) show the aleatoric uncertainty predicted by evidential deep regression for (a) 10 observations, (b) 1000 distinct observations, and (c) 10 distinct input locations with 100 repeated observations per location. Panel (d) shows the aleatoric uncertainty predicted by a model trained using location-indexed ELBO objective in ~\eqref{eq:canonical-location-elbo} under 10 distinct input locations with 100 repeated observations per location.}
    \label{fig:edl_ale}
\end{figure*}

\paragraph{Asymptotically calibrated aleatoric uncertainty under correct model specification.}
Aleatoric uncertainty typically refers to observation noise of hidden function. 
The correct statistic estimation of observation noise typically rely on repeated observation or strong inductive bias. 
When presented with non-repeated data, no matter sparse or dense, the model typically predicts unreliable aleatoric uncertainty, as in Figure~\ref{fig:ale_10points} and ~\ref{fig:ale_1000points}. 
The aleatoric uncertainty remains unreliable even when the number of repeated observations increases: this is because the input data with same location $\mathbf{x}_i = \mathbf{x}_j, i\neq j$ assigns different latent variables $\boldsymbol{z}_i, \boldsymbol{z}_j$ while their predicted distribution are constrained to be identical by the neural inference network $q_{\boldsymbol{\theta}}(\boldsymbol{z}_i) = q_{\boldsymbol{\theta}}(\boldsymbol{z}_j)$, which means the statistical strength of observation are \emph{averaged} instead of \emph{accumulated}. The predicted observation noise remains prior like. 

When the objective changes to the location-indexed counterpart in Eq.~\eqref{eq:canonical-location-elbo}, one shared latent variable is assigned to each distinct input location, which means the statistical strength of observation can be \emph{accumulated}. With the number of repeated observations increases and correct model specification, (The likelihood being Gaussian, which matches the true observation noise being Gaussian), the predicted observation noise asymptotically goes to the true observation noise, as shown in Figure~\ref{fig:ale_10repeated_points}. 

\paragraph{Effect of the hyperparameter $\lambda$.}
In Bayesian inference, a temperature parameter controls posterior concentration
by adjusting the relative influence of the likelihood and the prior. A tempered
posterior of the form
\[
p_T(\theta \mid x) \propto p(x \mid \theta)^{1/T}\,p(\theta)
\]
reduces to standard Bayesian inference when $T=1$, becomes flatter at higher
temperatures, and more concentrated at lower temperatures.
In evidential deep learning, the hyperparameter $\lambda$ weights the
Kullback--Leibler divergence that regularizes the predicted Dirichlet or
Normal--Inverse-Gamma distribution toward the prior.
This weighting plays an analogous role to a temperature parameter by controlling
the strength of the likelihood relative to the prior in the variational
objective.

\begin{figure*}[]
    \centering

    % ---------- Row 1 ----------
    \begin{subfigure}[b]{0.32\textwidth}
        \centering
        \includegraphics[width=\textwidth]{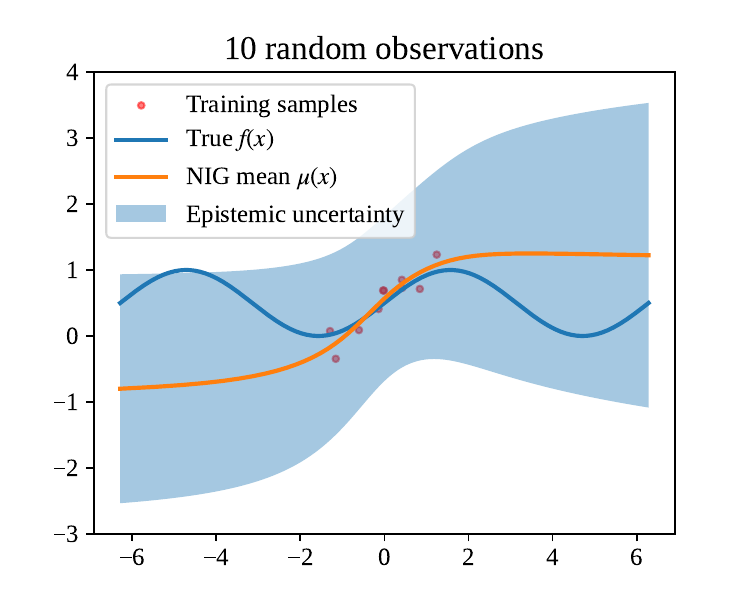}
        \caption{$\lambda = 0.3$}
        \label{fig:EDL_Epi_10Points}
    \end{subfigure}
    \hfill
    \begin{subfigure}[b]{0.32\textwidth}
        \centering
        \includegraphics[width=\textwidth]{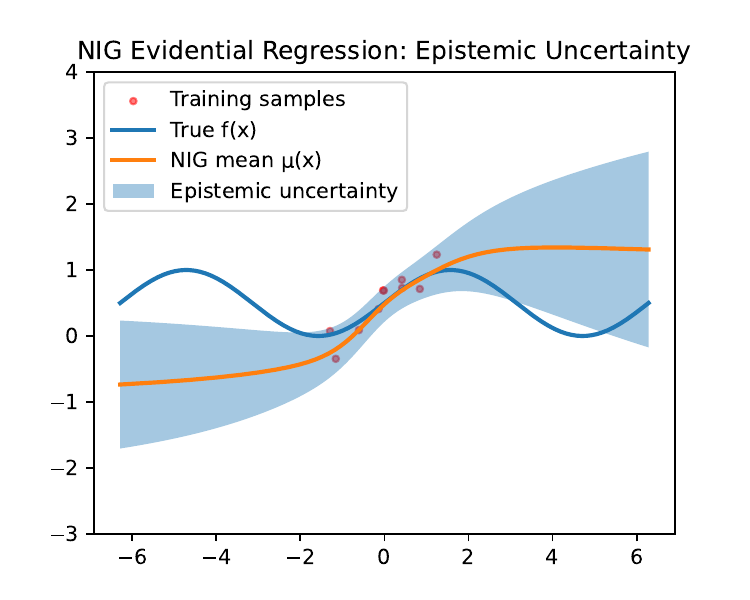}
        \caption{$\lambda = 0.03$}
        \label{fig:EDL_Epi_10Points_TemperedX10}
    \end{subfigure}
    \hfill
    \begin{subfigure}[b]{0.32\textwidth}
        \centering
        \includegraphics[width=\textwidth]{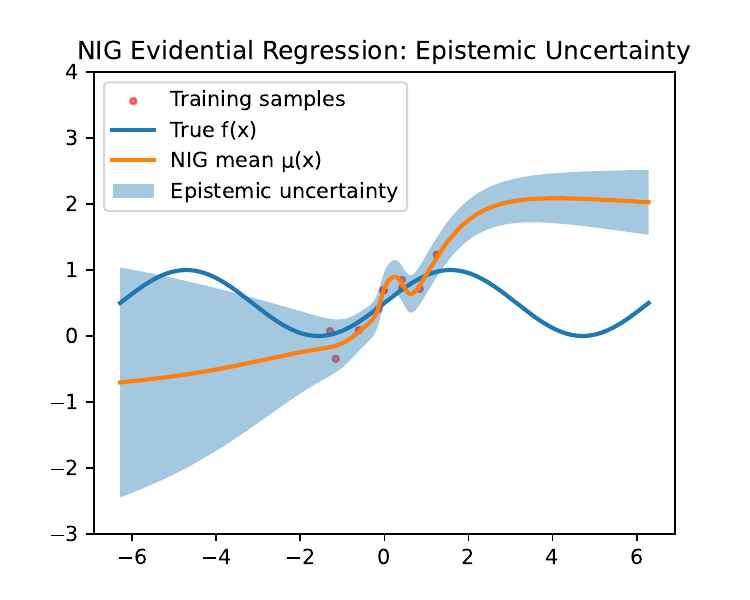}
        \caption{$\lambda = 0.003$}
        \label{fig:EDL_Epi_10Points_TemperedX100}
    \end{subfigure}
    
    \begin{subfigure}[b]{0.32\textwidth}
        \centering
        \includegraphics[width=\textwidth]{Figures/EDR_Behavior/EDL_Ale_10Points.pdf}
        \caption{$\lambda = 0.3$}
        \label{fig:EDL_Ale_10Points}
    \end{subfigure}
    \hfill
    \begin{subfigure}[b]{0.32\textwidth}
        \centering
        \includegraphics[width=\textwidth]{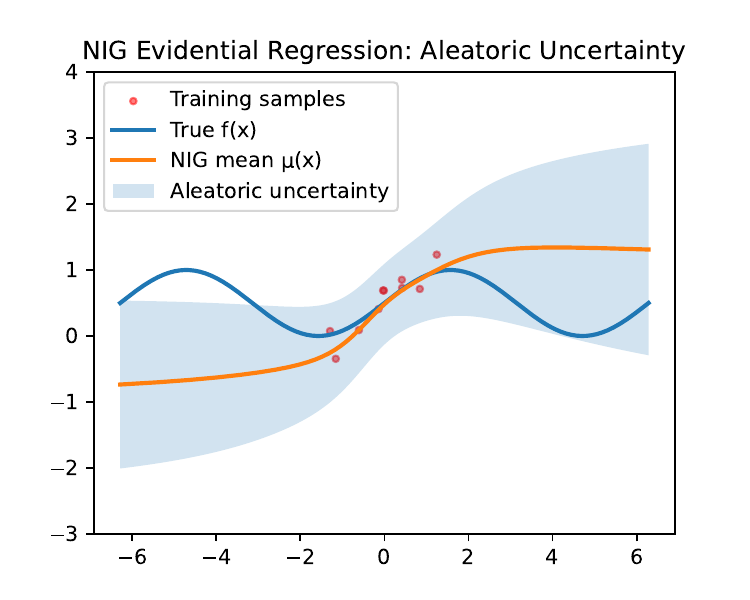}
        \caption{$\lambda = 0.03$}
        \label{fig:EDL_Ale_10Points_TemperedX10}
    \end{subfigure}
    \hfill
    \begin{subfigure}[b]{0.32\textwidth}
        \centering
        \includegraphics[width=\textwidth]{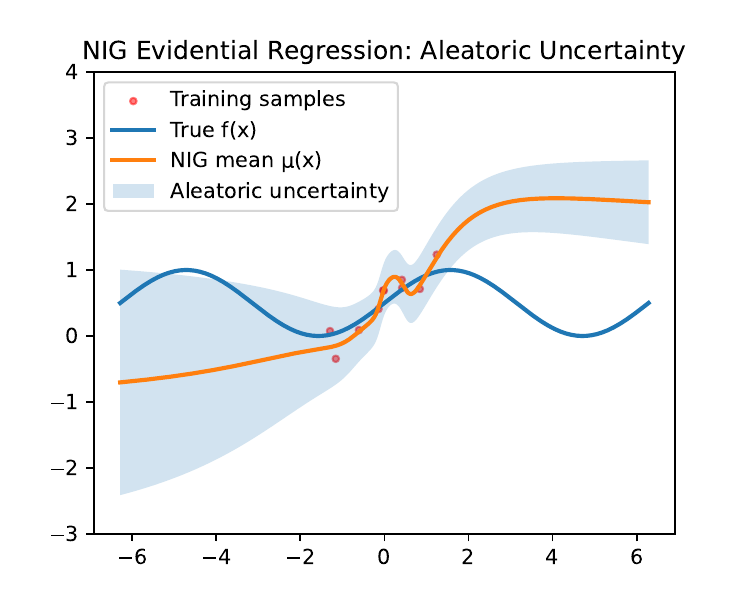}
        \caption{$\lambda = 0.003$}
        \label{fig:EDL_ALe_10Points_TemperedX100}
    \end{subfigure}
    \caption{Evidential deep regression under different values of the hyperparameter $\lambda$. Panels (a–c) show the epistemic uncertainty predicted by evidential deep regression trained with $\lambda \in {0.3, 0.03, 0.003}$, while panels (d–f) show the corresponding aleatoric uncertainty under the same settings. Decreasing $\lambda$ yields sharper and more concentrated posterior distributions, consistent with a tempered Bayesian interpretation in which $\lambda$ controls the effective strength of the likelihood relative to the prior. As a result, epistemic uncertainty is reduced more aggressively in data-supported regions, but overly small values of $\lambda$ may lead to faster concentration at the cost of increased overfitting, as reflected in the aleatoric uncertainty estimates. }
    \label{fig:edl_lambda}
\end{figure*}

Optimizing the evidence lower bound with the KL term scaled by $\lambda$ is
equivalent, up to a positive multiplicative constant, to performing variational
inference with respect to a tempered posterior
\[
p(\boldsymbol{z} \mid y, \mathbf{x}) \propto p(y \mid \boldsymbol{z}, \mathbf{x})^{1/\lambda}\,p(\boldsymbol{z} \mid \mathbf{x}).
\]
From this perspective, scaling the KL term by $\lambda$ corresponds to adjusting
the effective number of observations contributing to the posterior.
As shown in Figure \ref{fig:edl_lambda}, larger values of $\lambda$ yield flatter, higher-entropy posteriors with weaker
epistemic concentration, while smaller values of $\lambda$ produce sharper,
more concentrated posteriors and reduced epistemic uncertainty. This interpretation is consistent with empirical observations that decreasing
$\lambda$ accelerates epistemic uncertainty collapse. 

\begin{figure*}[]
    \centering

    % ---------- Row 1 ----------
    \begin{subfigure}[b]{0.32\textwidth}
        \centering
        \includegraphics[width=\textwidth]{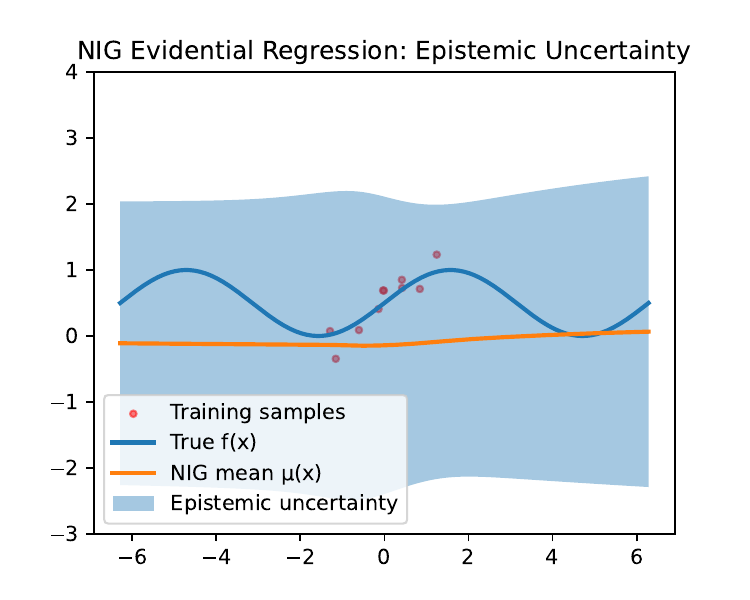}
        \caption{}
        \label{fig:EDL_Epi_0Epochs}
    \end{subfigure}
    \hfill
    \begin{subfigure}[b]{0.32\textwidth}
        \centering
        \includegraphics[width=\textwidth]{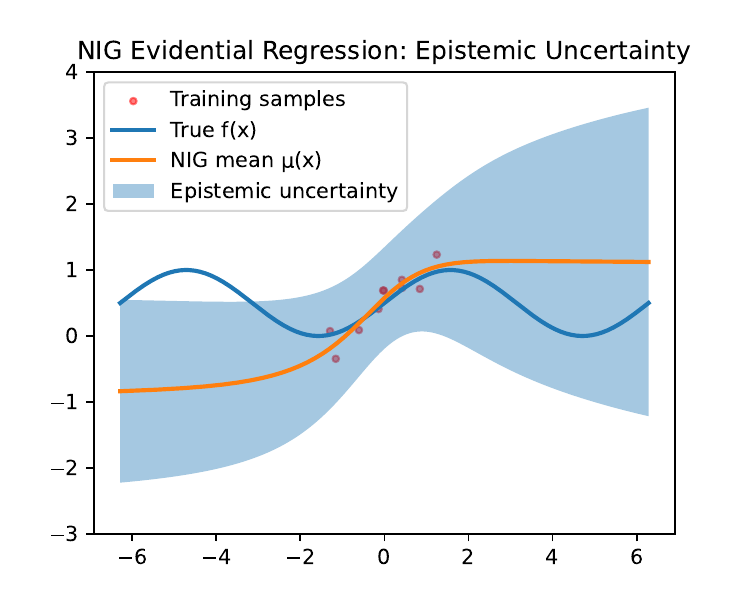}
        \caption{}
        \label{fig:EDL_Epi_100Epochs}
    \end{subfigure}
    \hfill
    \begin{subfigure}[b]{0.32\textwidth}
        \centering
        \includegraphics[width=\textwidth]{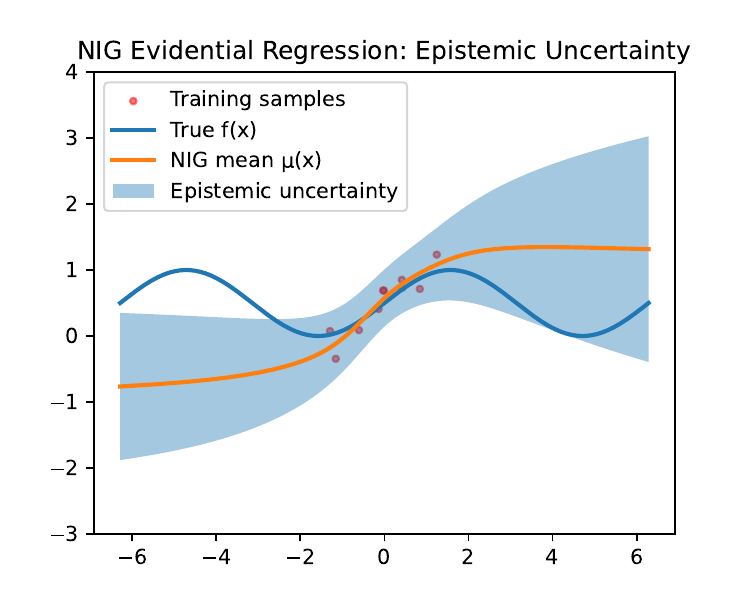}
        \caption{}
        \label{fig:EDL_Epi_1000Epochs}
    \end{subfigure}
    
    \begin{subfigure}[b]{0.32\textwidth}
        \centering
        \includegraphics[width=\textwidth]{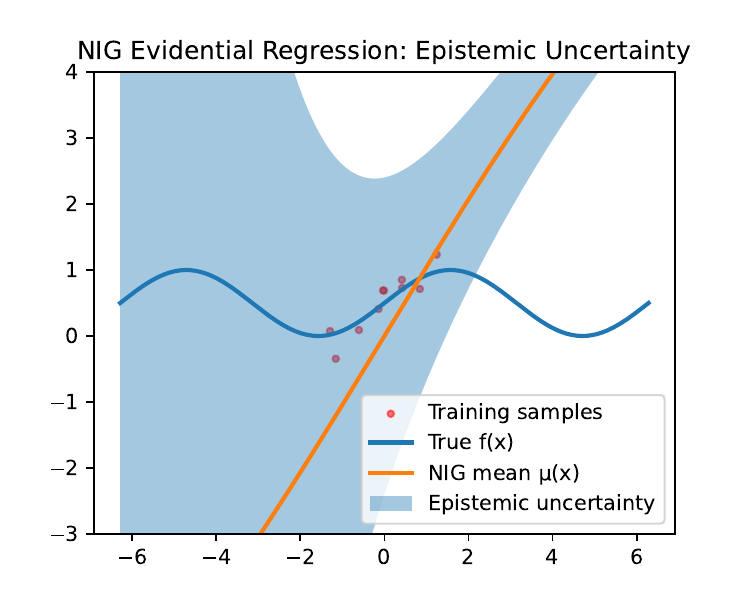}
        \caption{}
        \label{fig:EDL_Epi_BadInit0Epochs}
    \end{subfigure}
    \hfill
    \begin{subfigure}[b]{0.32\textwidth}
        \centering
        \includegraphics[width=\textwidth]{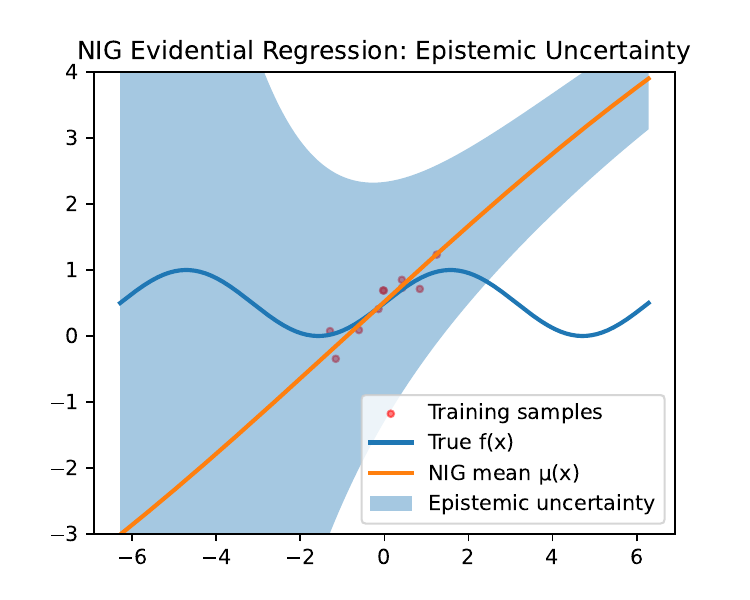}
        \caption{}
        \label{fig:EDL_Epi_BadInit100Epochs}
    \end{subfigure}
    \hfill
    \begin{subfigure}[b]{0.32\textwidth}
        \centering
        \includegraphics[width=\textwidth]{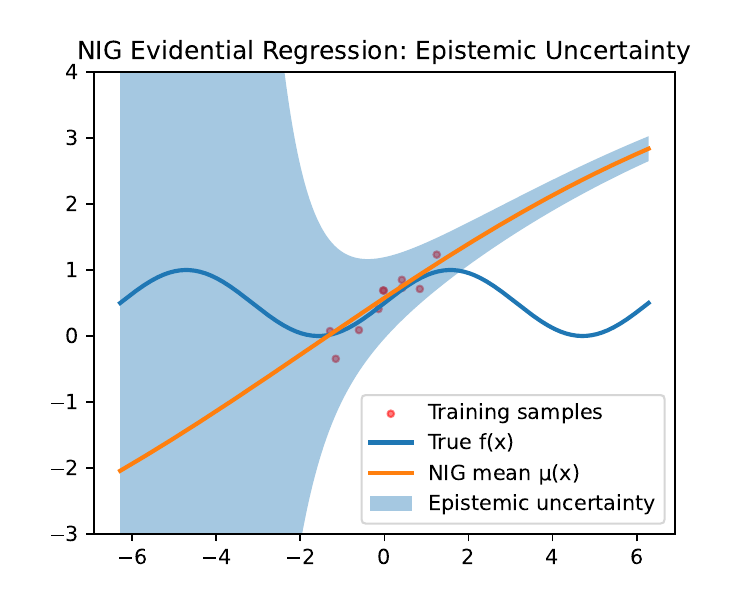}
        \caption{}
        \label{fig:EDL_Epi_BadInit1000Epochs}
    \end{subfigure}
    \caption{Evidential deep regression under different initialization schemes. Panels (a–c) show the predicted epistemic uncertainty of evidential deep regression initialized using PyTorch’s default initialization for linear layers, which applies Kaiming uniform initialization to both weights and biases, and trained for 0, 100, and 1000 epochs, respectively. Under this prior-like initialization, the model initially predicts uniformly high uncertainty across the input space, which contracts progressively in data-supported regions during training. Panels (d–f) show the corresponding epistemic uncertainty for a model initialized with constant weights (0.01) and trained for the same number of epochs. This non–prior-like initialization can hinder the expected uncertainty concentration behavior, leading to poorly calibrated epistemic uncertainty.}
    \label{fig:edl_init}
\end{figure*}

\paragraph{On- and off-dataset behavior.}
As shown in previous sections, evidential deep learning (EDL) is trained to match the posterior of an independent Bayesian latent-variable model on the training inputs. While some prior works explicitly incorporate out-of-distribution (OOD) data and enforce prior predictions, most EDL approaches do not.
Nevertheless, higher uncertainty is often observed away from the training data.
We attribute this behavior to the implicit prior induced by model initialization rather than to the Bayesian structure itself.
When initialized in a prior-like manner (Figure~\ref{fig:edl_init}), the model predicts
uniformly high uncertainty across the input space, which contracts near observed inputs during training while remaining largely unchanged in unsupported regions due to the absence of training signal.
In contrast, non-prior-like initialization can prevent this ideal concentration behavior (Figure~\ref{fig:edl_init}).

\subsection{Simulated experiment: 1D regression}\label{app:1dtoy}

\subsubsection{Experiment setup}\label{app:toyhomo}

\paragraph{Data generation.}
We consider a one-dimensional regression problem on $x\in[-3,3]$ with ground-truth
function
\[
f^\star(x)=\sin(1.5x)+0.3\cos(3x).
\]
To induce uneven data support, we sample $N=220$ training inputs with strongly
imbalanced density: $200$ points are drawn uniformly from $[-3,-1]$ (dense region)
and $20$ points are drawn uniformly from $[1,3]$ (sparse region). Predictions are
evaluated on a dense grid over $[-3,3]$, which includes an unsupported region
$[-1,1]$ as well as extrapolation beyond the training support.

We evaluate two observation-noise settings. In the known homoscedastic setting,
observations are generated according to
\[
y = f^\star(x) + \epsilon, 
\qquad 
\epsilon \sim \mathcal{N}(0,\sigma_{\text{obs}}^2),
\]
with $\sigma_{\text{obs}} = 0.15$. In the unknown heteroscedastic setting, the
observation noise variance depends on the input location:
\[
y = f^\star(x) + \epsilon(x), \qquad
\epsilon(x) \sim \mathcal{N}\!\left(0,\sigma_{\text{obs}}^2(x)\right),
\]
where
\[
\sigma_{\text{obs}}(x)=
\begin{cases}
0.2, & x \in [-3,-1], \\
0.1, & x \in [1,3].
\end{cases}
\]
This heteroscedastic design induces higher aleatoric uncertainty in the dense
region and lower aleatoric uncertainty in the sparse region, allowing us to assess
whether models can correctly disentangle epistemic and aleatoric uncertainty under
uneven data coverage.

\paragraph{Model architectures.}
All neural baselines (EDR, CLUE, MFVI-BNN) share the same backbone architecture: a
fully connected multilayer perceptron with three hidden layers of width $512$ and
SiLU activations. This architecture is used both for predictive mean estimation and
for parameterizing amortized variational distributions where applicable.
The GP baseline uses two independent GPs for modeling each of predictive mean function and log-noise function. 

\paragraph{Training details.}
All models are trained using the Adam optimizer with learning rate $10^{-3}$ for
$5000$ epochs. Deep ensembles consist of $5$ independently trained models with
identical architectures and optimization settings. Bayesian neural networks with
mean-field variational inference use diagonal Gaussian weight posteriors and are
trained with the same optimizer and schedule.

For CLUE in the homoscedastic setting, we use an RBF kernel with length-scale
$l=0.1$ and $\sigma_{\text{data}}=1$. In the heteroscedastic setting, we use an
RBF kernel with length-scale $l=0.1$ for the mean function and $l=5$ for the
log-noise function, with $\sigma_{\text{data}}=1$. The number of Monte Carlo
samples used to estimate the per-sample expected log-likelihood $J$ is set to
$500$.

For evidential deep regression trained with the ELBO, the KL regularization weight
$\lambda$ is selected from $\{1,0.1,0.01\}$, and we report results for the best
setting $\lambda=0.01$. For Gaussian process baselines, we use an RBF kernel with
length-scale $l=1$ in the homoscedastic setting, and RBF kernels with length-scale
$l=1$ for both the mean and log-noise functions in the heteroscedastic setting.

\paragraph{Baselines and evaluation.}
Exact Gaussian process regression with an RBF kernel is included as a gold-standard
Bayesian baseline. We report results for CLUE, EDR with KL
regularization~(EDR-ELBO), EDR with OOD regularization (EDR-OOD), Bayesian neural network with mean field variational inference~(MFVI-BNN), and deep ensemble. All uncertainty visualizations report posterior predictive means
along with epistemic and aleatoric uncertainty components where applicable.

\subsubsection{Additional experiment results on known homoscedastic noise}\label{app:toyhomo}

\begin{figure}[t]
    \centering
    \begin{subfigure}[t]{0.32\linewidth}
        \centering
        \includegraphics[width=\linewidth]{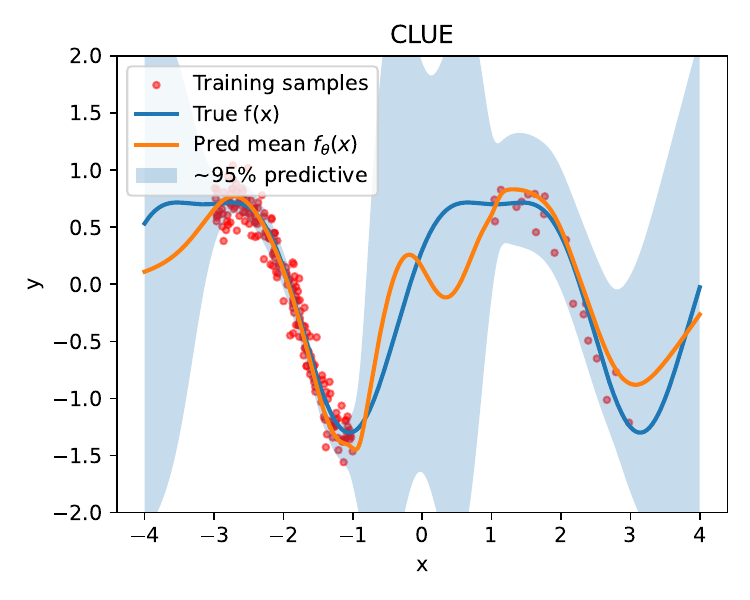}
        \label{fig:r1c1}
    \end{subfigure}
    \hfill
    \begin{subfigure}[t]{0.32\linewidth}
        \centering
        \includegraphics[width=\linewidth]{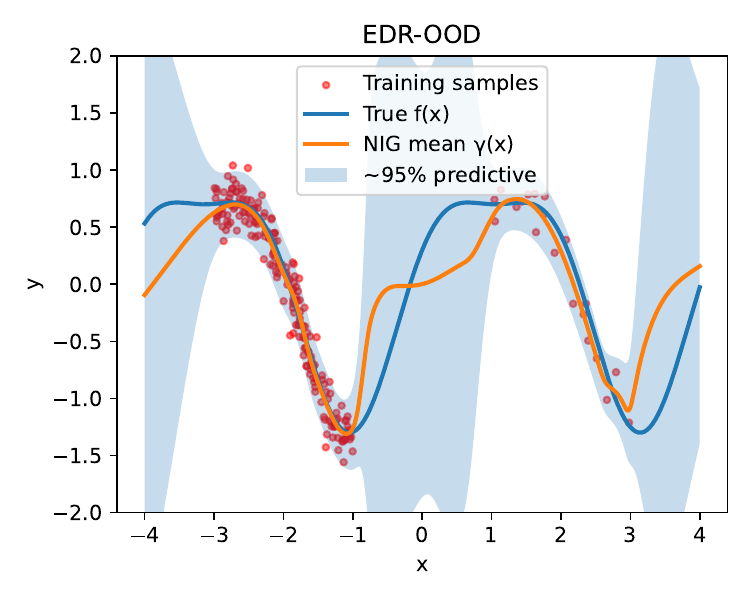}
        \label{fig:r1c3}
    \end{subfigure}
    \hfill
    \begin{subfigure}[t]{0.32\linewidth}
        \centering
        \includegraphics[width=\linewidth]{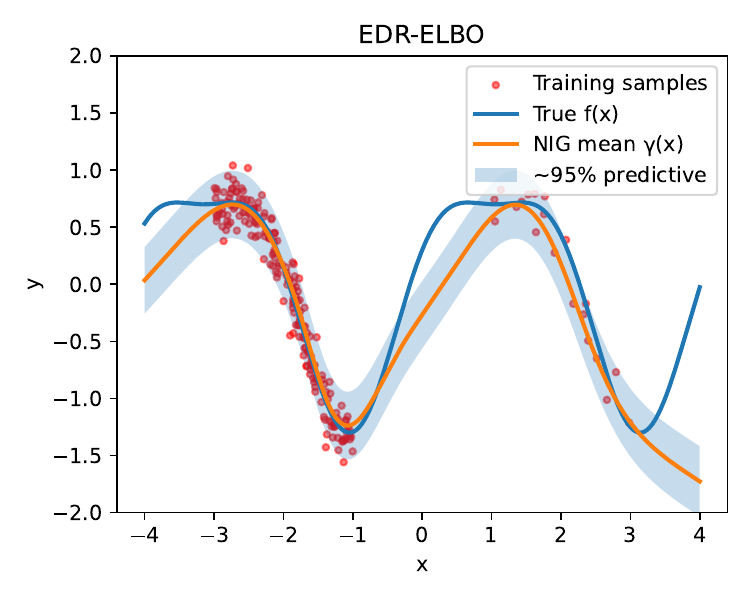}
        \label{fig:r1c2}
    \end{subfigure}
    \begin{subfigure}[t]{0.32\linewidth}
        \centering
        \includegraphics[width=\linewidth]{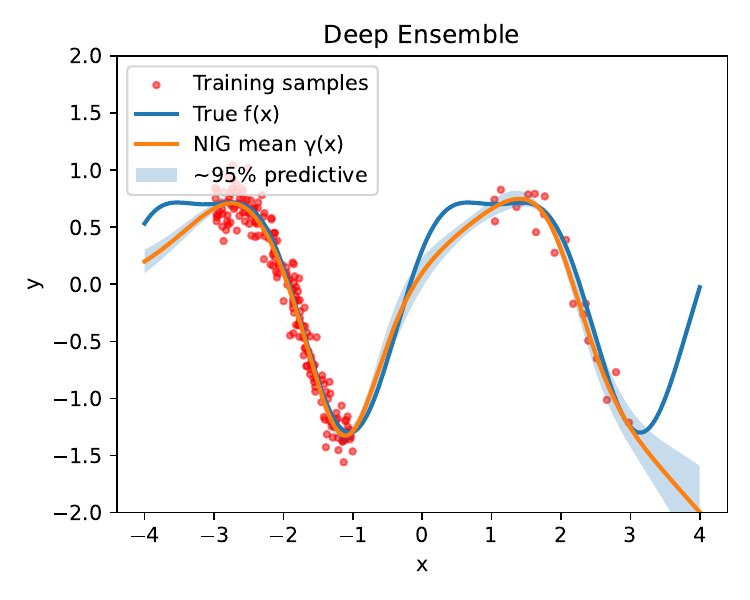}
        \label{fig:r2c3}
    \end{subfigure}
    \hfill
    \begin{subfigure}[t]{0.32\linewidth}
        \centering
        \includegraphics[width=\linewidth]{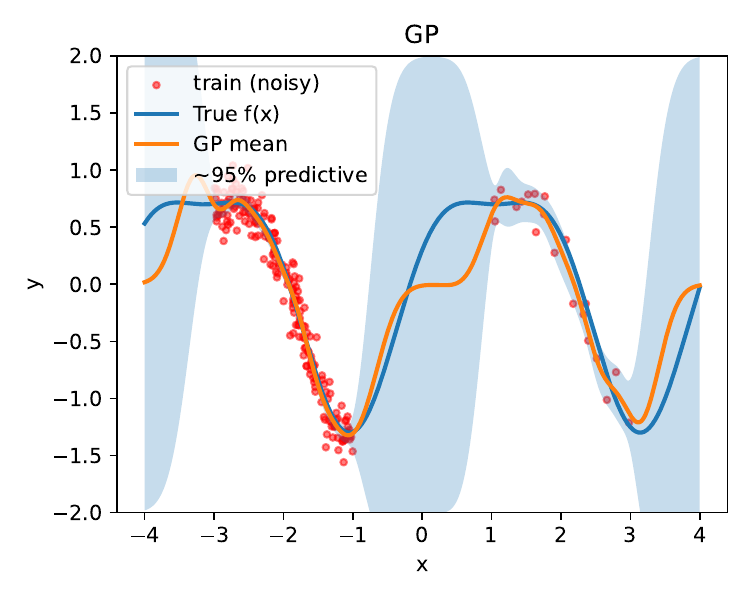}
        \label{fig:r2c1}
    \end{subfigure}
    \hfill
    \begin{subfigure}[t]{0.32\linewidth}
        \centering
        \includegraphics[width=\linewidth]{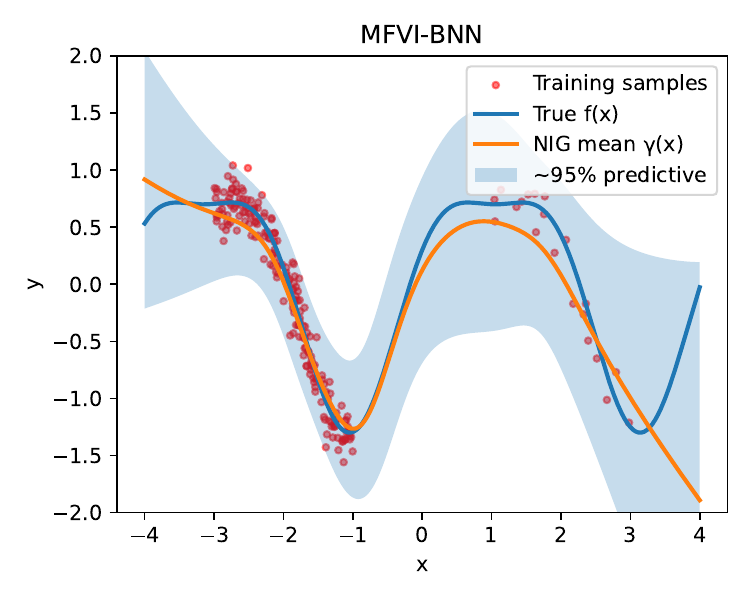}
        \label{fig:r2c2}
    \end{subfigure}
    \caption{Epistemic uncertainty estimates for CLUE, EDR with and without OOD regularization (EDR-ELBO and EDR-OOD), Deep Ensembles, GPR, and MFVI-BNN with known homoscedastic observation noise. }
    \label{fig:toyhomo}
\end{figure}

Here we study a one-dimensional regression problem with known homoscedastic noise to evaluate whether CLUE captures epistemic uncertainty supplementary to the experiment in the \emph{Main Text} Sec. ~\ref{sec:toy_heter}. Training inputs are sampled unevenly from two disjoint regions, producing dense, sparse, and unsupported parts of the input space (Fig.~\ref{fig:toyhomo}). Ideally, epistemic uncertainty should shrink in data-rich regions and increase smoothly where observational support is limited or absent.

We compare CLUE with evidential deep regression trained using the ELBO objective, with and without out-of-distribution regularization (EDR-ELBO and EDR-OOD), as well as GPR, deep ensembles, and MFVI-BNN. Experimental details are provided in Appendix~\ref{app:toyhomo}. As shown in Fig.~\ref{fig:toyhomo}, CLUE closely matches GPR: uncertainty contracts in dense regions, remains elevated in sparse regions, and grows smoothly outside the data support. In contrast, EDR-OOD reverts to the prior off-distribution but assigns nearly identical epistemic uncertainty to dense and sparse regions, reflecting the lack of cross-input evidence accumulation in standard EDL. Deep ensembles and MFVI-BNN distinguish dense from unsupported regions but produce less reliable behavior in sparsely observed regions. Overall, the results show that CLUE’s correlated latent structure restores principled epistemic uncertainty behavior absent from standard EDL. 

\subsubsection{Additional experiment results on unknown heteroscedastic noise}\label{app:toyheter}

\begin{figure}[t]
    \begin{subfigure}[t]{0.24\linewidth}
        \centering
        \includegraphics[width=\linewidth]{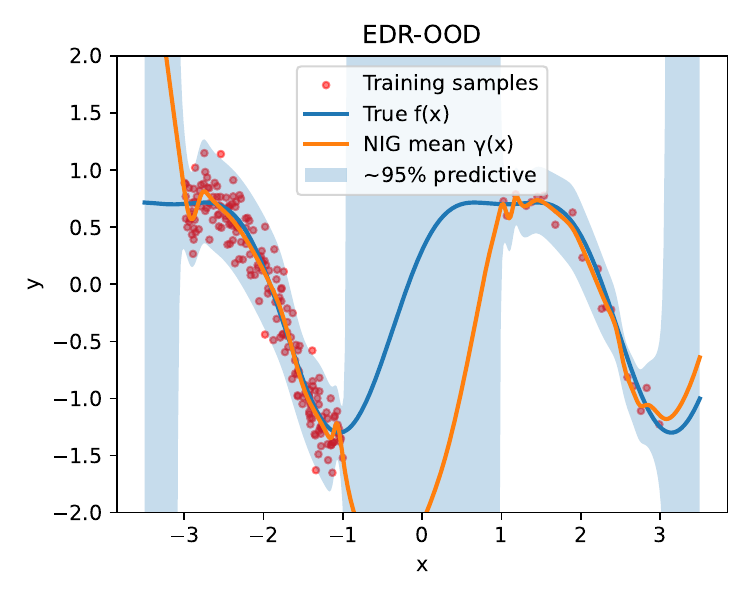}
        \label{fig:r1c3}
        \caption{}
    \end{subfigure}
    \hfill
    \begin{subfigure}[t]{0.24\linewidth}
        \centering
        \includegraphics[width=\linewidth]{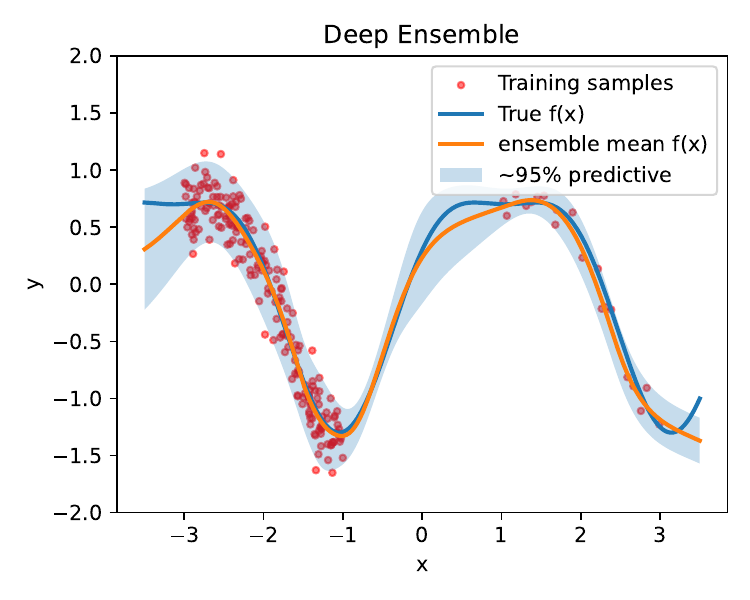}
        \label{fig:r1c1}
        \caption{}
    \end{subfigure}
    \hfill
    \begin{subfigure}[t]{0.24\textwidth}
        \centering
        \includegraphics[width=\linewidth]{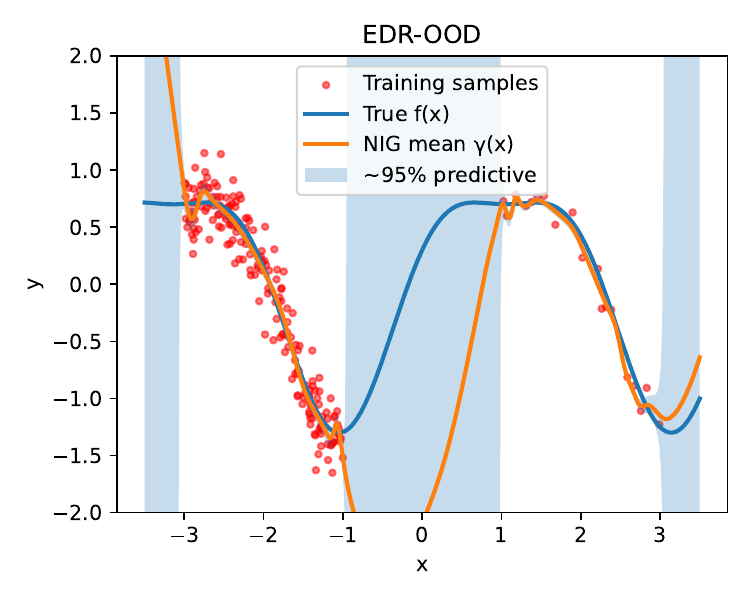}
        \label{fig:r2c1}
        \caption{}
    \end{subfigure}
    \hfill
    \begin{subfigure}[t]{0.24\textwidth}
        \centering
        \includegraphics[width=\linewidth]{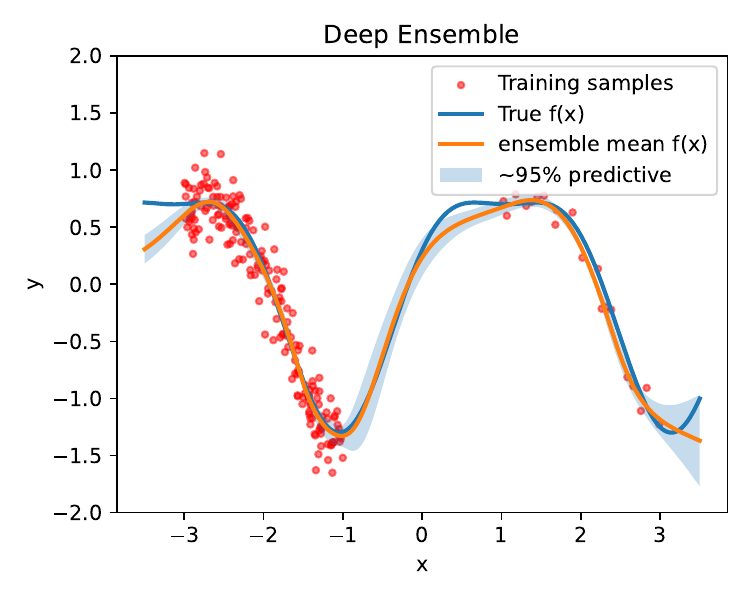}
        \label{fig:r1c2}
        \caption{}
    \end{subfigure}
    \hfill
    \caption{Uncertainty estimates under unknown heteroscedastic observation noise.
    (a,b) Aleatoric uncertainty estimates from EDR with OOD regularization
    (EDR-OOD) and a Deep Ensemble, respectively. (c,d) Corresponding epistemic
    uncertainty estimates from EDR-OOD and the Deep Ensemble, respectively.}
    \label{fig:toyheter-app}
\end{figure}

We include additional results for EDR-OOD and deep ensembles in
Figure~\ref{fig:toyheter-app}. These baselines complement the main-text
comparison by illustrating how alternative uncertainty estimation strategies
behave under input-dependent observation noise.

For aleatoric uncertainty, deep ensembles produce well-aligned predictive
intervals that distinguish the different noise levels across the input space and
achieve approximately calibrated coverage of the training data. EDR-OOD, however,
behaves similarly to EDR-ELBO: it substantially overestimates observation noise,
with predictive intervals covering nearly all training samples. This again
reflects the lack of cross-input dependency in the latent structure. Without a
mechanism for sharing noise-related information across nearby inputs, the
estimated aleatoric uncertainty remains close to its prior level unless repeated
observations are available at the same input location. As discussed in
Appendix~\ref{app:edlbehavior}, EDL-style aleatoric uncertainty can become
asymptotically calibrated under repeated observations at identical inputs, but
this is substantially less data-efficient than the correlated latent mechanism
used by CLUE.

For epistemic uncertainty, EDR-OOD enforces prior-like behavior outside the
training support, but it still fails to reliably differentiate dense and sparse
regions within the support. This limitation is caused by the independent latent
structure: epistemic uncertainty can be reduced at observed training inputs, but
the reduction does not propagate to nearby locations. Deep ensembles correctly
identify dense regions and unsupported regions of the input space, but tend to
underestimate epistemic uncertainty in intermediate regions. These additional
baselines further support the main conclusion: correlated latent dependency is
crucial for propagating epistemic information across the input space, and this
benefit persists even when aleatoric uncertainty is heteroscedastic.

\subsubsection{On the hyperparameter choice}

\begin{figure}[t]
    \begin{subfigure}[t]{0.32\linewidth}
        \centering
        \includegraphics[width=\linewidth]{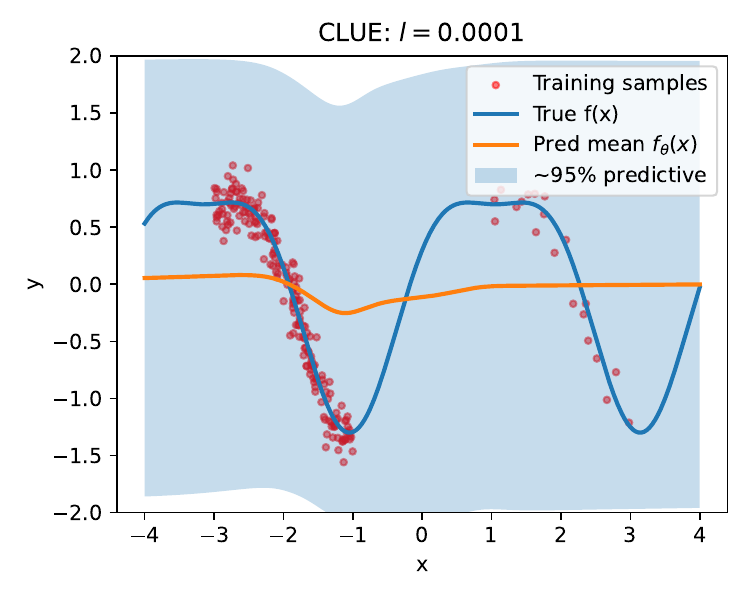}
        \caption{}
    \end{subfigure}
    \hfill
    \begin{subfigure}[t]{0.32\linewidth}
        \centering
        \includegraphics[width=\linewidth]{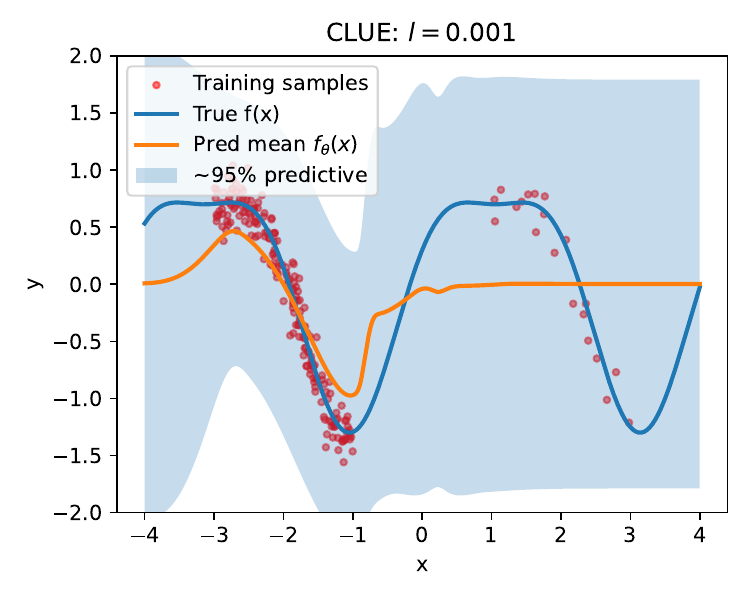}
        \caption{}
    \end{subfigure}
    \hfill
    \begin{subfigure}[t]{0.32\textwidth}
        \centering
        \includegraphics[width=\linewidth]{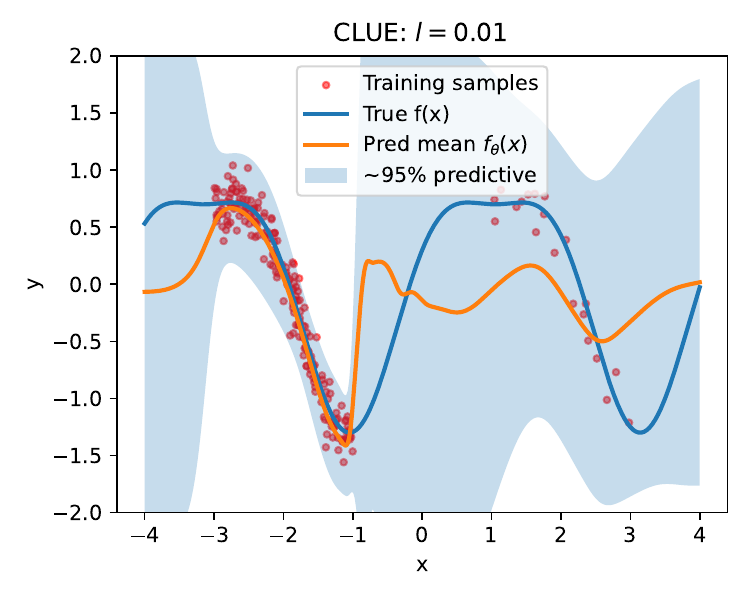}
        \caption{}
    \end{subfigure}
    \hfill
\makebox[\textwidth][c]{
    \begin{subfigure}[t]{0.32\textwidth}
        \centering
        \includegraphics[width=\linewidth]{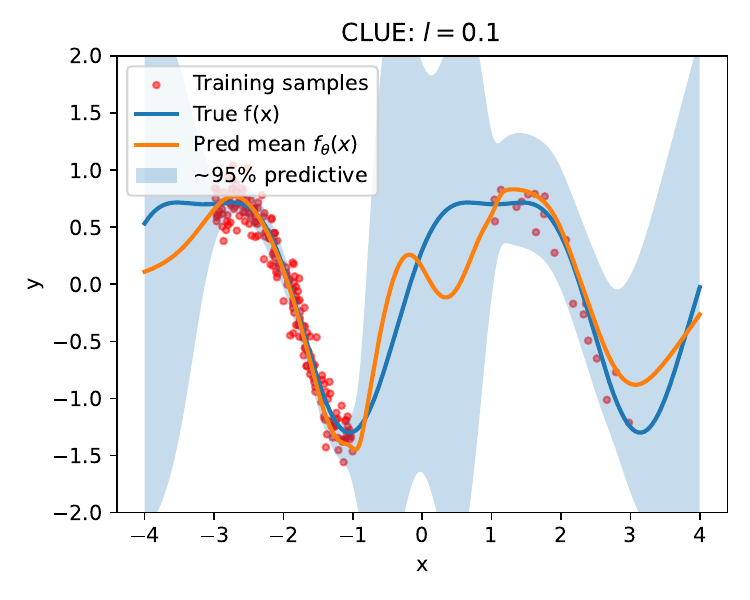}
        \caption{}
    \end{subfigure}
    % \hfill
    \hspace{2mm}
    \begin{subfigure}[t]{0.32\textwidth}
        \centering
        \includegraphics[width=\linewidth]{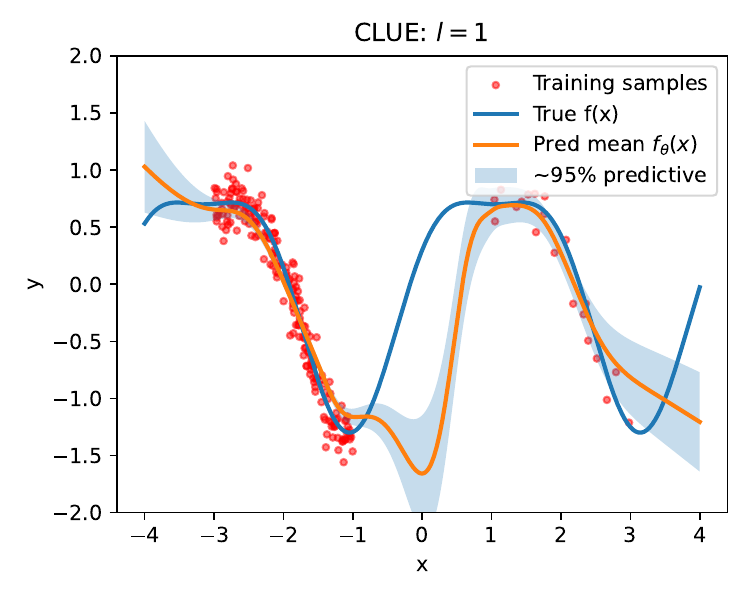}
        \caption{}
    \end{subfigure}}
    \hfill
    \caption{Epistemic uncertainty predicted by CLUE with different RBF kernel lengthscale $\ell$. }
    \label{fig:kernel-lengthscale}
\end{figure}

\paragraph{Sensitivity to kernel lengthscale.}
Figure~\ref{fig:kernel-lengthscale} illustrates the effect of the RBF kernel lengthscale
$\ell$ on CLUE in the one-dimensional regression setting. When $\ell$ is extremely small
(e.g., $\ell=10^{-4}$), the kernel is close to a white-noise kernel: observations provide
little information to nearby query locations, the predictive mean remains close to the
prior mean over much of the domain, and epistemic uncertainty remains large. This behavior
is consistent with the independent-latent interpretation of standard EDL.

As $\ell$ increases to an intermediate range, information propagates locally across nearby
inputs. In this regime, CLUE exhibits the desired Bayesian-like behavior: uncertainty
contracts around regions supported by observations while remaining elevated in sparse or
unsupported regions. This demonstrates that the correlated latent prior can convert local
evidence into smooth marginal uncertainty contraction.

However, when $\ell$ becomes too large, evidence propagates too broadly across the input
space. The model may oversmooth the predictive mean and reduce uncertainty in regions that
are only weakly supported by data. Thus, overly long lengthscales can lead to evidence
leakage across semantically unrelated regions and potentially overconfident predictions.
This ablation highlights that the kernel is not merely an implementation detail: it encodes
the inductive bias governing how evidence should propagate across inputs. In practice,
kernel hyperparameters should therefore be selected or validated using calibration metrics
or held-out likelihood, and sensitivity to $\ell$ should be checked when CLUE is applied to
new domains.

\begin{figure}[t]
    \begin{subfigure}[t]{0.24\linewidth}
        \centering
        \includegraphics[width=\linewidth]{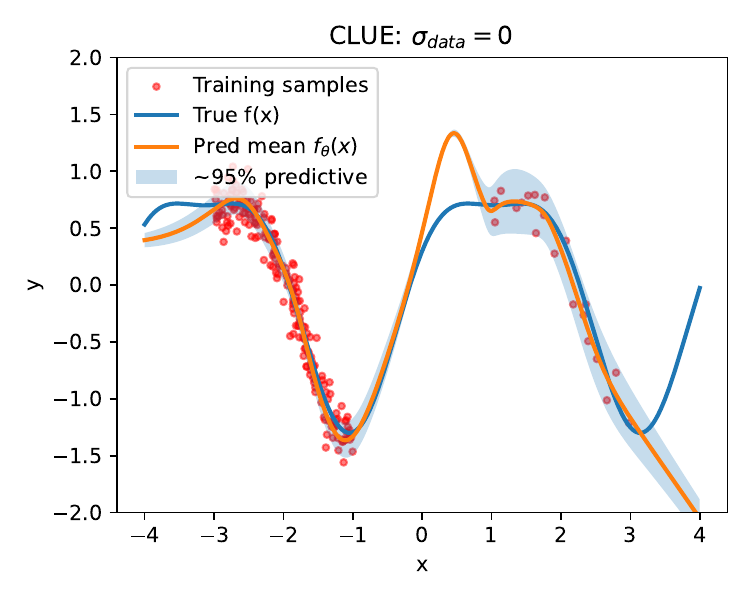}
        \caption{}
    \end{subfigure}
    \hfill
    \begin{subfigure}[t]{0.24\linewidth}
        \centering
        \includegraphics[width=\linewidth]{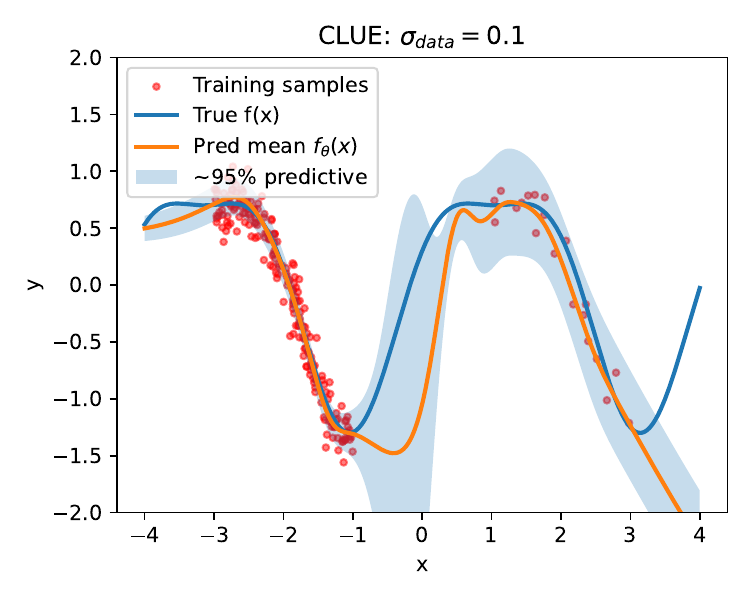}
        \caption{}
    \end{subfigure}
    \hfill
    \begin{subfigure}[t]{0.24\textwidth}
        \centering
        \includegraphics[width=\linewidth]{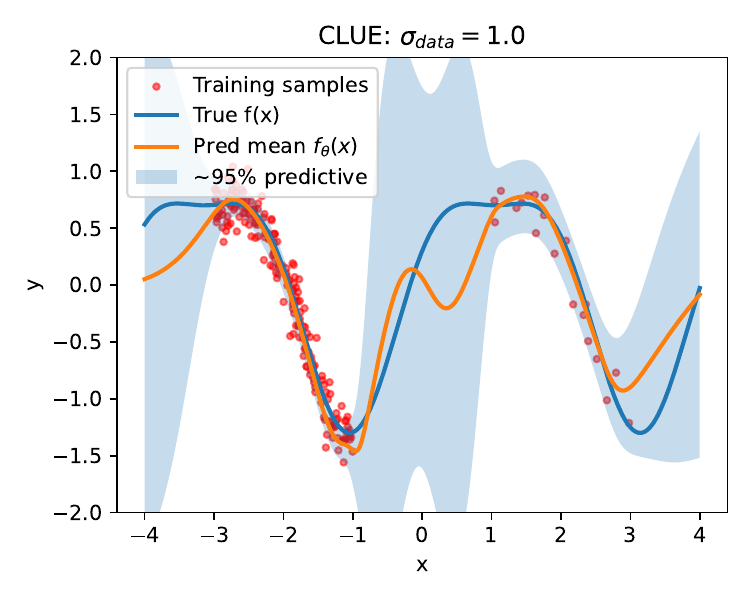}
        \caption{}
    \end{subfigure}
    \hfill
    \begin{subfigure}[t]{0.24\textwidth}
        \centering
        \includegraphics[width=\linewidth]{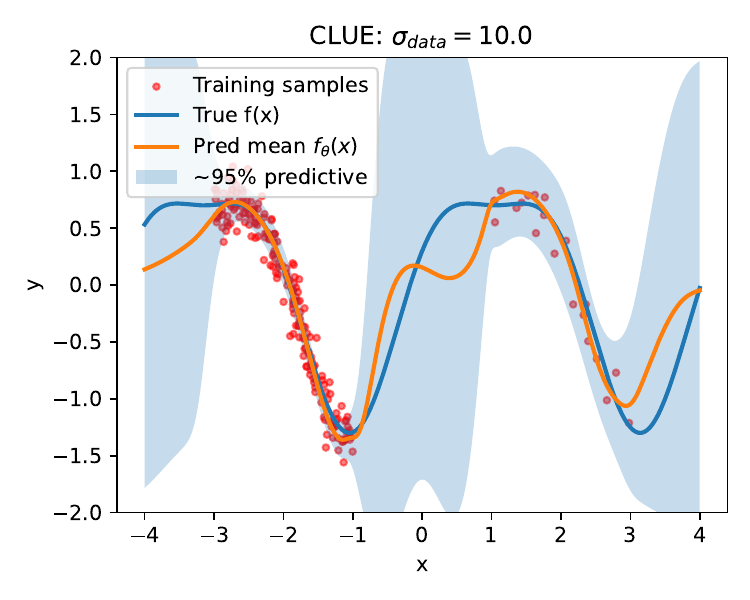}
        \caption{}
    \end{subfigure}
    \hfill
    \caption{Epistemic uncertainty predicted by CLUE with different query smoothing scale $\sigma_{\mathrm{data}}$. }
    \label{fig:smoothing-lengthscale}
\end{figure}

\paragraph{Sensitivity to query smoothing scale.}
We also study the effect of the query smoothing scale $\sigma_{\mathrm{data}}$ used in
the Gaussian-smoothed empirical query distribution. This parameter determines where the
amortized inference network is trained to approximate query-wise posterior marginals. Figure~\ref{fig:smoothing-lengthscale} illustrates the effect of query smoothing scale $\sigma_{\mathrm{data}}$ on CLUE in the one-dimensional regression setting. When
$\sigma_{\mathrm{data}}=0$, query points coincide only with observed inputs. In this case,
CLUE fits the observed regions but receives little training signal in gaps between data
clusters or outside the empirical support. As a result, the predictive mean and uncertainty
can behave unreliably in off-support regions.

A small positive value of $\sigma_{\mathrm{data}}$ provides local training signal around
the data manifold. In the one-dimensional example, this yields smoother behavior near the
observed regions and more meaningful uncertainty in neighboring unsupported regions. This
setting best matches the intended use of the smoothed query distribution: it encourages
the amortized posterior to generalize locally around the observed support without forcing
strong constraints far away from the data.

When $\sigma_{\mathrm{data}}$ is too large, query points are sampled broadly across the
input domain, including many regions with weak or no observational support. This can make
the learned posterior overly conservative or unstable, producing excessively wide
predictive intervals and weakening the distinction between supported and unsupported
regions. Thus, $\sigma_{\mathrm{data}}$ introduces a bias--coverage tradeoff: small values
focus the approximation near the empirical support, while large values regularize behavior
over a broader region but may degrade local calibration.

These results highlight that the smoothed query distribution is an important part of the
amortized inference procedure. In practice, $\sigma_{\mathrm{data}}$ should be selected
using validation likelihood, calibration metrics, or domain knowledge about the scale on
which local generalization is desired.

\subsubsection{Comparison to exact GP}\label{app:kernel_sensitivity}

\begin{figure*}[t]
    \centering

    \begin{subfigure}{0.31\textwidth}
        \centering
        \includegraphics[width=\linewidth]{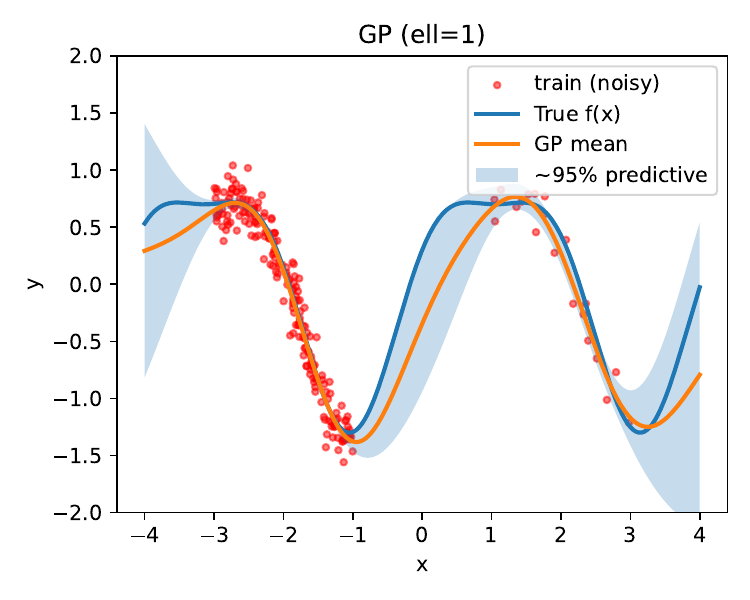}
        \caption{GP, $\ell=1$}
    \end{subfigure}
    \hfill
    \begin{subfigure}{0.31\textwidth}
        \centering
        \includegraphics[width=\linewidth]{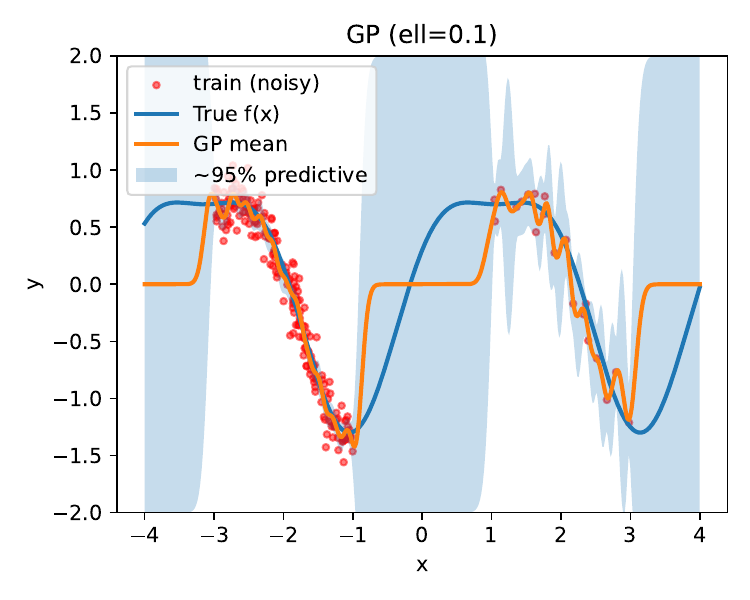}
        \caption{GP, $\ell=0.1$}
    \end{subfigure}
    \hfill
    \begin{subfigure}{0.31\textwidth}
        \centering
        \includegraphics[width=\linewidth]{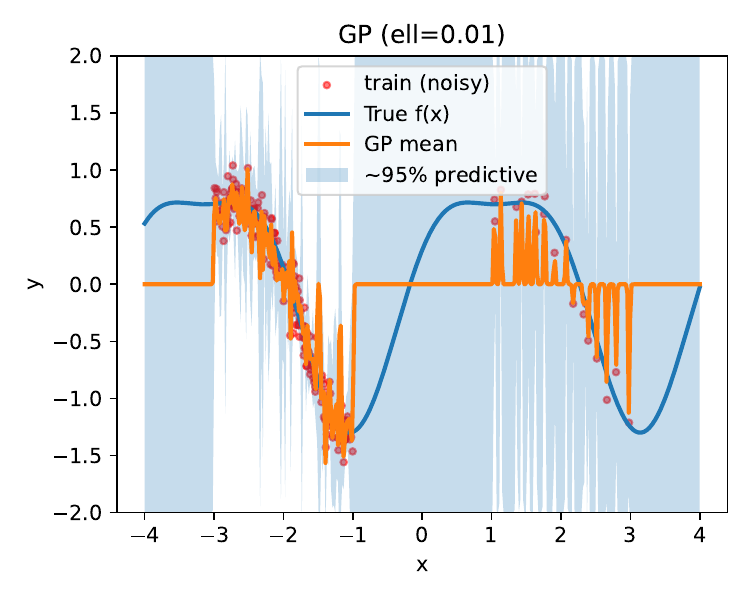}
        \caption{GP, $\ell=0.01$}
    \end{subfigure}

    \begin{subfigure}{0.31\textwidth}
        \centering
        \includegraphics[width=\linewidth]{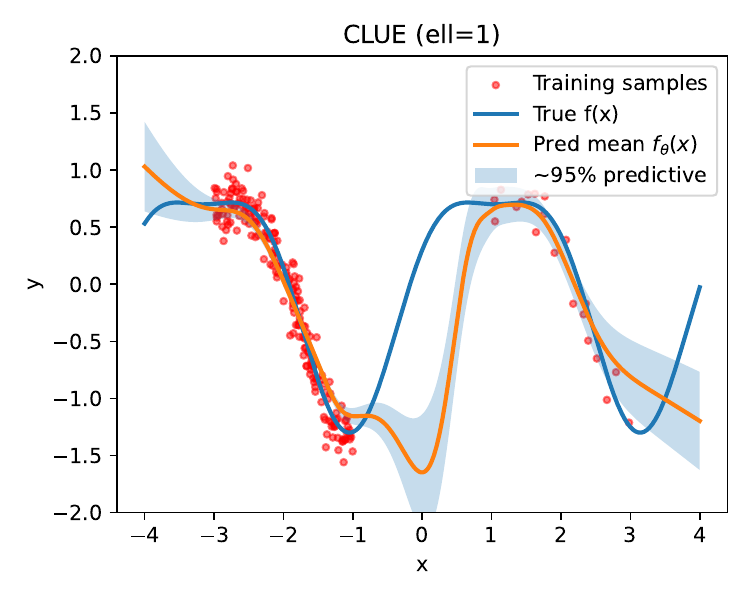}
        \caption{CLUE, $\ell=1$}
    \end{subfigure}
    \hfill
    \begin{subfigure}{0.31\textwidth}
        \centering
        \includegraphics[width=\linewidth]{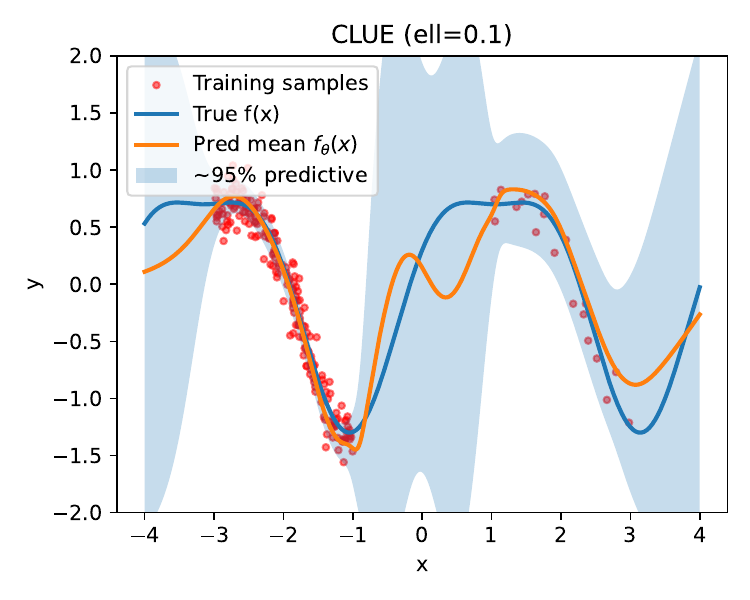}
        \caption{CLUE, $\ell=0.1$}
    \end{subfigure}
    \hfill
    \begin{subfigure}{0.31\textwidth}
        \centering
        \includegraphics[width=\linewidth]{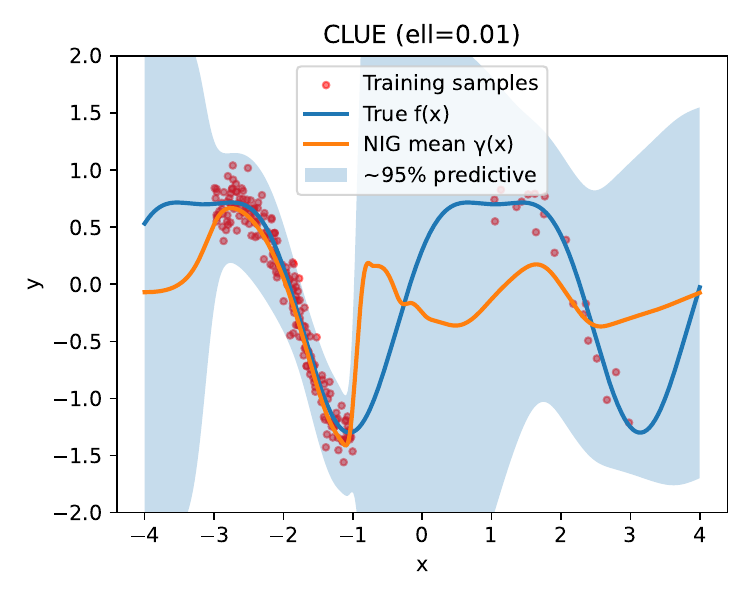}
        \caption{CLUE, $\ell=0.01$}
    \end{subfigure}

    \caption{
    Epistemic uncertainty predicted by exact GP and CLUE with different RBF kernel lengthscale $\ell$. 
    Top row: exact GP posterior. Bottom row: CLUE using the same RBF kernel.
    }
    \label{fig:kernel_sensitivity}
\end{figure*}

\paragraph{1-D toy example. }We compare CLUE with exact GP regression using the same RBF kernel and vary the lengthscale \(\ell\). Figure~\ref{fig:kernel_sensitivity} shows CLUE and the exact GP posterior are not quantitatively identical: The posterior mean and uncertainty bands can differ, especially when the kernel lengthscale becomes very small due to the smoothness constraint of amortized network. 

Nevertheless, the qualitative behavior is similar under moderate lengthscales: uncertainty contracts near observed data and increases in regions with limited data support. This indicates that the correlated-latent construction enables CLUE to recover the main qualitative effect that is absent in independent-latent evidential learning, namely cross-input propagation of evidence. These results illustrate both the benefit and limitation of CLUE. A suitable kernel allows CLUE to exhibit GP-like uncertainty contraction while preserving single-pass test-time prediction. However, CLUE should not be viewed as an exact replacement for GP inference: its uncertainty estimates depend on the kernel hyperparameters and on the quality of the amortized approximation. The purpose of CLUE is therefore not to reproduce the GP posterior exactly, but to provide an efficient single-pass approximation that restores qualitatively Bayesian-style uncertainty propagation to evidential learning.

\paragraph{Multidimensional synthetic data. } To further compare the behavior of CLUE and exact GP in multidimensional settings, we conduct additional experiments with input dimensions $d = 2$ and $d = 5$ under matched experimental conditions.

We sampled a
latent function from a zero-mean RBF GP with $\ell = 0.5$
for $d = 2$ and $\ell = 0.8$ for $d = 5$, and generated
observations by adding noise $\sigma_{\mathrm{obs}} = 0.15$
to this sampled function. We sample the training inputs uniformly from two disjoint, equal-volume regions.
The dense region is
$[-2.5,-0.5] \times [-1,1]^{d-1}$,
while the sparse region is
$[0.5,2.5] \times [-1,1]^{d-1}$.
We sample four times as many observations from the dense
region: 96 versus 24 inputs in $d = 2$, and 120 versus
30 inputs in $d = 5$. 

We compare four different methods:
(i) exact GP regression;
(ii) the analytic, unamortized factorized-message posterior,
which isolates CLUE's likelihood-factorization error;
(iii) CLUE, which additionally includes neural approximation;
and (iv) an independent-latent/white-noise ablation with the
same amortized network architecture but no cross-input
latent correlation which resembles EDL.

The same kernel parameters are shared by the data-generating
GP, exact GP regression, the analytic factorized-message
posterior, and CLUE. All methods are evaluated under the
same known homoscedastic Gaussian likelihood, with
observation-noise standard deviation fixed to
$\sigma_{\mathrm{obs}} = 0.15$.
All compared methods are trained on the same sampled
inputs and noisy observations.

We evaluate recovery of exact-GP behavior by two metrics:
Spearman correlation of epistemic variance, measuring
agreement in uncertainty ranking, and epistemic-variance
MAE, measuring agreement in uncertainty magnitude.
The results are summarized below.

\begin{table}[htbp]
\centering
\caption{Comparison of CLUE, unamortized
factorized-message posterior and independent latent
(EDL) to exact GP. We repeat each experiment using 10 independently sampled training datasets and report the results as the mean $\pm$ standard deviation across the 10 trials.}
\label{tab:multidimensional_gp}
\small
\begin{tabular}{@{}llcc@{}}
\toprule
\textbf{Dim.} &
\textbf{Method} &
\textbf{Variance rank corr.} ($\uparrow$) &
\textbf{Variance MAE} ($\downarrow$) \\
\midrule
2D & CLUE
& $0.904 \pm 0.006$
& $0.0619 \pm 0.0025$ \\

2D & Composite, unamortized
& $0.997 \pm 0.0001$
& $0.0216 \pm 0.0005$ \\

2D & Independent latent (EDL)
& $-0.401 \pm 0.114$
& $0.5974 \pm 0.0049$ \\

\midrule
5D & CLUE
& $0.908 \pm 0.005$
& $0.0520 \pm 0.0010$ \\

5D & Composite, unamortized
& $0.996 \pm 0.0002$
& $0.0251 \pm 0.0005$ \\

5D & Independent latent (EDL)
& $-0.537 \pm 0.068$
& $0.5966 \pm 0.0034$ \\
\bottomrule
\end{tabular}
\end{table}

Based on the experimental results, we have three main
observations:

\begin{enumerate}

\item \textbf{CLUE reliably recovers GP-like epistemic
uncertainty in multiple dimensions.}
Its variance-rank correlation with exact GP regression
is approximately $0.90$ in both 2D and 5D, showing
that the expected contraction behavior by CLUE is
not limited to the original 1D setting.

\item \textbf{Cross-input latent correlation is essential.}
The independent-latent ablation exhibits negative
variance correlations and substantially larger variance
and marginal-posterior errors, whereas the analytic
composite posterior closely matches the GP uncertainty
structure.

\item \textbf{The amortization approximation also slightly
contributes to the discrepancy.}
The unamortized composite posterior achieves variance
correlations above $0.996$, while CLUE retains most
of this behavior with single-pass neural inference.

\end{enumerate}

The negative correlations of the original independent-latent
ablation are possibly due to missing Gaussian-perturbation
on query input: unlike CLUE, it is trained only at observed
inputs, leaving off-training predictions weakly constrained.
A controlled variant that trains $50\%$ perturbed queries
toward the white-noise prior raises the variance-rank
correlation from $-0.401$ to $0.807$ in 2D and from
$-0.537$ to $0.811$ in 5D. CLUE remains higher at
$0.904$ and $0.908$, indicating an additional benefit
from kernel-mediated evidence propagation.

% Together, these results support our central claim that
% CLUE restores GP-like query-marginal uncertainty
% propagation and contraction beyond one-dimensional
% toy examples, while preserving single-pass test time
% efficiency.

\subsection{UCI regression}\label{app:uci}
\subsubsection{Experiment setup}
\paragraph{Datasets and splits.}
We evaluate probabilistic regression on five UCI benchmark datasets: Concrete,
Boston Housing, Yacht Hydrodynamics, Energy Efficiency, and Airfoil.
All methods use official UCI split 0 from the \texttt{uci-datasets} package and
are repeated over three random seeds, $0$, $1$, and $2$. Inputs and targets are
standardized using only the training data. Test inputs are transformed with the
training feature scaler, and point-prediction metrics are computed after inverse
transforming predictions back to the original target scale. Table~\ref{tab:uci_dataset_stats} summarizes
the data used in the experiments.

\begin{table}[t]
  \centering
  \caption{Statistics of train/test split of UCI regression datasets. }
  \label{tab:uci_dataset_stats}
  \small
  \begin{tabular}{lrrrr}
    \toprule
    Dataset & Total & Train & Test & Input dim \\ 
    \midrule

    Concrete & 1,030 & 927 & 103 & 8 \\

    Housing & 506 & 456 & 50 & 13 \\

    Yacht & 308 & 278 & 30 & 6 \\

    Energy & 768 & 692 & 76 & 8 \\

    Airfoil & 1,503 & 1,353 & 150 & 5 \\

    \bottomrule
  \end{tabular}
\end{table}

\paragraph{Model architectures.}
All methods use a fully connected multilayer perceptron with two hidden layers of
width $512$ and ReLU activations. This architecture is shared across CLUE,
EDR, EDR-ELBO, MFVI-BNN, and deep ensembles, with
method-specific output heads or uncertainty parameterizations where applicable.

\paragraph{Training details.}
Models are trained with the Adam optimizer using learning rate $10^{-3}$, batch
size $256$, and a maximum of $5000$ epochs. Fixed-epoch methods are trained for
the full $5000$ epochs. For EDR and EDR-ELBO, the main results use validation
RMSE early stopping because fixed-epoch training is unstable for several datasets. The fixed-epoch counterparts are reported in Table~\ref{tab:uci_der_earlystop_appendix} for completeness.
In these runs, $10\%$ of the official training split is held out as a validation
set using the training seed, with patience $50$, validation checks every epoch,
and minimum improvement $0$.

CLUE uses an RBF correlation model with length-scale
$\ell=0.01$, latent prior mean and variance $0/1$, fixed observation noise
standard deviation $0.15$, and KL weight $0.01$. CLUE-H uses
separate RBF length-scales $\ell_\mu=0.01$ and $\ell_{\log\sigma}=10$, Monte Carlo likelihood samples $J = 512$ and $L = 1$, latent and log-noise prior mean and variance
$0/1$, and KL weight $0.01$. DER uses a Normal-Inverse-Gamma head with the
evidential regularizer and KL weight $0.01$ while EDR-ELBO uses the same head
with an ELBO-style objective and KL weight $0.01$. MFVI-BNN uses standard Gaussian prior, KL weights 0.01 and $20$ stochastic test-time forward passes. Deep ensembles
consist of $5$ independently initialized Gaussian MLPs.

\begin{table}[t]
  \centering
  \caption{EDR and EDR-ELBO under fixed 5000-epoch training versus the early-stopped protocol used in the main tables.}
  \label{tab:uci_der_earlystop_appendix}
  \scriptsize
  \setlength{\tabcolsep}{2pt}
  \resizebox{\linewidth}{!}{%
  \begin{tabular}{llrrrrrr}
    \toprule
    Dataset & Method & RMSE fixed & RMSE early & NLL fixed & NLL early & ECE fixed & ECE early \\
    \midrule
    Concrete & EDR & 3.696 $\pm$ 0.056 & 4.404 $\pm$ 0.346 & 12.459 $\pm$ 0.524 & 0.794 $\pm$ 0.117 & 0.180 $\pm$ 0.004 & 0.109 $\pm$ 0.017 \\
    Concrete & EDR-ELBO & 6.907 $\pm$ 1.501 & 4.576 $\pm$ 0.294 & 10684.936 $\pm$ 8444.420 & 31.458 $\pm$ 15.173 & 0.419 $\pm$ 0.057 & 0.172 $\pm$ 0.021 \\
    Housing & EDR & 2.243 $\pm$ 0.028 & 2.376 $\pm$ 0.105 & 10.701 $\pm$ 1.238 & 1.564 $\pm$ 0.477 & 0.211 $\pm$ 0.004 & 0.176 $\pm$ 0.017 \\
    Housing & EDR-ELBO & 4.067 $\pm$ 0.627 & 2.386 $\pm$ 0.078 & 10331.226 $\pm$ 3152.092 & 8.798 $\pm$ 7.586 & 0.433 $\pm$ 0.024 & 0.149 $\pm$ 0.013 \\
    Yacht & EDR & 0.494 $\pm$ 0.009 & 0.498 $\pm$ 0.023 & 3.227 $\pm$ 1.417 & -0.529 $\pm$ 0.173 & 0.193 $\pm$ 0.061 & 0.117 $\pm$ 0.037 \\
    Yacht & EDR-ELBO & 0.891 $\pm$ 0.033 & 0.504 $\pm$ 0.015 & 10567.047 $\pm$ 1290.854 & -0.401 $\pm$ 0.092 & 0.489 $\pm$ 0.011 & 0.144 $\pm$ 0.004 \\
    Energy & EDR & 0.342 $\pm$ 0.028 & 0.438 $\pm$ 0.008 & 0.962 $\pm$ 0.429 & -1.659 $\pm$ 0.094 & 0.145 $\pm$ 0.015 & 0.073 $\pm$ 0.016 \\
    Energy & EDR-ELBO & 3.083 $\pm$ 0.269 & 0.707 $\pm$ 0.082 & 8072.976 $\pm$ 1315.806 & 5.807 $\pm$ 1.769 & 0.500 $\pm$ 0.000 & 0.180 $\pm$ 0.021 \\
    Airfoil & EDR & 1.167 $\pm$ 0.041 & 1.475 $\pm$ 0.044 & 7.464 $\pm$ 0.560 & 0.258 $\pm$ 0.232 & 0.151 $\pm$ 0.008 & 0.102 $\pm$ 0.006 \\
    Airfoil & EDR-ELBO & 28.312 $\pm$ 26.092 & 2.803 $\pm$ 0.054 & 180.689 $\pm$ 96.748 & 1.589 $\pm$ 0.562 & 0.329 $\pm$ 0.021 & 0.112 $\pm$ 0.009 \\
    \bottomrule
  \end{tabular}
  }
\end{table}

\paragraph{Baselines and evaluation.}
We compare CLUE, CLUE-H, EDR, EDR-ELBO, Bayes-by-backprop(MFVI-BNN), and deep ensembles. The main tables report
mean $\pm$ standard error over three seeds. Performance is evaluated using RMSE,
MAE, negative log-likelihood (NLL), continuous ranked probability score (CRPS),
and calibration error (ECE). RMSE, MAE are reported on the original
target scale, while NLL and ECE are computed in standardized target space.
Gaussian predictive methods use closed-form Gaussian CRPS and calibration CDF
values, whereas DER and EDR-ELBO use the Student-$t$ predictive distribution.

\paragraph{Timing protocol.}
Prediction latency is measured separately from metric computation to avoid
penalizing methods whose evaluation metrics require additional sampling. Timing
uses seed $0,1,2$ and measures predictive-output generation with $10$ warmup
passes and $50$ timed repeats. Reported entries are mean prediction-only
latencies in milliseconds. MFVI-BNN and ensembles still incur the cost of their
$20$ stochastic forward passes and $5$ model members, respectively. The
test time is measured on an NVIDIA A100 GPU.

\subsubsection{Empirical evaluation with kernel hyperparameter selected using validation data}\label{app:val-based-results}
\revise{
For the results in Table~\ref{tab:uci-main}, we use fixed kernel hyperparameters across all variants of CLUE and CLUE-H. As a complement, Table~\ref{tab:uci-kernel-validation-combined}  in this section reports the results obtained by selecting kernel hyperparameters using a validation set.
The results by CLUE are comparable to those obtained using fixed hyperparameters with similar prediction and UQ performances, 
%CLUE achieves performance comparable to that obtained with fixed hyperparameters, 
suggesting relatively low sensitivity of CLUE to kernel hyperparameter selection. In contrast, CLUE-H exhibits greater sensitivity to the search space, potentially due to the additional flexibility introduced by heteroscedastic noise modeling. In particular, allowing $\ell_{\log\sigma}\in\{1,10,100\}$ leads to substantial performance degradation on \texttt{Yacht} and \texttt{Energy}, especially in terms of NLL, suggesting possible overfitting of the learned noise function. Restricting the search space to $\ell_{\log\sigma}\in\{10,100\}$ substantially mitigates this issue, improving both RMSE and NLL on these datasets while leaving performance on the remaining datasets unchanged. }

\subsubsection{Alternative parameterization of heteroscedastic regression}
\label{app:alter-heter}
\revise{
We further investigate an alternative parameterization of
heteroscedastic regression following
\citet{immer2023effective}, denoted also as CLUE-H here.
The corresponding results are reported in
Table~\ref{tab:uci-alternative}.}

\revise{Despite requiring only a single forward pass, CLUE-H achieves the lowest negative log-likelihood (NLL) on three out of five datasets (\texttt{Concrete}, \texttt{Housing}, and \texttt{Yacht}), substantially outperforming MFVI-BNN and deep ensembles on these benchmarks. These results demonstrate that competitive predictive likelihood can be achieved without relying on computationally expensive ensemble-based inference. However, CLUE-H exhibits higher RMSE across all datasets and achieves the lowest expected calibration error (ECE) only on \texttt{Yacht} with this implementation, indicating a trade-off between predictive likelihood, point-prediction accuracy, and calibration.}

\begin{table}[t]
\centering
\caption{UCI regression results with kernel hyperparameters selected using the validation set (mean $\pm$ sample standard deviation over three seeds). For CLUE, $\ell\in\{0.001,0.01,0.1\}$; for CLUE-H, $\ell_\mu\in\{0.001,0.01,0.1\}$ and $\ell_{\log\sigma}\in\{1,10,100\}$ (Full) or $\{10,100\}$ (Restricted). \textbf{Bold} values indicate the best results among the compared methods (ties included).}
\label{tab:uci-kernel-validation-combined}
\scriptsize
\setlength{\tabcolsep}{4pt}
\renewcommand{\arraystretch}{1.1}
% \resizebox{\linewidth}{!}{%
\begin{tabular}{l c | c c}
\toprule
& \multicolumn{3}{c}{\textbf{RMSE}} \\
\cmidrule(lr){2-4}
Dataset & CLUE & \shortstack{CLUE-H (Full)} & \shortstack{CLUE-H (Restricted)} \\
\midrule
Concrete & $4.093\pm 0.383$ & $\boldsymbol{3.882\pm 0.132}$ & $\boldsymbol{3.882\pm 0.132}$ \\
Housing & $\boldsymbol{2.317\pm 0.061}$ & $2.351\pm 0.044$ & $2.351\pm 0.044$ \\
Yacht & $0.499\pm 0.005$ & $0.495\pm 0.026$ & $\boldsymbol{0.468\pm 0.008}$ \\
Energy & $\boldsymbol{0.354\pm 0.019}$ & $1.957\pm 0.216$ & $0.441\pm 0.037$ \\
Airfoil & $\boldsymbol{1.116\pm 0.064}$ & $1.134\pm 0.046$ & $1.134\pm 0.046$ \\
\midrule
& \multicolumn{3}{c}{\textbf{NLL}} \\
\cmidrule(lr){2-4}
Dataset & CLUE & \shortstack{CLUE-H (Full)} & \shortstack{CLUE-H (Restricted)} \\
\midrule
Concrete & $0.339\pm 0.242$ & $\boldsymbol{-0.011\pm 0.023}$ & $\boldsymbol{-0.011\pm 0.023}$ \\
Housing & $0.363\pm 0.075$ & $\boldsymbol{0.129\pm 0.012}$ & $\boldsymbol{0.129\pm 0.012}$ \\
Yacht & $\boldsymbol{0.652\pm 0.035}$ & $22.296\pm 10.351$ & $0.904\pm 0.103$ \\
Energy & $\boldsymbol{-0.945\pm 0.004}$ & $15.065\pm 2.187$ & $-0.753\pm 0.025$ \\
Airfoil & $\boldsymbol{-0.399\pm 0.067}$ & $-0.187\pm 0.035$ & $-0.187\pm 0.035$ \\
\midrule
& \multicolumn{3}{c}{\textbf{ECE}} \\
\cmidrule(lr){2-4}
Dataset & CLUE & \shortstack{CLUE-H (Full)} & \shortstack{CLUE-H(Restricted)} \\
\midrule
Concrete & $\boldsymbol{0.051\pm 0.029}$ & $0.113\pm 0.014$ & $0.113\pm 0.014$ \\
Housing & $\boldsymbol{0.062\pm 0.002}$ & $0.085\pm 0.019$ & $0.085\pm 0.019$ \\
Yacht & $0.196\pm 0.013$ & $\boldsymbol{0.148\pm 0.050}$ & $0.184\pm 0.022$ \\
Energy & $0.200\pm 0.013$ & $\boldsymbol{0.150\pm 0.013}$ & $0.201\pm 0.008$ \\
Airfoil & $\boldsymbol{0.042\pm 0.012}$ & $0.113\pm 0.004$ & $0.113\pm 0.004$ \\
\bottomrule
\end{tabular}%
% }
\end{table}

\subsection{CLUE preserves Bayesian-like epistemic behavior}\label{app:clue-bayesian-behavior}

\begin{figure}[t]
    \begin{subfigure}[t]{0.32\linewidth}
        \centering
        \includegraphics[width=\linewidth]{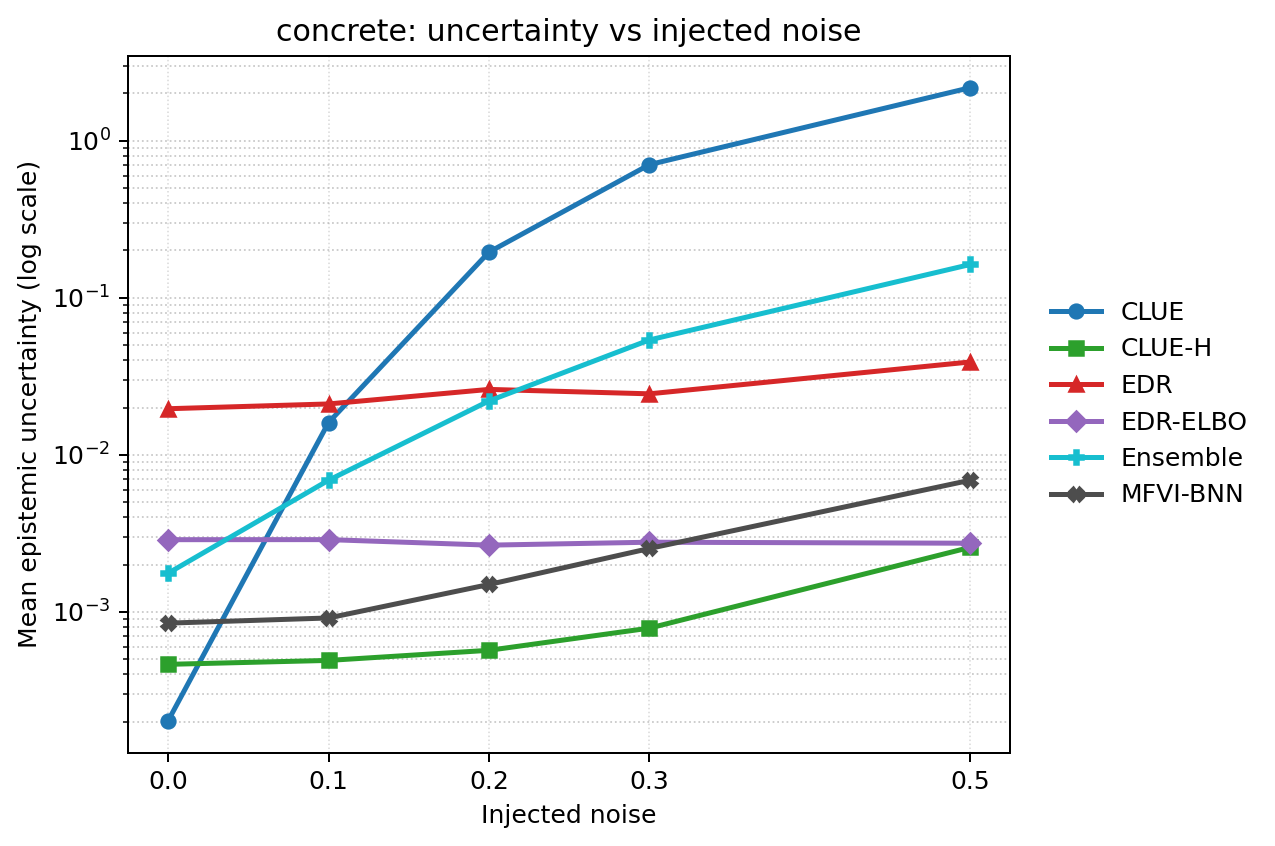}
        \caption{}
    \end{subfigure}
    \hfill
    \begin{subfigure}[t]{0.32\linewidth}
        \centering
        \includegraphics[width=\linewidth]{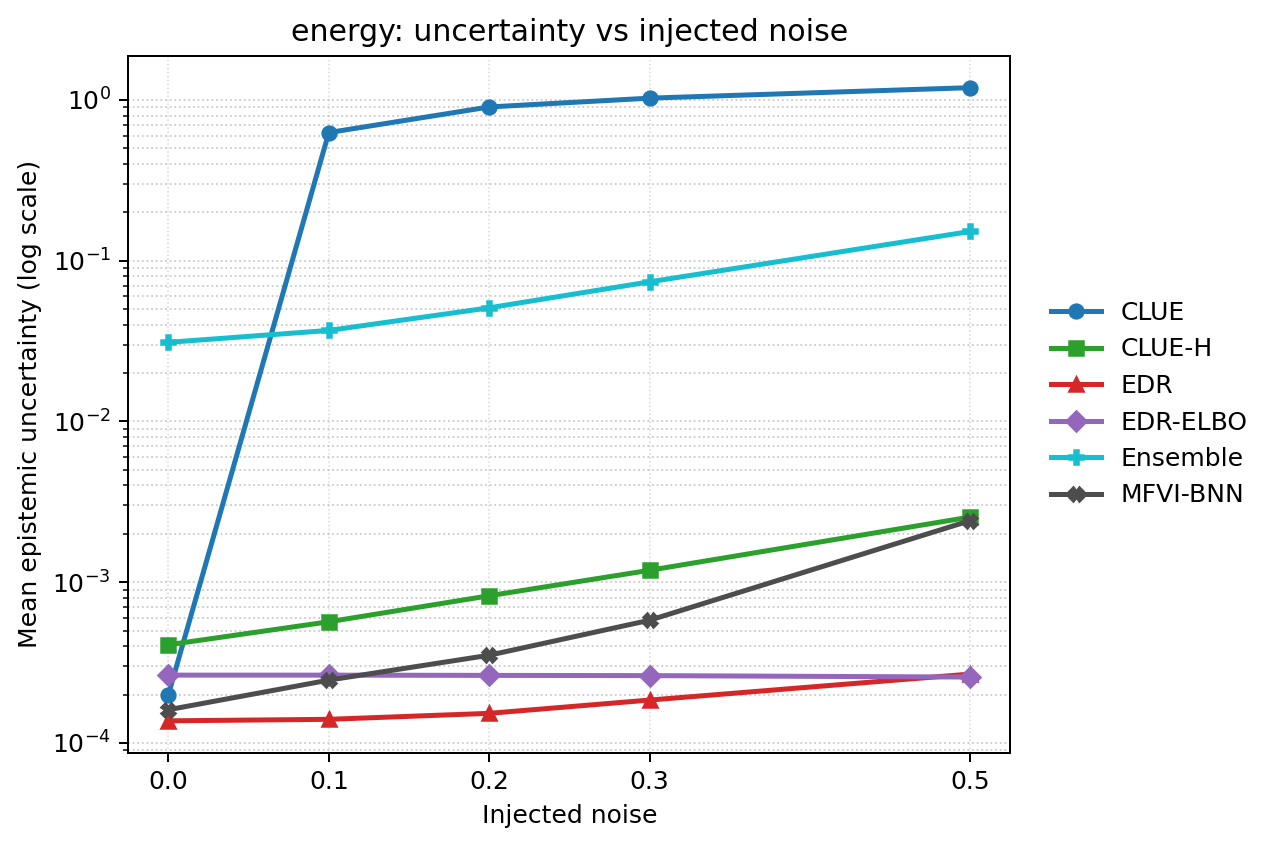}
        \caption{}
    \end{subfigure}
    \hfill
    \begin{subfigure}[t]{0.32\textwidth}
        \centering
        \includegraphics[width=\linewidth]{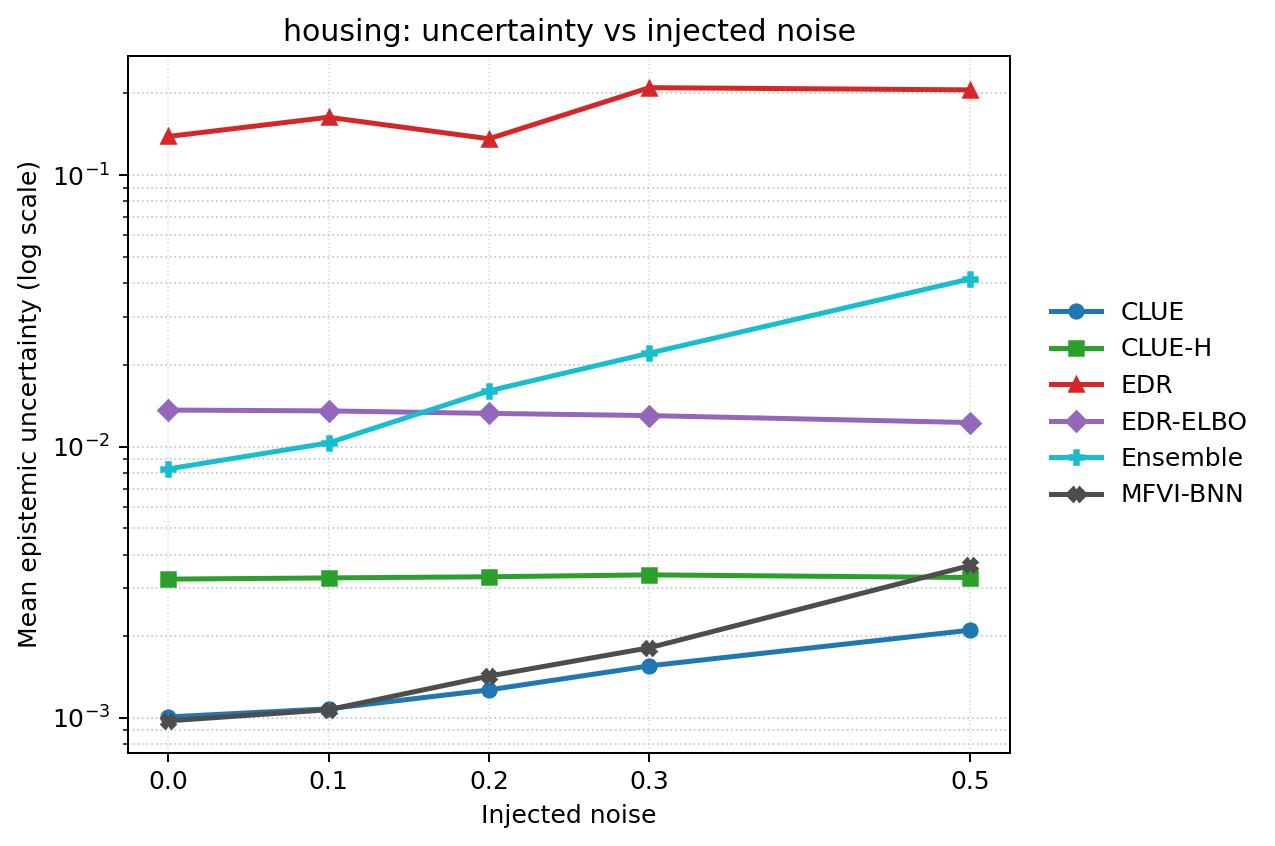}
        \caption{}
    \end{subfigure}
    % \hfill
    % \begin{subfigure}[t]{0.32\textwidth}
    %     \centering
    %     \includegraphics[width=\linewidth]{Figures/UCIRegression/airfoil_uncertainty_vs_injected_noise.png}
    %     \caption{}
    % \end{subfigure}
    % \hfill
    % \begin{subfigure}[t]{0.32\textwidth}
    %     \centering
    %     \includegraphics[width=\linewidth]{Figures/UCIRegression/yacht_uncertainty_vs_injected_noise.png}
    %     \caption{}
    % \end{subfigure}
    \makebox[\textwidth][c]{%
        \begin{subfigure}[t]{0.32\linewidth}
            \centering
            \includegraphics[width=\linewidth]{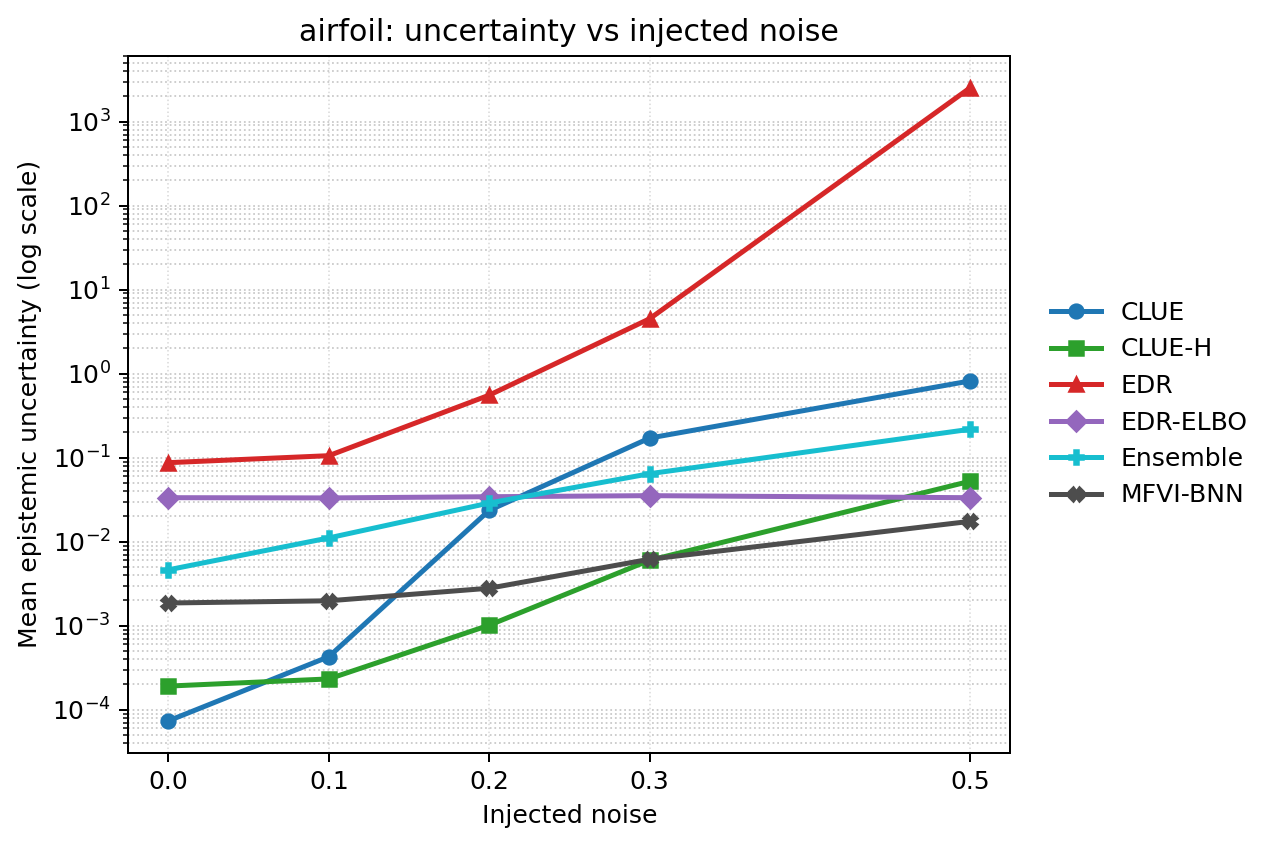}
            \caption{}
        \end{subfigure}
        \hspace{0.04\textwidth}
        \begin{subfigure}[t]{0.32\linewidth}
            \centering
            \includegraphics[width=\linewidth]{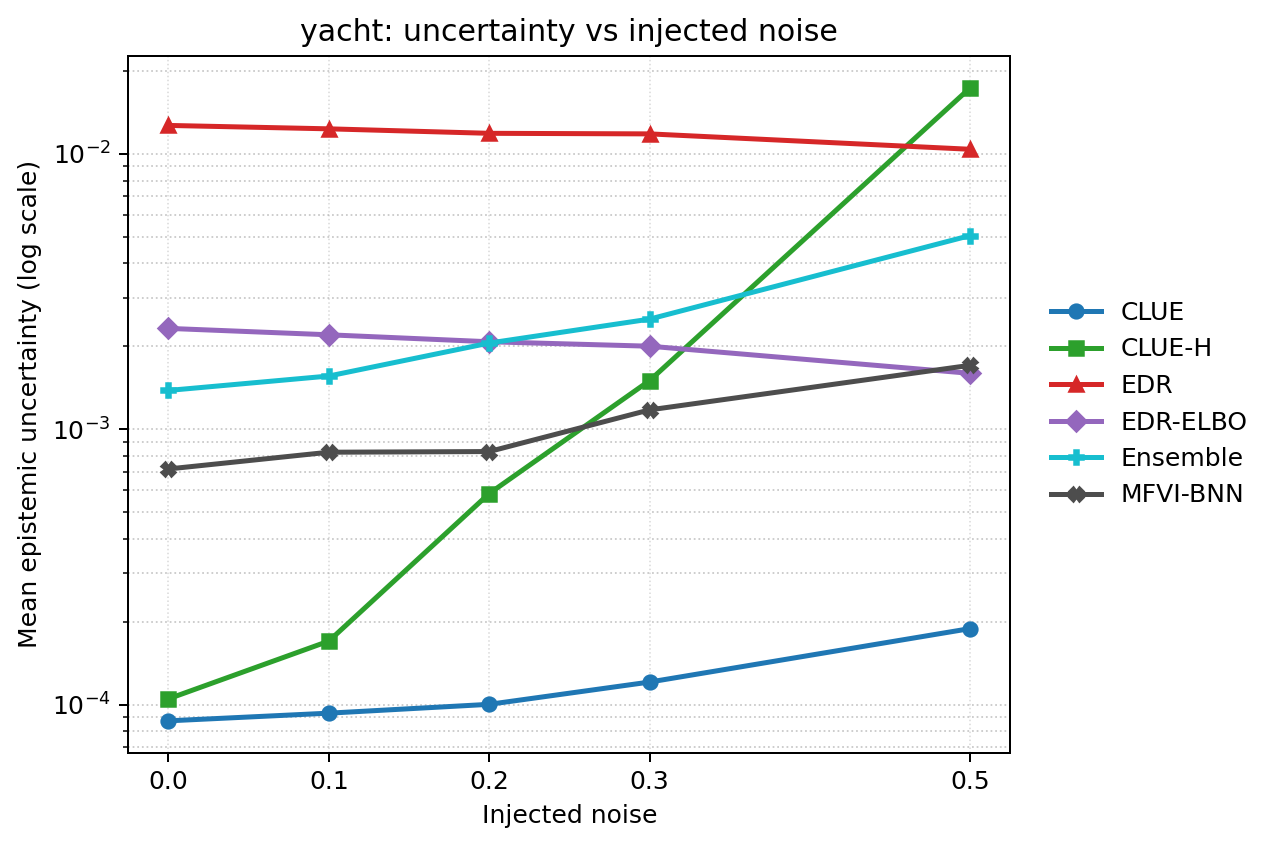}
            \caption{}
        \end{subfigure}
    }
    % \hfill
    \caption{Average predicted epistemic uncertainty versus injected noise on \texttt{uci-regression} test samples. CLUE preserves Bayesian-like epistemic behavior under controlled covariate shift. As injected input noise increases, CLUE/CLUE-H uncertainty grows similarly to ensemble and MFVI-BNN uncertainty, while requiring only a single deterministic model.}
    \label{fig:uct-vs-noise}
\end{figure}

A central desideratum of Bayesian models is that epistemic uncertainty should increase as test inputs move away from the training distribution. Figure~\ref{fig:uct-vs-noise} evaluates this behavior by injecting Gaussian perturbations of increasing magnitude into the inputs and measuring mean epistemic uncertainty. CLUE and CLUE-H exhibit the same qualitative trend as Bayesian baselines such as ensembles and MFVI-BNN: uncertainty is low for clean inputs and increases under stronger perturbations. This suggests that the proposed correlated evidential objective preserves an important Bayesian-like behavior under covariate shift, despite requiring only a single deterministic forward pass at test time. Compared with EDR and EDR-ELBO, which can be flat or unstable, CLUE-family methods provide a more structured epistemic response while avoiding the prediction-time cost of posterior sampling.

\begin{table}[t]
\centering
\caption{UCI regression results using an alternative parameterization of heteroscedastic regression~\cite{immer2023effective}. (mean $\pm$ standard deviation).
\textbf{Bold} values indicate the best results among the compared methods.}
\label{tab:uci-alternative}
\scriptsize
\setlength{\tabcolsep}{4pt}
\renewcommand{\arraystretch}{1.1}
% \resizebox{\linewidth}{!}{%
\begin{tabular}{l c | c c}
\toprule
& \multicolumn{3}{c}{\textbf{RMSE}} \\
\cmidrule(lr){2-4}
Dataset & CLUE-H & MFVI-BNN & Ensemble \\
\midrule
Concrete
& 5.4554$\pm$0.4614
& 4.4524$\pm$0.2755
& \textbf{3.8917$\pm$0.0348} \\
Housing
& 5.0699$\pm$0.4203
& \textbf{2.3658$\pm$0.2021}
& 2.4787$\pm$0.0485 \\
Yacht
& 1.1391$\pm$0.0269
& \textbf{0.4999$\pm$0.0153}
& 0.5035$\pm$0.0010 \\
Energy
& 2.6360$\pm$0.1824
& 0.3195$\pm$0.0188
& \textbf{0.3058$\pm$0.0026} \\
Airfoil
& 2.0621$\pm$0.1877
& 1.0545$\pm$0.0554
& \textbf{1.0538$\pm$0.0011} \\
\midrule
& \multicolumn{3}{c}{\textbf{NLL}} \\
\cmidrule(lr){2-4}
Dataset & CLUE-H & MFVI-BNN & Ensemble \\
\midrule
Concrete
& \textbf{0.8403$\pm$0.0038}
& 12.4683$\pm$0.5131
& 3.3793$\pm$0.2384 \\
Housing
& \textbf{1.2884$\pm$0.0332}
& 30.0963$\pm$5.4689
& 10.6732$\pm$0.3667 \\
Yacht
& \textbf{1.0057$\pm$0.0071}
& 34.4081$\pm$2.2721
& 12.0170$\pm$0.4506 \\
Energy
& 0.9059$\pm$0.0144
& -2.0318$\pm$0.0592
& \textbf{-2.0812$\pm$0.0147} \\
Airfoil
& 0.7810$\pm$0.0037
& 2.1015$\pm$0.3656
& \textbf{0.1643$\pm$0.0625} \\
\midrule
& \multicolumn{3}{c}{\textbf{ECE}} \\
\cmidrule(lr){2-4}
Dataset & CLUE-H & MFVI-BNN & Ensemble \\
\midrule
Concrete
& 0.1807$\pm$0.0056
& 0.1163$\pm$0.0167
& \textbf{0.0755$\pm$0.0060} \\
Housing
& 0.1837$\pm$0.0013
& 0.1874$\pm$0.0200
& \textbf{0.1474$\pm$0.0056} \\
Yacht
& \textbf{0.1765$\pm$0.0130}
& 0.1951$\pm$0.0365
& 0.2185$\pm$0.0037 \\
Energy
& 0.1740$\pm$0.0053
& 0.1001$\pm$0.0051
& \textbf{0.0627$\pm$0.0055} \\
Airfoil
& 0.1741$\pm$0.0084
& 0.1069$\pm$0.0070
& \textbf{0.0691$\pm$0.0035} \\
\bottomrule
\end{tabular}%
% }
\end{table}

\subsection{Age regression on UTKFace}
\subsubsection{Experiment setup}~\label{app:utkface-setup}

\paragraph{Dataset and splits.}
We evaluate uncertainty-aware age regression on UTKFace. The target age is parsed
from the first field of each image filename, and demographic metadata encoded in
the filename is not used as model input. All methods use the same fixed split
manifest generated with split seed $0$, with a $10\%$ validation split, a $10\%$
held-out test split, and age-stratified sampling using 5-year age bins. The final
split contains $18{,}988$ training images, $2{,}360$ validation images, and
$2{,}360$ test images.

Images are resized to $224 \times 224$. During training, we apply random
horizontal flips and color jitter with brightness $0.15$, contrast $0.15$, and
saturation $0.10$. Validation and test images use resizing and tensor conversion
only. The ResNet backbone applies ImageNet normalization internally. Age targets
are standardized using the training-split mean and standard deviation, and all
reported error metrics are transformed back to years.

\paragraph{Model architectures.}
All main methods use an ImageNet-pretrained ResNet-18 backbone. Method-specific
prediction heads are used to parameterize different uncertainty estimates.
CLUE variants use projector and hidden dimensions of $256$ with Gaussian heads. Both CLUE variants use a deep RBF kernel on learned features rather than a kernel
on raw pixels produced by
the ResNet-18 encoder and the 256-dimensional projector.
EDR and EDR-ELBO use Normal-Inverse-Gamma evidential heads. MC Dropout uses a
Gaussian regression head with dropout probability $0.1$, while Bayes-by-Backprop
uses a deterministic encoder with a Bayesian Gaussian regression head.

\paragraph{Training details.}
All main methods are trained with Adam for $20$ epochs using learning rate
$10^{-3}$, weight decay $10^{-4}$, batch size $512$, and random seed $0, 1, 2$. Checkpoints are selected by validation RMSE, and the
selected best checkpoint is evaluated on the held-out test set.

CLUE uses an RBF correlation model with length-scale
$\ell=0.01$, observation noise standard deviation $\sigma_{\mathrm{obs}}=0.15$,
latent variance $\sigma_f^2=1$, prior mean and variance $0/1$, and $\sigma_{\mathrm{data}} = 10^{-4}$. CLUE-H uses separate RBF length-scales
$\ell_\mu=0.01$ and $\ell_\sigma=0.01$, Monte Carlo likelihood samples $J = 512$ and $L = 1$,
latent and log-noise prior mean and variance $0/1$, and $\sigma_{\mathrm{data}} = 10^{-4}$. EDR uses a Normal-Inverse-Gamma head with evidential regularization
weight $\lambda=1$, while EDR-ELBO uses the same architecture with an ELBO-style
objective and $\lambda=1$. MC Dropout uses $30$ predictive samples at evaluation.
Bayes-by-Backprop uses prior standard deviation $1$, initial $\rho=-5$, one
training sample, $30$ evaluation samples, and KL weight $1$.

\paragraph{Baselines and evaluation.}
We compare CLUE, CLUE-H, EDR, EDR-ELBO, MC
Dropout, and Bayes-by-Backprop. Performance is evaluated using RMSE, MAE,
negative log-likelihood (NLL), continuous ranked probability score (CRPS) and empirical coverage of central predictive
intervals at nominal levels $50\%$, $80\%$, $90\%$, and $95\%$. Gaussian predictive methods use exact Gaussian CRPS and
intervals, while EDR-style methods use the Student-$t$ predictive distribution
with sample-based uncertainty metrics estimated using $256$ Monte Carlo samples.

\paragraph{Timing protocol.}
Prediction time is measured separately from metric computation to avoid mixing
model inference with distribution-specific evaluation overhead. We run a fair
forward-only timing benchmark caches evaluation batches on the GPU, runs warmup
passes, and times repeated model-forward-only passes with CUDA synchronization.
This benchmark excludes DataLoader iteration, image decoding, preprocessing,
SQLite or file I/O, host-to-device transfer, and all metric computation. MC
Dropout and Bayes-by-Backprop use $30$ predictive forward samples, while CLUE
and EDR variants use a single predictive pass.

\subsubsection{Training-time overhead}
\begin{table}[t]
\centering
\caption{Training-time overhead. We report per-epoch wall-clock time in seconds on an NVIDIA A100 using seed 0. Timings are from the second epoch, after batches were cached on GPU, with CUDA synchronization before and after each timing window.}
\label{tab:training_time}
\begin{tabular}{lcc}
\toprule
Method & Time / epoch (s) & Overhead vs. EDR \\
\midrule
EDR        & 11.61 & -- \\
EDR-ELBO   & 11.64 & $+0.3\%$ \\
MFVI-BNN   & 11.66 & $+0.5\%$ \\
MC Dropout & 11.95 & $+2.9\%$ \\
CLUE       & 12.62 & $+8.7\%$ \\
CLUE-H     & 13.56 & $+16.8\%$ \\
\bottomrule
\end{tabular}
\end{table}

CLUE introduces message aggregation during training, so its training objective is modestly more expensive than standard evidential learning, while preserving single-pass test-time inference. To quantify this overhead, we measured wall-clock training time per epoch on an NVIDIA A100 using random seed 0 with the same setup as described in Appendix~\ref{app:utkface-setup}. We report the second training epoch, after batches were cached on GPU, and synchronize CUDA before and after each epoch timing window in Table~\ref{tab:training_time}. EDR, EDR-ELBO, MFVI-BNN, MC Dropout, CLUE, and CLUE-H required 11.61s, 11.64s, 11.66s, 11.95s, 12.62s, and 13.56s per epoch, respectively. CLUE adds about 9\% training overhead relative to EDR, while CLUE-H adds about 17\%. This supports the intended tradeoff: CLUE is slightly more expensive to train due to message aggregation, but retains the efficient single-forward-pass prediction regime at test time.

\subsection{Classification experiments}
\label{app:classification_experiments}
\revise{We evaluate the classification extension of CLUE, C-CLUE, on two settings: a one-dimensional synthetic binary classification problem with highly nonuniform training support, and the multiclass MNIST benchmark. The synthetic experiment examines whether the correlated latent construction provides informative uncertainty estimates in regions with different levels of observational support, while the MNIST experiment evaluates predictive accuracy, calibration, error detection, and test-time efficiency in a practical multiclass setting.}

We compare C-CLUE against standard Dirichlet evidential deep learning (EDL), a Bayesian neural network trained using mean-field variational inference (MFVI-BNN), a five-member deep ensemble, and a deterministic neural network. These baselines represent single-pass evidential inference, sampling-based Bayesian inference, ensemble-based uncertainty estimation, and conventional deterministic prediction, respectively.

\subsubsection{Binary Classification}
\label{app:classification_toy}

\paragraph{Experimental setup.}
We adapt the one-dimensional synthetic setting in Appendix~E.2 to binary classification. As in the regression experiment, training inputs are sampled from two disjoint regions with strongly imbalanced observation densities. Specifically, we generate 200 observations uniformly from $[-3,-1]$, corresponding to the dense region, and 20 observations uniformly from $[1,3]$, corresponding to the sparse region. This produces a training set of 220 observations with substantially different levels of local support.

We evaluate predictions on 3,000 test inputs sampled uniformly from $[-4,4]$. The two observed regions,
$[-3,-1]\cup[1,3]$, are regarded as in-distribution (ID) regions, whereas the interpolation gap $(-1,1)$ and the extrapolation regions outside $[-3,3]$ are treated as unsupported, or out-of-distribution (OOD), inputs. This construction allows us to assess whether a method can distinguish densely supported inputs from regions where observational evidence is absent.

\paragraph{Model architectures and training.}
All neural models use fully connected multilayer perceptrons with three hidden layers and SiLU activations. The hidden width is 64 for C-CLUE, EDL, the deterministic baseline, and each deep ensemble member. MFVI-BNN uses hidden width 48. All methods are trained for 2,000 optimization steps. The deep ensemble contains five independently trained networks, while MFVI-BNN uses a mean-field Gaussian variational posterior over network parameters.

For uncertainty estimation, C-CLUE uses the predictive mutual information defined in Eq.~\eqref{eq:cclue_mutual_information}. MFVI-BNN and deep ensembles use the corresponding mutual-information estimate obtained from their predictive distributions, while EDL uses the mutual information associated with its Dirichlet distribution over class probabilities.

At test time, MFVI-BNN uses 50 stochastic forward passes and the ensemble evaluates five independently trained models. In contrast, C-CLUE requires only a single inference-network evaluation to obtain its Gaussian latent posterior parameters, followed by fixed deterministic numerical integration. The deterministic network and EDL likewise require one network evaluation.

\paragraph{Evaluation metrics.}
We report classification accuracy, negative log-likelihood (NLL), Brier score, expected calibration error (ECE), and OOD detection area under the receiver operating characteristic curve (AUROC). Accuracy measures classification correctness, while NLL and Brier score evaluate probabilistic prediction quality. ECE summarizes the discrepancy between predicted confidence and empirical accuracy.

For OOD detection, observations from the interpolation gap and extrapolation regions are treated as positive OOD examples, while observations from the two supported training regions are treated as ID examples. AUROC measures the ability of an uncertainty score to separate these two groups. Higher AUROC indicates stronger separation between supported and unsupported inputs.

\begin{table}[t]
\centering
\caption{Binary classification results on the one-dimensional synthetic benchmark. Accuracy, NLL, Brier score, ECE, and support-based OOD detection AUROC are reported for a single experimental run. `Passes' denotes the number of test-time neural network evaluations and exclude fixed numerical integration operations. \textbf{Bold} values indicate the best results among the compared methods.}
\label{tab:cclue_binary}
\small
\setlength{\tabcolsep}{4pt}
\begin{tabular}{lcccccc}
\toprule
Method
& Acc. $\uparrow$
& NLL $\downarrow$
& Brier $\downarrow$
& ECE $\downarrow$
& OOD AUROC $\uparrow$
& Passes \\
\midrule
C-CLUE
& \textbf{0.781}
& \textbf{0.526}
& 0.345
& 0.078
& \textbf{0.829}
& 1 \\
EDL
& 0.760
& 0.762
& 0.403
& 0.132
& 0.380
& 1 \\
MFVI-BNN
& 0.777
& 0.657
& \textbf{0.337}
& \textbf{0.060}
& 0.564
& 50 \\
Deep ensemble
& 0.688
& 1.850
& 0.518
& 0.180
& 0.529
& 5 \\
Deterministic
& 0.615
& 5.362
& 0.719
& 0.319
& 0.500
& 1 \\
\bottomrule
\end{tabular}
\end{table}

\paragraph{Results and discussion.}
Table~\ref{tab:cclue_binary} summarizes the results. C-CLUE achieves the highest classification accuracy (0.781), lowest NLL (0.526), and best OOD detection AUROC (0.829) among the evaluated methods. In particular, the OOD AUROC substantially exceeds that of EDL (0.380), MFVI-BNN (0.564), and the deep ensemble (0.529), indicating that C-CLUE's epistemic uncertainty provides stronger discrimination between supported and unsupported input regions in this experiment.

The improvement in OOD detection is consistent with the motivation for introducing kernel-correlated latent variables. Unlike standard EDL, whose independent-latent structure does not directly propagate observational evidence across inputs, C-CLUE incorporates kernel-mediated dependence into its approximate posterior objective. Consequently, observations can influence the uncertainty assigned to nearby query locations, allowing the model to represent differences in observational support.

C-CLUE also achieves the best NLL, suggesting favorable probabilistic predictions in this setting. Nevertheless, MFVI-BNN obtains slightly better Brier score (0.337 versus 0.345) and ECE (0.060 versus 0.078). Thus, the results do not indicate a uniform improvement across all calibration metrics. Rather, C-CLUE offers a favorable combination of predictive performance, uncertainty-based OOD detection, and inference efficiency.

Importantly, this performance is obtained with only one neural network forward pass per test input, compared with 50 stochastic evaluations for MFVI-BNN and five member evaluations for the deep ensemble. Although C-CLUE additionally performs fixed numerical quadrature, it avoids repeated neural evaluations and does not require access to the training set during prediction.

These findings provide preliminary evidence that the uncertainty benefits of kernel-mediated latent dependence observed in regression can extend to binary classification. However, the synthetic results are based on a single experimental run, and the support-based OOD definition is specific to this controlled setting. Additional random seeds and more challenging distribution shifts are needed to assess the generality of the observed improvements.

\subsubsection{Multiclass classification on MNIST}
\label{app:classification_mnist}

\paragraph{Experiment setup.}
\revise{We further evaluate C-CLUE on the MNIST handwritten-digit classification benchmark to examine whether the proposed construction extends beyond binary classification. MNIST consists of ten classes, and C-CLUE employs the multidimensional latent Gaussian process and categorical likelihood described in Appendix~\ref{app:clue-cls}.}

\revise{We compare C-CLUE against the same four baseline approaches: a deterministic classifier, Dirichlet EDL, MFVI-BNN, and a five-member deep ensemble. We evaluate classification accuracy, NLL, ECE, and error-detection AUROC. Unlike the synthetic OOD experiment, error-detection AUROC evaluates whether the model's uncertainty estimates distinguish incorrectly classified test examples from correctly classified examples.}

\revise{We also report the number of neural network evaluations required at test time. C-CLUE, EDL, and the deterministic baseline use one forward pass, MFVI-BNN uses 50 stochastic passes, and the deep ensemble evaluates five independently trained models. As in the binary setting, C-CLUE computes its predictive probabilities from the amortized latent posterior using deterministic numerical integration after the network evaluation.}

\begin{table}[t]
\centering
\caption{Multiclass classification performance on MNIST. Accuracy is reported as a percentage; NLL, ECE, and error-detection AUROC are reported on their original scales. `Passes' denotes test-time neural network evaluations. \textbf{Bold} values indicate the best results among the compared methods.}
\label{tab:cclue_mnist}
\small
\setlength{\tabcolsep}{5pt}
\begin{tabular}{lccccc}
\toprule
Method
& Passes
& Accuracy (\%) $\uparrow$
& NLL $\downarrow$
& ECE $\downarrow$
& Error AUROC $\uparrow$ \\
\midrule
Deterministic
& 1 & 99.14 & 0.0370 & 0.0051 & 0.9793 \\
EDL
& 1 & 98.74 & 0.0596 & 0.0163 & 0.9674 \\
C-CLUE
& 1 & 99.34 & 0.0267 & 0.0034 & 0.9810 \\
MFVI-BNN
& 50 & 99.27 & 0.0243 & \textbf{0.0030} & 0.9796 \\
Deep ensemble
& 5 & \textbf{99.44} & \textbf{0.0197} & 0.0032 & \textbf{0.9863} \\
\bottomrule
\end{tabular}
\end{table}

\paragraph{Results and discussion.}
\revise{Table~\ref{tab:cclue_mnist} reports the multiclass classification results. Among the single-pass methods, C-CLUE achieves the best performance across all reported metrics, obtaining 99.34\% classification accuracy, 0.0267 NLL, 0.0034 ECE, and 0.9810 error-detection AUROC. Compared with the deterministic baseline and Dirichlet EDL, C-CLUE improves both predictive accuracy and probabilistic prediction quality, while preserving the single-network-evaluation inference regime.}

\revise{C-CLUE also remains competitive with the more computationally demanding Bayesian and ensemble baselines. Compared with MFVI-BNN, C-CLUE achieves slightly higher accuracy (99.34\% versus 99.27\%) and error-detection AUROC (0.9810 versus 0.9796), while requiring only one rather than 50 neural network evaluations. MFVI-BNN nevertheless obtains slightly better NLL and ECE, indicating an advantage in some aspects of probabilistic calibration.}

\revise{The five-member deep ensemble achieves the strongest overall accuracy, NLL, and error-detection AUROC, with 99.44\% accuracy, 0.0197 NLL, and 0.9863 AUROC. However, it requires five independently trained networks and five model evaluations at test time. C-CLUE approaches this predictive performance using a single amortized inference network, demonstrating that the multiclass correlated-latent construction can provide competitive predictions without ensemble averaging or stochastic network sampling.}

\revise{These findings support the practical feasibility of extending CLUE to multiclass classification. In particular, the results indicate that the correlated-latent formulation can maintain competitive predictive performance and uncertainty quality while retaining its principal computational advantage at inference time.}

%\newpage

\section{Existing assets, licenses, and terms of use}

We use only existing public datasets, pretrained model weights, and standard open-source software packages. We do not redistribute any dataset, pretrained model, or derived dataset as part of this submission. All datasets are used only for academic research and benchmark evaluation.

\paragraph{UCI regression datasets.}
For tabular regression, we use Concrete Compressive Strength, Boston Housing, Yacht Hydrodynamics, Energy Efficiency, and Airfoil Self-Noise through the standardized \texttt{uci\_datasets} benchmarking package~\footnote{\href{https://github.com/treforevans/uci_datasets}{https://github.com/treforevans/uci\_datasets}}. The package is released under the MIT license and provides standardized train/test splits. The underlying UCI datasets are credited to their original creators and the UCI Machine Learning Repository. For the UCI datasets whose current repository pages specify licenses, the listed license is Creative Commons Attribution 4.0 International (CC BY 4.0). We use these datasets only for benchmark evaluation and do not redistribute modified copies.

\paragraph{UTKFace.}
For image-based age regression, we use UTKFace, introduced by Zhang et al~\cite{zhifei2017cvpr}. The UTKFace project page states that the dataset is available for non-commercial research purposes only, and that the images were collected from the Internet and remain the property of their original owners. We use UTKFace only for non-commercial academic evaluation, do not redistribute the images, and use only the age labels for the regression task. Although UTKFace includes gender and race annotations, these demographic attributes are not used as model inputs or prediction targets in our experiments.

\paragraph{Pretrained ResNet-18 and ImageNet.}
For UTKFace experiments, we use a ResNet-18 backbone initialized with TorchVision ImageNet-1K pretrained weights. TorchVision is distributed under the BSD-3-Clause license. ImageNet access terms restrict the ImageNet database to non-commercial research and educational use. We use the pretrained weights only for academic benchmarking and do not redistribute ImageNet data.

\paragraph{Software and baselines.}
Our implementation uses standard scientific Python and PyTorch/TorchVision components. PyTorch and TorchVision are BSD-style/BSD-3-Clause licensed. Baseline methods are implemented following their cited papers; when existing open-source code is used, we retain the corresponding copyright notices and license terms.

\section{Generative AI usage statement}\label{app:ai-statement}
\revise{For the main paper, generative AI tools were used solely for editing, formatting, and coding assistance. For the additional experiments and analyses presented in Appendices~\ref{app:clue-cls}, \ref{app:kernel_sensitivity}, \ref{app:val-based-results}, \ref{app:alter-heter}, and \ref{app:classification_experiments}, generative AI was also used to assist with idea development, code implementation, organization of experimental results, and manuscript drafting. All AI-assisted outputs were carefully reviewed and verified by the authors, who retain full responsibility for the correctness of the methodology, experimental results, interpretations, and final manuscript.}

%%%%%%%%%%%%%%%%%%%%%%%%%%%%%%%%%%%%%%%%%%%%%%%%%%%%%%%%%%%%

\newpage
\section*{NeurIPS Paper Checklist}

\begin{enumerate}

\item {\bf Claims}
    \item[] Question: Do the main claims made in the abstract and introduction accurately reflect the paper's contributions and scope?
    \item[] Answer: \answerYes{} % Replace by \answerYes{}, \answerNo{}, or \answerNA{}.
    \item[] Justification: The abstract and introduction state the main contributions---CLUE as a correlated-latent single-pass method, the white-noise/EDL interpretation, and improved uncertainty behavior---and these claims are supported by Sections~\ref{sec:clue}, \ref{sec:prelim}, \ref{sec:toy_heter}, \ref{sec:uci}, and the UTKFace experiment section.
    \item[] Guidelines:
    \begin{itemize}
        \item The answer \answerNA{} means that the abstract and introduction do not include the claims made in the paper.
        \item The abstract and/or introduction should clearly state the claims made, including the contributions made in the paper and important assumptions and limitations. A \answerNo{} or \answerNA{} answer to this question will not be perceived well by the reviewers. 
        \item The claims made should match theoretical and experimental results, and reflect how much the results can be expected to generalize to other settings. 
        \item It is fine to include aspirational goals as motivation as long as it is clear that these goals are not attained by the paper. 
    \end{itemize}

\item {\bf Limitations}
    \item[] Question: Does the paper discuss the limitations of the work performed by the authors?
    \item[] Answer: \answerYes{} % Replace by \answerYes{}, \answerNo{}, or \answerNA{}.
    \item[] Justification: The paper includes a dedicated \emph{Summary and limitations} section discussing approximate query-wise inference, the factorized likelihood approximation, extra training cost relative to standard EDL, and sensitivity to kernel and likelihood misspecification.
    \item[] Guidelines:
    \begin{itemize}
        \item The answer \answerNA{} means that the paper has no limitation while the answer \answerNo{} means that the paper has limitations, but those are not discussed in the paper. 
        \item The authors are encouraged to create a separate ``Limitations'' section in their paper.
        \item The paper should point out any strong assumptions and how robust the results are to violations of these assumptions (e.g., independence assumptions, noiseless settings, model well-specification, asymptotic approximations only holding locally). The authors should reflect on how these assumptions might be violated in practice and what the implications would be.
        \item The authors should reflect on the scope of the claims made, e.g., if the approach was only tested on a few datasets or with a few runs. In general, empirical results often depend on implicit assumptions, which should be articulated.
        \item The authors should reflect on the factors that influence the performance of the approach. For example, a facial recognition algorithm may perform poorly when image resolution is low or images are taken in low lighting. Or a speech-to-text system might not be used reliably to provide closed captions for online lectures because it fails to handle technical jargon.
        \item The authors should discuss the computational efficiency of the proposed algorithms and how they scale with dataset size.
        \item If applicable, the authors should discuss possible limitations of their approach to address problems of privacy and fairness.
        \item While the authors might fear that complete honesty about limitations might be used by reviewers as grounds for rejection, a worse outcome might be that reviewers discover limitations that aren't acknowledged in the paper. The authors should use their best judgment and recognize that individual actions in favor of transparency play an important role in developing norms that preserve the integrity of the community. Reviewers will be specifically instructed to not penalize honesty concerning limitations.
    \end{itemize}

\item {\bf Theory assumptions and proofs}
    \item[] Question: For each theoretical result, does the paper provide the full set of assumptions and a complete (and correct) proof?
    \item[] Answer: \answerYes{} % Replace by \answerYes{}, \answerNo{}, or \answerNA{}.
    \item[] Justification: The theoretical results state their assumptions and are accompanied by formal proofs in the appendix, including the white-noise GP proposition in Appendix~\ref{app:edl-white-noise-gp} and the variance-contraction results in the additional proofs section.
    \item[] Guidelines:
    \begin{itemize}
        \item The answer \answerNA{} means that the paper does not include theoretical results. 
        \item All the theorems, formulas, and proofs in the paper should be numbered and cross-referenced.
        \item All assumptions should be clearly stated or referenced in the statement of any theorems.
        \item The proofs can either appear in the main paper or the supplemental material, but if they appear in the supplemental material, the authors are encouraged to provide a short proof sketch to provide intuition. 
        \item Inversely, any informal proof provided in the core of the paper should be complemented by formal proofs provided in appendix or supplemental material.
        \item Theorems and Lemmas that the proof relies upon should be properly referenced. 
    \end{itemize}

    \item {\bf Experimental result reproducibility}
    \item[] Question: Does the paper fully disclose all the information needed to reproduce the main experimental results of the paper to the extent that it affects the main claims and/or conclusions of the paper (regardless of whether the code and data are provided or not)?
    \item[] Answer: \answerYes{} % Replace by \answerYes{}, \answerNo{}, or \answerNA{}.
    \item[] Justification: The main paper and appendix specify datasets, splits, architectures, hyperparameters, optimization details, evaluation metrics, and timing protocols for the toy, UCI, and UTKFace experiments. Appendix~\ref{app:training-algorithms}, Appendix~\ref{app:uci}, and Appendix~\ref{app:utkface-setup} provide additional procedural detail.
    \item[] Guidelines:
    \begin{itemize}
        \item The answer \answerNA{} means that the paper does not include experiments.
        \item If the paper includes experiments, a \answerNo{} answer to this question will not be perceived well by the reviewers: Making the paper reproducible is important, regardless of whether the code and data are provided or not.
        \item If the contribution is a dataset and\slash or model, the authors should describe the steps taken to make their results reproducible or verifiable. 
        \item Depending on the contribution, reproducibility can be accomplished in various ways. For example, if the contribution is a novel architecture, describing the architecture fully might suffice, or if the contribution is a specific model and empirical evaluation, it may be necessary to either make it possible for others to replicate the model with the same dataset, or provide access to the model. In general. releasing code and data is often one good way to accomplish this, but reproducibility can also be provided via detailed instructions for how to replicate the results, access to a hosted model (e.g., in the case of a large language model), releasing of a model checkpoint, or other means that are appropriate to the research performed.
        \item While NeurIPS does not require releasing code, the conference does require all submissions to provide some reasonable avenue for reproducibility, which may depend on the nature of the contribution. For example
        \begin{enumerate}
            \item If the contribution is primarily a new algorithm, the paper should make it clear how to reproduce that algorithm.
            \item If the contribution is primarily a new model architecture, the paper should describe the architecture clearly and fully.
            \item If the contribution is a new model (e.g., a large language model), then there should either be a way to access this model for reproducing the results or a way to reproduce the model (e.g., with an open-source dataset or instructions for how to construct the dataset).
            \item We recognize that reproducibility may be tricky in some cases, in which case authors are welcome to describe the particular way they provide for reproducibility. In the case of closed-source models, it may be that access to the model is limited in some way (e.g., to registered users), but it should be possible for other researchers to have some path to reproducing or verifying the results.
        \end{enumerate}
    \end{itemize}

\item {\bf Open access to data and code}
    \item[] Question: Does the paper provide open access to the data and code, with sufficient instructions to faithfully reproduce the main experimental results, as described in supplemental material?
    \item[] Answer: \answerYes{} % Replace by \answerYes{}, \answerNo{}, or \answerNA{}.
    \item[] Justification: The datasets are publicly available, the experimental setups are described in detail, and the implementation is available on \url{https://github.com/wangyucheng1234/clue-implementation}. 
    \item[] Guidelines:
    \begin{itemize}
        \item The answer \answerNA{} means that paper does not include experiments requiring code.
        \item Please see the NeurIPS code and data submission guidelines (\url{https://neurips.cc/public/guides/CodeSubmissionPolicy}) for more details.
        \item While we encourage the release of code and data, we understand that this might not be possible, so \answerNo{} is an acceptable answer. Papers cannot be rejected simply for not including code, unless this is central to the contribution (e.g., for a new open-source benchmark).
        \item The instructions should contain the exact command and environment needed to run to reproduce the results. See the NeurIPS code and data submission guidelines (\url{https://neurips.cc/public/guides/CodeSubmissionPolicy}) for more details.
        \item The authors should provide instructions on data access and preparation, including how to access the raw data, preprocessed data, intermediate data, and generated data, etc.
        \item The authors should provide scripts to reproduce all experimental results for the new proposed method and baselines. If only a subset of experiments are reproducible, they should state which ones are omitted from the script and why.
        \item At submission time, to preserve anonymity, the authors should release anonymized versions (if applicable).
        \item Providing as much information as possible in supplemental material (appended to the paper) is recommended, but including URLs to data and code is permitted.
    \end{itemize}

\item {\bf Experimental setting/details}
    \item[] Question: Does the paper specify all the training and test details (e.g., data splits, hyperparameters, how they were chosen, type of optimizer) necessary to understand the results?
    \item[] Answer: \answerYes{} % Replace by \answerYes{}, \answerNo{}, or \answerNA{}.
    \item[] Justification: The paper specifies model architectures, preprocessing, train/validation/test splits, hyperparameters, optimizer settings, seeds, and timing/evaluation protocols in the main text and appendices. See, for example, Sections~\ref{sec:uci} and the appendices at \ref{app:uci} and \ref{app:utkface-setup}.
    \item[] Guidelines:
    \begin{itemize}
        \item The answer \answerNA{} means that the paper does not include experiments.
        \item The experimental setting should be presented in the core of the paper to a level of detail that is necessary to appreciate the results and make sense of them.
        \item The full details can be provided either with the code, in appendix, or as supplemental material.
    \end{itemize}

\item {\bf Experiment statistical significance}
    \item[] Question: Does the paper report error bars suitably and correctly defined or other appropriate information about the statistical significance of the experiments?
    \item[] Answer: \answerYes{} % Replace by \answerYes{}, \answerNo{}, or \answerNA{}.
    \item[] Justification: UCI and UTKFace results are reported as mean $\pm$ standard deviation over three seeds, and the UTKFace calibration figure includes vertical error bars showing one standard deviation across seeds. The appendix also states the seed protocol explicitly for the benchmark experiments.
    \item[] Guidelines:
    \begin{itemize}
        \item The answer \answerNA{} means that the paper does not include experiments.
        \item The authors should answer \answerYes{} if the results are accompanied by error bars, confidence intervals, or statistical significance tests, at least for the experiments that support the main claims of the paper.
        \item The factors of variability that the error bars are capturing should be clearly stated (for example, train/test split, initialization, random drawing of some parameter, or overall run with given experimental conditions).
        \item The method for calculating the error bars should be explained (closed form formula, call to a library function, bootstrap, etc.)
        \item The assumptions made should be given (e.g., Normally distributed errors).
        \item It should be clear whether the error bar is the standard deviation or the standard error of the mean.
        \item It is OK to report 1-sigma error bars, but one should state it. The authors should preferably report a 2-sigma error bar than state that they have a 96\% CI, if the hypothesis of Normality of errors is not verified.
        \item For asymmetric distributions, the authors should be careful not to show in tables or figures symmetric error bars that would yield results that are out of range (e.g., negative error rates).
        \item If error bars are reported in tables or plots, the authors should explain in the text how they were calculated and reference the corresponding figures or tables in the text.
    \end{itemize}

\item {\bf Experiments compute resources}
    \item[] Question: For each experiment, does the paper provide sufficient information on the computer resources (type of compute workers, memory, time of execution) needed to reproduce the experiments?
    \item[] Answer: \answerYes{} % Replace by \answerYes{}, \answerNo{}, or \answerNA{}.
    \item[] Justification: The paper reports timing protocols and identifies an NVIDIA A100 GPU for benchmark timing.
    \item[] Guidelines:
    \begin{itemize}
        \item The answer \answerNA{} means that the paper does not include experiments.
        \item The paper should indicate the type of compute workers CPU or GPU, internal cluster, or cloud provider, including relevant memory and storage.
        \item The paper should provide the amount of compute required for each of the individual experimental runs as well as estimate the total compute. 
        \item The paper should disclose whether the full research project required more compute than the experiments reported in the paper (e.g., preliminary or failed experiments that didn't make it into the paper). 
    \end{itemize}
    
\item {\bf Code of ethics}
    \item[] Question: Does the research conducted in the paper conform, in every respect, with the NeurIPS Code of Ethics \url{https://neurips.cc/public/EthicsGuidelines}?
    \item[] Answer: \answerYes{} % Replace by \answerYes{}, \answerNo{}, or \answerNA{}.
    \item[] Justification: To the best of our knowledge, the research conforms to the NeurIPS Code of Ethics. The work is a computational study on existing datasets and standard baselines, and does not involve crowdsourcing, prospective human-subjects interaction, or release of high-risk generative systems.
    \item[] Guidelines:
    \begin{itemize}
        \item The answer \answerNA{} means that the authors have not reviewed the NeurIPS Code of Ethics.
        \item If the authors answer \answerNo, they should explain the special circumstances that require a deviation from the Code of Ethics.
        \item The authors should make sure to preserve anonymity (e.g., if there is a special consideration due to laws or regulations in their jurisdiction).
    \end{itemize}

\item {\bf Broader impacts}
    \item[] Question: Does the paper discuss both potential positive societal impacts and negative societal impacts of the work performed?
    \item[] Answer: \answerNA{} % Replace by \answerYes{}, \answerNo{}, or \answerNA{}.
    \item[] Justification: The current draft does not yet include a dedicated discussion of positive and negative societal impacts. We do not anticipate direct negative societal impacts arising from this work. As with most advances in uncertainty-aware machine learning, the broader societal consequences depend on downstream applications and deployment choices, which are beyond the scope of this paper.
    \item[] Guidelines:
    \begin{itemize}
        \item The answer \answerNA{} means that there is no societal impact of the work performed.
        \item If the authors answer \answerNA{} or \answerNo, they should explain why their work has no societal impact or why the paper does not address societal impact.
        \item Examples of negative societal impacts include potential malicious or unintended uses (e.g., disinformation, generating fake profiles, surveillance), fairness considerations (e.g., deployment of technologies that could make decisions that unfairly impact specific groups), privacy considerations, and security considerations.
        \item The conference expects that many papers will be foundational research and not tied to particular applications, let alone deployments. However, if there is a direct path to any negative applications, the authors should point it out. For example, it is legitimate to point out that an improvement in the quality of generative models could be used to generate Deepfakes for disinformation. On the other hand, it is not needed to point out that a generic algorithm for optimizing neural networks could enable people to train models that generate Deepfakes faster.
        \item The authors should consider possible harms that could arise when the technology is being used as intended and functioning correctly, harms that could arise when the technology is being used as intended but gives incorrect results, and harms following from (intentional or unintentional) misuse of the technology.
        \item If there are negative societal impacts, the authors could also discuss possible mitigation strategies (e.g., gated release of models, providing defenses in addition to attacks, mechanisms for monitoring misuse, mechanisms to monitor how a system learns from feedback over time, improving the efficiency and accessibility of ML).
    \end{itemize}
    
\item {\bf Safeguards}
    \item[] Question: Does the paper describe safeguards that have been put in place for responsible release of data or models that have a high risk for misuse (e.g., pre-trained language models, image generators, or scraped datasets)?
    \item[] Answer: \answerNA{} % Replace by \answerYes{}, \answerNo{}, or \answerNA{}.
    \item[] Justification: The paper does not release a high-risk model, scraped dataset, or other asset that would require special controlled-access safeguards in the sense of this checklist.
    \item[] Guidelines:
    \begin{itemize}
        \item The answer \answerNA{} means that the paper poses no such risks.
        \item Released models that have a high risk for misuse or dual-use should be released with necessary safeguards to allow for controlled use of the model, for example by requiring that users adhere to usage guidelines or restrictions to access the model or implementing safety filters. 
        \item Datasets that have been scraped from the Internet could pose safety risks. The authors should describe how they avoided releasing unsafe images.
        \item We recognize that providing effective safeguards is challenging, and many papers do not require this, but we encourage authors to take this into account and make a best faith effort.
    \end{itemize}

\item {\bf Licenses for existing assets}
    \item[] Question: Are the creators or original owners of assets (e.g., code, data, models), used in the paper, properly credited and are the license and terms of use explicitly mentioned and properly respected?
    \item[] Answer: \answerYes{} % Replace by \answerYes{}, \answerNo{}, or \answerNA{}.
    \item[] Justification: The paper credits existing datasets and baselines, including UCI benchmarks and UTKFace, and explicitly list licenses and terms of use for all assets.
    \item[] Guidelines:
    \begin{itemize}
        \item The answer \answerNA{} means that the paper does not use existing assets.
        \item The authors should cite the original paper that produced the code package or dataset.
        \item The authors should state which version of the asset is used and, if possible, include a URL.
        \item The name of the license (e.g., CC-BY 4.0) should be included for each asset.
        \item For scraped data from a particular source (e.g., website), the copyright and terms of service of that source should be provided.
        \item If assets are released, the license, copyright information, and terms of use in the package should be provided. For popular datasets, \url{paperswithcode.com/datasets} has curated licenses for some datasets. Their licensing guide can help determine the license of a dataset.
        \item For existing datasets that are re-packaged, both the original license and the license of the derived asset (if it has changed) should be provided.
        \item If this information is not available online, the authors are encouraged to reach out to the asset's creators.
    \end{itemize}

\item {\bf New assets}
    \item[] Question: Are new assets introduced in the paper well documented and is the documentation provided alongside the assets?
    \item[] Answer: \answerNA{} % Replace by \answerYes{}, \answerNo{}, or \answerNA{}.
    \item[] Justification: The submission does not introduce or document a new public dataset, code release, or model release.
    \item[] Guidelines:
    \begin{itemize}
        \item The answer \answerNA{} means that the paper does not release new assets.
        \item Researchers should communicate the details of the dataset\slash code\slash model as part of their submissions via structured templates. This includes details about training, license, limitations, etc. 
        \item The paper should discuss whether and how consent was obtained from people whose asset is used.
        \item At submission time, remember to anonymize your assets (if applicable). You can either create an anonymized URL or include an anonymized zip file.
    \end{itemize}

\item {\bf Crowdsourcing and research with human subjects}
    \item[] Question: For crowdsourcing experiments and research with human subjects, does the paper include the full text of instructions given to participants and screenshots, if applicable, as well as details about compensation (if any)? 
    \item[] Answer: \answerNA{} % Replace by \answerYes{}, \answerNo{}, or \answerNA{}.
    \item[] Justification: The work does not involve crowdsourcing or prospective studies with human participants; it analyzes existing datasets only.
    \item[] Guidelines:
    \begin{itemize}
        \item The answer \answerNA{} means that the paper does not involve crowdsourcing nor research with human subjects.
        \item Including this information in the supplemental material is fine, but if the main contribution of the paper involves human subjects, then as much detail as possible should be included in the main paper. 
        \item According to the NeurIPS Code of Ethics, workers involved in data collection, curation, or other labor should be paid at least the minimum wage in the country of the data collector. 
    \end{itemize}

\item {\bf Institutional review board (IRB) approvals or equivalent for research with human subjects}
    \item[] Question: Does the paper describe potential risks incurred by study participants, whether such risks were disclosed to the subjects, and whether Institutional Review Board (IRB) approvals (or an equivalent approval/review based on the requirements of your country or institution) were obtained?
    \item[] Answer: \answerNA{} % Replace by \answerYes{}, \answerNo{}, or \answerNA{}.
    \item[] Justification: The work does not involve prospective human-subjects research or interaction with participants, so IRB-style review is not applicable.
    \item[] Guidelines:
    \begin{itemize}
        \item The answer \answerNA{} means that the paper does not involve crowdsourcing nor research with human subjects.
        \item Depending on the country in which research is conducted, IRB approval (or equivalent) may be required for any human subjects research. If you obtained IRB approval, you should clearly state this in the paper. 
        \item We recognize that the procedures for this may vary significantly between institutions and locations, and we expect authors to adhere to the NeurIPS Code of Ethics and the guidelines for their institution. 
        \item For initial submissions, do not include any information that would break anonymity (if applicable), such as the institution conducting the review.
    \end{itemize}

\item {\bf Declaration of LLM usage}
    \item[] Question: Does the paper describe the usage of LLMs if it is an important, original, or non-standard component of the core methods in this research? Note that if the LLM is used only for writing, editing, or formatting purposes and does \emph{not} impact the core methodology, scientific rigor, or originality of the research, declaration is not required.
    %this research? 
    \item[] Answer: \answerYes{} % Replace by \answerYes{}, \answerNo{}, or \answerNA{}.
    \item[] Justification: We provide a generative AI usage statement in Appendix~\ref{app:ai-statement}.
    \item[] Guidelines:
    \begin{itemize}
        \item The answer \answerNA{} means that the core method development in this research does not involve LLMs as any important, original, or non-standard components.
        \item Please refer to our LLM policy in the NeurIPS handbook for what should or should not be described.
    \end{itemize}

\end{enumerate}

\end{document}